\documentclass[]{fairmeta}

\usepackage{colortbl}   
\usepackage{float}      
\usepackage{amsmath}
\usepackage{amssymb}
\usepackage{mathtools}
\usepackage{amsthm}
\usepackage{pifont}
\usepackage{wrapfig}
\usepackage{xfp}
\newsavebox{\setupA}\newsavebox{\setupB}\newlength{\setupH}\newsavebox{\pairA}\newsavebox{\pairB}\newlength{\tcolw}
\usepackage[textsize=tiny]{todonotes}
\graphicspath{{figures/}}

\theoremstyle{plain}
\newtheorem{theorem}{Theorem}[section]
\newtheorem{proposition}[theorem]{Proposition}
\newtheorem{lemma}[theorem]{Lemma}

\theoremstyle{definition}

\theoremstyle{remark}

\newcommand{\method}{EfficientJev}
\newcommand{\lbl}[1]{\texttt{#1}}

\newlength{\icmlcol}
\title{EfficientJev: Data-Free Typed Decision Acceleration with Binary Balanced Permutations for LLM Agents}

\author[1,2]{Hyesung Jeon}
\author[2]{Horia Margarit}
\author[2]{Khushi Gupta}
\author[2,\dagger]{Jinwon Lee}
\author[1,\dagger]{Jae-Joon Kim}

\affiliation[1]{Seoul National University}
\affiliation[2]{Meta}

\contribution[\dagger]{Corresponding author}

\abstract{Typed decisions have emerged for large language model agents to make frequent decisions efficiently in dynamically changing contexts.
This efficiency comes from fast prefill-based option scoring instead of slow generation, but the scoring is largely biased by the option order.
Permutation at runtime reduces this bias error by averaging the scores over several option orders (Layouts).
However, its computational cost grows in proportion to the number of Layouts, up to $K!$ for $K$ options, so making it efficient yet accurate remains a challenge.
We introduce \method{}, a novel data-free framework that accelerates typed decisions without post-training or calibration.
\method{} introduces the Binary Balanced Layout set that largely reduces the order bias with only $O(\log K)$ Layouts.
We extend this approach with cross-Layout KV reuse, which approximates the given Layout set from a few exact Layouts, and propose permutation-aware sparse inference, both of which further reduce latency for any given Layout set.
Across 16 models and 18 benchmarks, \method{} achieves higher accuracy than prior works at 1.3 to 3.8$\times$ lower latency and matches or exceeds reasoning on most models at 8.5 to 156$\times$ lower latency.
Project page is provided \href{https://hjeon2k.github.io/efficientjev/}{here}.
}

\date{\today}
\correspondence{Jinwon Lee at \email{jinwonl@meta.com}, Jae-Joon Kim at \email{kimjaejoon@snu.ac.kr}}
\metadata[Email]{Hyesung Jeon at \email{hyesungjeon@meta.com}, Horia Margarit at \email{horia@meta.com}, \\Khushi Gupta at \email{khushigupta@meta.com}}

\begin{document}

\maketitle

\section{Introduction}
\label{sec:intro}

\begin{figure*}[t]
\centering
\includegraphics[width=\textwidth]{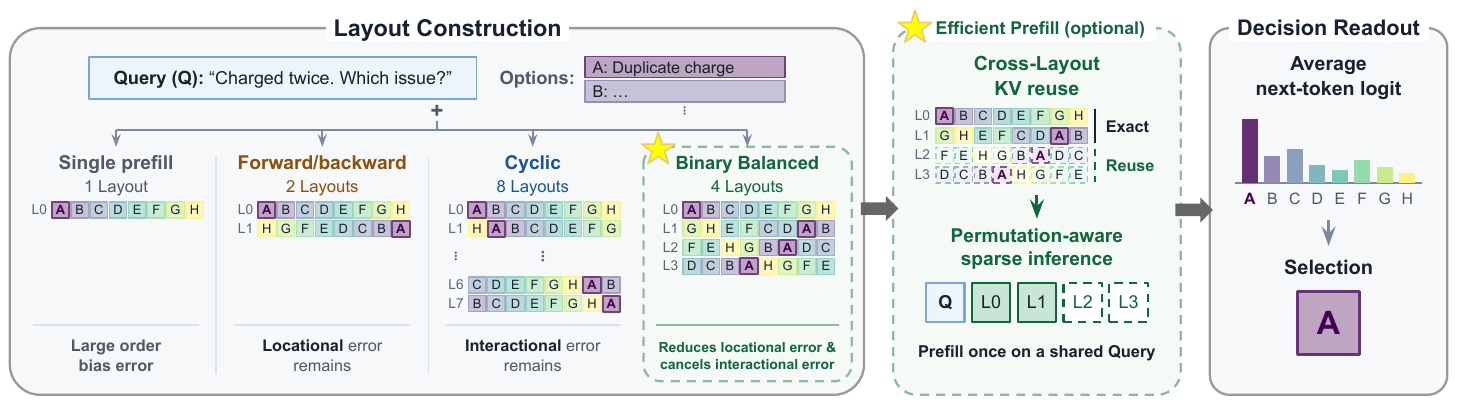}
\caption{Diagram of the typed decision inference pipeline. The Query is concatenated with options in several orders, namely Layouts (left).
Then, the scores of each option are averaged across Layouts, and the highest-scoring option is selected (right). \method{} provides an accurate and efficient Layout construction and prefill method that can be applied to any other Layouts, which are highlighted with stars.}
\label{fig:overview}
\vspace{2pt}
\end{figure*}

\begin{figure*}[t]
\sbox{\pairA}{\begin{minipage}[t]{0.485\textwidth}
\vspace{-2pt}
\centering
\includegraphics[width=\linewidth]{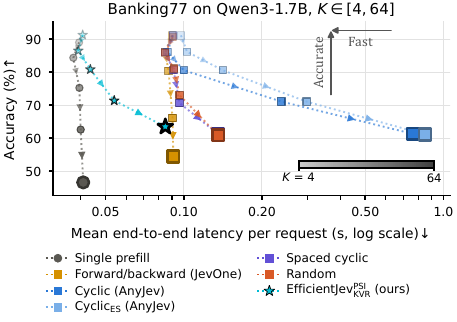}
\captionof{figure}{The accuracy and end-to-end latency gaps between the methods grow as the number of options $K$ increases in powers of two, from 4 to 64. Ours remains Pareto-optimal at every value of $K$.}
\label{fig:k-sweep}
\end{minipage}}%
\sbox{\pairB}{\begin{minipage}[t]{0.485\textwidth}
\vspace{0pt}
\centering
\captionsetup{position=top}
\captionof{table}{Comparison of post-training and calibration requirements and permutation cost on $K$ options for each category of works. Post-training learns to reduce the order bias from decision data. Among online permutation methods, permuting all $K!$ orders removes the order bias but at an intractable cost, and prior online permutation methods compute $O(K)$ Layouts with an offline calibration that is fitted on each dataset, whereas \method{} computes $O(\log K)$ Layouts without training nor calibration. \textcolor[HTML]{D62728}{\ding{51}} denotes required and \textcolor[HTML]{2CA02C}{\ding{55}} denotes not required.}
\label{tab:prior}
\footnotesize
\setlength{\tabcolsep}{2pt}
\renewcommand{\arraystretch}{1.850}
\resizebox{\linewidth}{!}{%
\settowidth{\tcolw}{Post-training}
\begin{tabular}{l*{4}{>{\centering\arraybackslash}p{\tcolw}}}
\toprule
 & \multirow{2}{\tcolw}{\centering Post-training\newline{\scriptsize (e.g., Visual Jev, Kev, CI)}} & \multicolumn{3}{c}{Online permutation} \\
\cmidrule(lr){3-5}
 & & Permute all\newline{\scriptsize\phantom{(e.g.)}} & Prior works\newline{\scriptsize (e.g., AnyJev)} & \method{}\newline{\scriptsize (ours)} \\
\midrule
Post-train & \cellcolor[HTML]{FBE9E9}\textcolor[HTML]{D62728}{\ding{51}} & \cellcolor[HTML]{EAF5EA}\textcolor[HTML]{2CA02C}{\ding{55}} & \cellcolor[HTML]{EAF5EA}\textcolor[HTML]{2CA02C}{\ding{55}} & \cellcolor[HTML]{EAF5EA}\textcolor[HTML]{2CA02C}{\ding{55}} \\
Calibration & \cellcolor[HTML]{EAF5EA}\textcolor[HTML]{2CA02C}{\ding{55}} & \cellcolor[HTML]{EAF5EA}\textcolor[HTML]{2CA02C}{\ding{55}} & \cellcolor[HTML]{FBE9E9}\textcolor[HTML]{D62728}{\ding{51}} & \cellcolor[HTML]{EAF5EA}\textcolor[HTML]{2CA02C}{\ding{55}} \\
Permutation cost~$\downarrow$ & -- & \cellcolor[HTML]{FBE9E9}$O(K!)$ & \cellcolor[HTML]{FBE9E9}$O(K)$ & \cellcolor[HTML]{EAF5EA}$O(\log K)$ \\
\bottomrule
\end{tabular}}
\end{minipage}}%
\typeout{PAIRH \the\dimexpr\ht\pairA+\dp\pairA\relax\space\the\dimexpr\ht\pairB+\dp\pairB\relax}%
\usebox{\pairA}\hfill\usebox{\pairB}
\end{figure*}

Typed decisions have emerged for large language model (LLM) agents that frequently make decisions among given options in dynamically changing contexts~\citep{schick2023toolformer, larson2019clinc, casanueva2020banking77}.
Generating an answer for each decision adds many decoding steps that largely increase latency~\citep{guo2025deepseekr1, chen2024overthinking}, whereas a typed decision is read out from a prefill as probability scores over the options~\citep{yu2026visualjev, li2026jeva, zhang2026anyjev}.
However, the readout depends largely on the order of the options~\citep{zheng2024pride, pezeshkpour2024order, wang2024fair, zhang2026anyjev, jevbench2026}.
Training with permuted option orders~\citep{yu2026visualjev, pixeljev2026, kev2026} and order-invariant architectures~\citep{li2026jeva, amit2026blockcausal} reduce the order bias, but their accuracy gains are limited to their training tasks, so they have difficulty in dynamically changing contexts~\citep{li2026llmasjev, kumar2026finance, amit2026blockcausal}.
Hence, permuting the options at runtime has been proposed to reduce the order bias without training.
It scores the same options under several orders, which we refer to as Layouts, and averages the scores of each option across them~\citep{zheng2024pride, zhang2026anyjev} (Figure~\ref{fig:overview}).
However, these permutation methods still rely on calibration of the readout, such as the label prior, which varies across datasets~\citep{zhang2026anyjev, jevone2026}.

Since the main computational bottleneck is online permutation, whose cost grows with the number of Layouts, mitigating the order bias with few Layouts becomes critical.
For example, averaging over all $K!$ orders of $K$ options removes the order bias but is intractable.
Prior works sacrifice either latency or accuracy.
The $K$ cyclic shifts of the given order (Cyclic)~\citep{zhang2026anyjev} increase latency by 6.9$\times$ on average compared to a single prefill, and the given order with its reverse (Forward/backward)~\citep{jevone2026} drops accuracy by up to 16.44\% compared to Cyclic (Section~\ref{sec:exp-main}).
These limitations become more pronounced on harder decisions with more options, where the accuracy and latency gaps between methods widen, as shown in Figure~\ref{fig:k-sweep}.
Moreover, Layouts recompute the same Query and options, which adds redundant computation.
Hence, the major challenge in typed decisions is to retain accuracy with few Layouts at low inference cost, without training or calibration tied to specific domains.

In this paper, we present \textbf{\method{}}, a novel data-free framework that requires neither training nor calibration and accelerates typed decisions without sacrificing accuracy, as shown in Figure~\ref{fig:overview} and Table~\ref{tab:prior}.
We first decompose the order bias error of a Layout set into the locational error of each option from its position and the interactional error from its preceding context.
Based on this, we propose \textbf{(a) Binary Balanced}, a set of $O(\log K)$ Layouts that mitigates both errors, and prove that its error is the lowest among the compared Layout sets, which leads to the highest accuracy (Section~\ref{sec:binary}).
To reduce the redundant computation across Layouts, we propose \textbf{(b) cross-Layout KV reuse} for the redundant options, which shares their KV cache and reduces latency by 12\% and changes accuracy by less than 0.5 points on average (Section~\ref{sec:kvreuse}).
We also implement and validate \textbf{(c) permutation-aware sparse inference} for the redundant Query, which is designed for the Layout structure of typed decisions, reduces latency by 20\% without changing the scores, and is effective on both single-request and concurrent serving (Section~\ref{sec:sparse}).
In addition, we observe that permutation methods remain accurate even without calibration, with less than 0.6 points of accuracy change (Section~\ref{sec:setup}).
Our contributions are summarized as follows:
{\makeatletter\def\@listi{\leftmargin\leftmargini\topsep 0.5pt\relax\partopsep 0pt\relax\parsep 0pt\relax\itemsep 4.3pt\relax}\let\@listI\@listi\makeatother  
\begin{itemize}
\item \textbf{A data-free framework} for typed decisions, \method{}, that requires neither training nor calibration.
\item \textbf{Best accuracy--latency tradeoff} across 16 models and 18 benchmarks, with the $O(\log K)$ Binary Balanced permutation and an efficient inference backend with cross-Layout KV reuse and permutation-aware sparse inference kernel (Sections~\ref{sec:binary}, \ref{sec:kvreuse}, and~\ref{sec:sparse}).
\item \textbf{Theoretical and empirical analysis} of the order bias error through the proposed decomposition, showing that our proposed Binary Balanced permutation achieves the lowest error (Section~\ref{sec:binary}).
\end{itemize}}
\section{Background}
\label{sec:background}

\subsection{Typed Decisions and Order Bias}
\label{sec:bg-readout}

A typed decision request consists of a context and a question, which we call the Query $q$, and $K$ options $o_1,\dots,o_K$.
A Layout $\pi$ lists the options in an order and gives option $o_i$ the label $\ell_{\rho_i(\pi)}$ of its position $\rho_i(\pi)\in\{0,\dots,K-1\}$, such as \lbl{A}, \lbl{B}, and \lbl{C}.
Decision readout prefills the Query and the labeled options, takes the score $\tilde{s}_i(\pi)$ of each option $o_i$ as the log-probability of its label under the model $p_\theta$, normalized over the $K$ labels, and selects the option $\hat{y}$ with the highest score~\citep{zhang2026anyjev}:
\begin{equation}
\tilde{s}_i(\pi)=\log p_\theta\big(\ell_{\rho_i(\pi)}\mid q,\pi\big), \quad \hat{y}=\arg\max_i \tilde{s}_i(\pi)
\label{eq:readout}
\end{equation}
Reading the decision from the given order $\pi_0$ alone (Single prefill) is subject to order bias, where the same request can receive different decisions under different orders~\citep{zheng2024pride, pezeshkpour2024order, zhang2026anyjev, jevbench2026}.
Removing the bias toward the label tokens is effective in Single prefill~\citep{zhao2021calibrate, zhang2026anyjev}, but this offline calibration is fitted on each dataset, since the prior differs across datasets, and cannot remove the order bias of each request~\citep{zheng2024pride}.
Post-training with permuted option orders~\citep{yu2026visualjev, pixeljev2026, kev2026} or order-invariant architectures~\citep{li2026jeva, amit2026blockcausal} makes a model robust to order bias in specific domains.
However, its gains are limited to the trained tasks, and it lowers the accuracy on other tasks (details in Appendix~\ref{app:posttrain}) due to forgetting~\citep{mccloskey1989catastrophic, kirkpatrick2017overcoming, luo2023empirical}.

\subsection{Online Permutation and Layouts}
\label{sec:bg-inference}

Permuting the options at runtime reduces this order bias without training by averaging the scores over a set of Layouts $\mathcal{D}$ into $\bar{s}_i$~\citep{zheng2024pride, zhang2026anyjev}:
\begin{equation}
\bar{s}_i=\frac{1}{|\mathcal{D}|}\sum_{\pi\in\mathcal{D}}\tilde{s}_i(\pi), \qquad \hat{y}=\arg\max_i \bar{s}_i
\label{eq:average}
\end{equation}
Cyclic, used in PriDe~\citep{zheng2024pride} and AnyJev~\citep{zhang2026anyjev}, averages $K$ cyclic shifts of the given option order, and its variant Cyclic$_{\mathrm{ES}}$ sequentially reads the shifts and stops once the averaged scores of the two most likely options differ by more than a threshold~\citep{zhang2026anyjev}.
Forward/backward, proposed in JevOne, averages the given order and its reverse~\citep{jevone2026}.
Using many Layouts, as in Cyclic, reduces order bias but increases latency by 6.9$\times$ on average compared to a single prefill, whereas using only two, as in Forward/backward, lowers inference cost but leaves much of the bias uncancelled, dropping the accuracy by up to 16.44\% compared to Cyclic (Section~\ref{sec:exp-main}).
These permutation methods also rely on calibration of the readout, such as the label prior, which varies across datasets~\citep{zhang2026anyjev, jevone2026}.

\subsection{Redundant Computation across Layouts}
\label{sec:bg-redundant}

All Layouts of a set share the same Query as a prefix, so prefilling each Layout separately introduces redundant computation.
Prefix batching is proposed to avoid this recomputation by prefilling the shared Query once and reusing its KV cache for a batch of Layouts~\citep{yu2026visualjev, zhang2026anyjev}, but its two separate prefill stages add overhead under concurrent serving~\citep{jeon2026kvcmas}.
Packing the Query and all Layouts into a single prefill with a dense attention mask removes the second prefill, but it still computes and then masks out the attention between Layouts, so its latency and memory grow with the Layout length~\citep{zhang2026anyjev}.
Shared-prefix kernels, designed for batched inference with prefix caching, process a shared prefix and several continuations in a single prefill, so we see an opportunity to apply them to the Query and the Layouts~\citep{juravsky2024hydragen, yao2025deft, ye2025flashinfer, lmsys2026decision}.
However, they have not been examined for typed decisions, nor do they consider the structure of Layouts (compared in Section~\ref{sec:exp-ablation}).
Beyond the Query, every Layout also recomputes the same options, however permuted across the Layouts.
Inference tailored to the Layouts of a typed decision has not yet been explored despite this redundancy.

\section{\method{}}
\label{sec:method}

We introduce \method{}, a framework that reduces both the order bias with a small set of Layouts and the computational overhead during inference.
In Section~\ref{sec:binary}, we first define and decompose the order bias error of a Layout set and propose Binary Balanced, which mitigates those errors with $O(\log K)$ Layouts, as supported by empirical and theoretical analyses.
Section~\ref{sec:kvreuse} proposes cross-Layout KV reuse for the redundant options, which well approximates the given Layout set from a few exact Layouts and reduces latency by 12\% and changes accuracy by less than 0.5 points on average (Section~\ref{sec:exp-main}).
Section~\ref{sec:sparse} introduces permutation-aware sparse inference for the redundant Query, which is designed for the Layout structure of typed decisions and reduces latency by 20\% without changing the scores (Section~\ref{sec:exp-main}).

\subsection{Order Bias Error and Binary Balanced Layouts}
\label{sec:decomp}
\label{sec:binary}

\begin{figure*}[t]
\centering
\includegraphics[width=\textwidth]{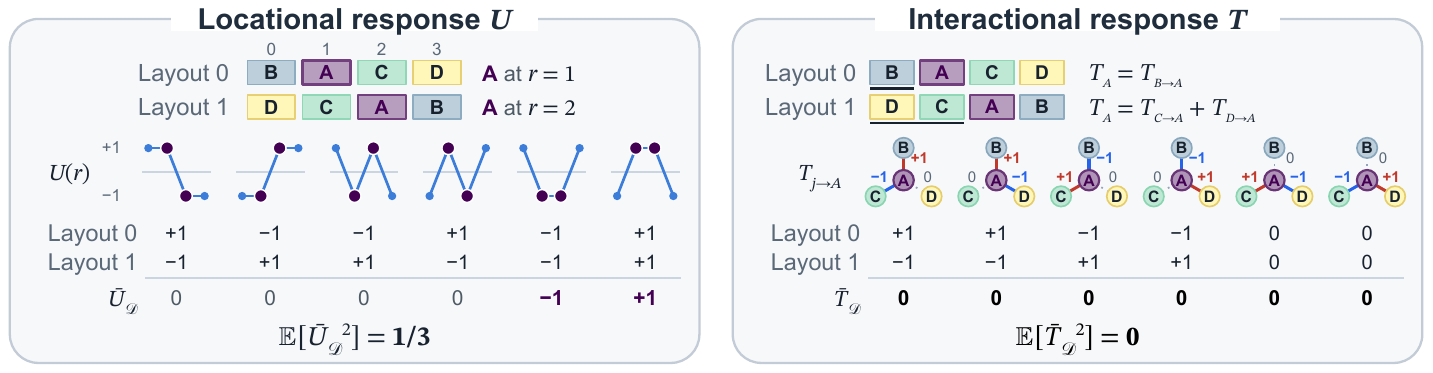}
\caption{Locational response $\bar{U}_{\mathcal{D}}$ (left) and interactional response $\bar{T}_{\mathcal{D}}$ (right) of option A for $K=4$ over the two Layouts. The binary and ternary patterns indicate the preference of an LLM over positions and the influence of preceding options, respectively.}
\label{fig:k4}
\vspace{-3pt}
\end{figure*}

\textbf{Order bias error.}
In autoregressive LLMs, the score of an option is affected by its position through the positional encoding~\citep{su2021roformer, liu2024lost} and by the options placed before it through causal attention.
We therefore decompose the order bias error of a Layout set into these two parts.
Here, the score $\tilde{s}_i(\pi)$ of $o_i$ under a Layout $\pi$ deviates from the mean score $\mu_i$ over all $K!$ Layouts, which Layout sets aim to estimate.
The deviation is the sum of a locational response $U(r)$, caused by placing $o_i$ at position $r$, and an interactional response $T_i(\pi)$, caused by the options listed before $o_i$:
\begin{equation}
\tilde{s}_i(\pi)-\mu_i=U\big(\rho_i(\pi)\big)+T_i(\pi)
\label{eq:score}
\end{equation}
Since the two responses are uncorrelated, the mean squared error $\mathcal{E}_{\mathcal{D}}$ of a Layout set $\mathcal{D}$ over given orders splits into the locational and interactional errors of the averaged responses $\bar{U}_{\mathcal{D}}$ and $\bar{T}_{\mathcal{D}}$ (details in Appendix~\ref{app:proof-decomp}):
\begin{equation}
\mathcal{E}_{\mathcal{D}}=\mathbb{E}\big[(\bar{s}_i-\mu_i)^2\big]=\mathbb{E}\big[\bar{U}_{\mathcal{D}}^{\,2}\big]+\mathbb{E}\big[\bar{T}_{\mathcal{D}}^{\,2}\big]
\label{eq:decomp}
\end{equation}

\begin{figure*}[t]
\centering
\includegraphics[width=\textwidth]{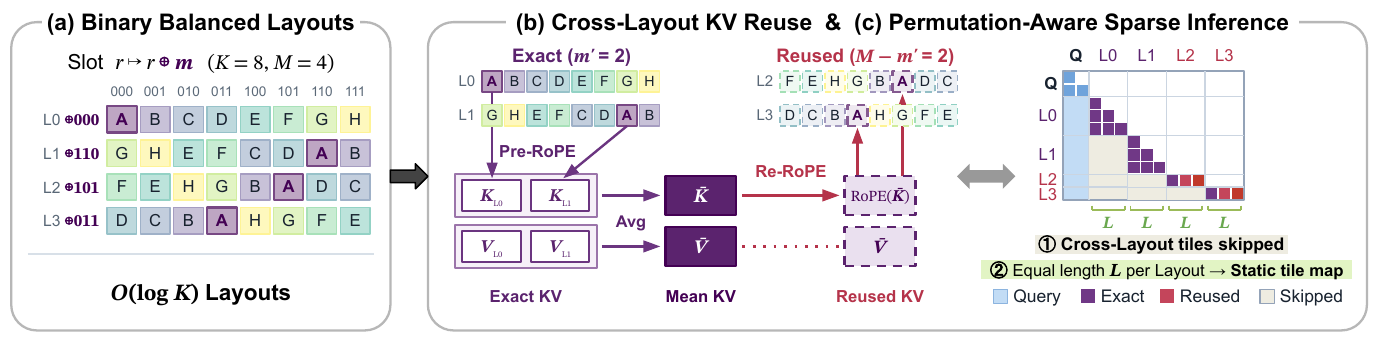}
\caption{\method{} for $K=8$ options, with (a) the $M=4$ Binary Balanced Layouts from XOR permutations, (b) cross-Layout KV reuse from $m'=2$ exact Layouts, and (c) permutation-aware sparse inference over the equal-length Layouts.}
\vspace{-3pt}
\label{fig:method}
\end{figure*}

\textbf{Binary Balanced via XOR permutations.}
We propose Binary Balanced, which mitigates both errors with few Layouts by placing each option at many distinct positions and flipping many pairwise orders.
We build these Layouts from the given order by XOR permutations (Figure~\ref{fig:method}(a)).
For $K=2^p$, we write each position as a $p$-bit vector and define a Layout by a mask $m\in\{0,1\}^p$ that moves the option at given position $r$ to position $r\oplus m$, where $\oplus$ denotes bitwise XOR.
We choose $M=2^b$ distinct masks, with $b=\lceil\log_2(p+1)\rceil$, such that each position bit is flipped by half of them, which form a balanced binary design~\citep{hedayat1999orthogonal}.
For example, $K=8$ gives $p=3$ position bits and $b=2$, and thus the $M=4$ masks 000, 110, 101, and 011.
Since the masks are distinct, each option visits $M$ distinct positions.

The relative order of two options is set by the highest position bit in which they differ, and half of the masks flip this bit, so each option precedes every other option in half of the Layouts.
Binary Balanced thus uses 4 Layouts for $4\le K \le 8$, 8 for $9\le K\le 128$, and 16 for $129\le K\le 2^{15}$.
For other $K$, we place the options on evenly spaced positions of the next power of two (details in Appendix~\ref{app:xor}).

\textbf{Errors of prior Layout sets.}
Unlike Binary Balanced, prior Layout sets designed empirically have a limited effect in reducing this error.
Forward/backward~\citep{jevone2026} reverses every pairwise order and removes the interactional error, but it places $o_i$ at only two positions.
Cyclic~\citep{zheng2024pride, zhang2026anyjev} places $o_i$ at all $K$ positions and removes the locational error, but it keeps the circular order of the options, so its interactional error remains.
We also construct Spaced cyclic, which computes the first $M\le K$ shifts of Cyclic$_{\mathrm{ES}}$~\citep{zhang2026anyjev} in parallel instead of stopping early sequentially, so its error is at least that of Cyclic.
Random takes $M$ of the $K!$ permutations at random and has a high sampling variance.
We note that Spaced cyclic and Random use the same number of Layouts $M=|\mathcal{D}|$ as Binary Balanced to match the condition.

\begin{figure*}[t]
\begin{minipage}[t]{0.485\textwidth}
\vspace{2pt}
\centering
\includegraphics[width=\linewidth]{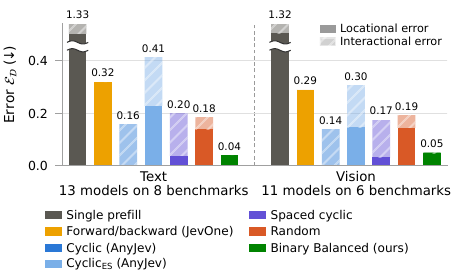}
\captionof{figure}{Measured error $\mathcal{E}_{\mathcal{D}}$ of each Layout set, split into the locational (solid) and interactional (hatched) errors.}
\label{fig:measured}
\end{minipage}
\hfill
\begin{minipage}[t]{0.485\textwidth}
\vspace{0pt}
\centering
\captionof{table}{Mean squared error of each Layout set under the order bias model, split into the locational ($\mathbb{E}[\bar{U}_{\mathcal{D}}^{\,2}]$) and interactional ($\mathbb{E}[\bar{T}_{\mathcal{D}}^{\,2}]$) errors (Eq.~\eqref{eq:decomp}). The number of Layouts of Binary Balanced, Spaced cyclic, and Random is matched to $M=2^{\lceil\log_2(\log_2 K+1)\rceil}$. The errors align with the measured errors of Figure~\ref{fig:measured} with Pearson of 0.98 and Spearman of 1.00 (details in Appendix~\ref{app:proof-agree}).}
\label{tab:theory}
\small
\setlength{\tabcolsep}{2.5pt}
\renewcommand{\arraystretch}{1.0}
\resizebox{\ifdim\width>\linewidth\linewidth\else\width\fi}{!}{%
\begin{tabular}{lcccc}
\toprule
Layout set & Layouts & Locational~$\downarrow$ & Interactional~$\downarrow$ & $K{=}64$~$\downarrow$ \\
\midrule
Single prefill & $1$ & $1$ & $\frac{1}{3}$ & 1.333 \\
Forward/backward & $2$ & $\frac{K-2}{2(K-1)}$ & $0$ & 0.492 \\
Cyclic & $K$ & $0$ & $\frac{K-1}{6K}$ & 0.164 \\
Spaced cyclic & $M$ & $\frac{K-M}{M(K-1)}$ & $\frac{K-2+K/M^2}{6(K-1)}$ & 0.278 \\
Random & $M$ & $\frac{K!-M}{M(K!-1)}$ & $\frac{K!-M}{3M(K!-1)}$ & 0.167 \\
Binary Balanced (ours) & $M$ & $\frac{K-M}{M(K-1)}$ & $0$ & 0.111 \\
\midrule
All Permutations & $K!$ & $0$ & $0$ & 0 \\
\bottomrule
\end{tabular}%
}
\end{minipage}
\end{figure*}

\textbf{Empirical analysis.}
We measure the two responses of text and vision models on each benchmark with $K\le64$ options from the scores of each request under all $K!$ Layouts, or 128 random Layouts when $K!>128$.
The locational response is the change in the score of an option with its position, and the interactional response is the change when another option moves from after to before it.
For each Layout set, we compute the fraction of each response that remains after averaging over its Layouts and substitute it into Eq.~\eqref{eq:decomp}, as presented in Figure~\ref{fig:measured}.
Binary Balanced has the smallest error on every model, lower even than Random with the same number of Layouts (details in Appendix~\ref{app:empirical}).

\textbf{Theoretical analysis.}
To explain these observations, we analyze the expected error of each Layout set under our order bias model, which assumes a general order bias for any given LLM.
To model the relative preference among positions, its locational response $U(r)$ is $+1$ at a preferred half of the positions and $-1$ at the other half, following a random Walsh pattern~\citep{walsh1923closed}.
To model the relative influence of preceding options, its interactional response $T_i(\pi)$ adds $+1$ when one random other option precedes $o_i$, $-1$ when another does, and $0$ for the remaining options (details in Appendix~\ref{app:proof-model}).
Averaging each response over all of its patterns gives $\mathbb{E}[U^2]=1$ and $\mathbb{E}[T_i^2]=1/3$.
Figure~\ref{fig:k4} illustrates both responses under the order bias model.
Here, we compute the errors of the Layout sets in closed form under this model, as shown in Table~\ref{tab:theory} (details in Appendix~\ref{app:proof-loc} and \ref{app:proof-int}), and the following proposition holds:
\begin{proposition}
\label{prop:binary}
Let $K=2^p\ge4$ and let the given order be uniformly random.
Under the order bias model, the expected error of Binary Balanced is $\frac{K-M}{M(K-1)}$, the smallest among the Layout sets in Table~\ref{tab:theory} other than All Permutations.
\end{proposition}
The error of Binary Balanced is the lowest, where the split of the measured errors in Figure~\ref{fig:measured} follows a similar trend (details in Appendix~\ref{app:proof-prop}).
Binary Balanced removes the interactional error that Cyclic keeps, and thus has a lower error than Cyclic at every $K$.
Random's score average matches that of All Permutations in expectation but has a high sampling variance from only $M$ of the $K!$ orders (details in Appendix~\ref{app:proof-biasvar}).
Unlike Random, Binary Balanced cancels the interactional error and leaves only a small locational bias, trading a small bias for a much lower variance~\citep{geman1992bias}.

\subsection{Cross-Layout KV Reuse}
\label{sec:kvreuse}

Given a Layout set, each Layout prefills the same option context, yet it is not directly sharable because positions and preceding contexts differ.
Hence, we propose cross-Layout KV reuse, which approximates the given Layout set by computing only $m'$ of the $M$ Layouts exactly and reusing their option KV cache for the others instead of recomputing them (Figure~\ref{fig:method}(b)).
Since all Layouts contain the same option texts in different orders, the KV cache of an option token differs across Layouts mainly through its position and the options that precede it.
Therefore, we average the keys before the position embedding~\citep{su2021roformer} and the values over the $m'$ exact Layouts, which averages out the effect of the preceding options.
We then apply the positional embedding of the target position in each remaining Layout to the averaged key.
The option-text tokens of the remaining $M-m'$ Layouts are thus omitted from the prefill (skipping their projections, attention queries, and feed-forward layers), and only their label and readout tokens are computed and attend to the Query KV cache and the constructed option KV cache.
Therefore, each Layout still contributes its own score to Eq.~\eqref{eq:average} while option computation scales with $m'$ instead of $M$.
We highlight that this construction does not depend on the permutation method, so cross-Layout KV reuse applies to other Layout sets beyond Binary Balanced.
We use $m'=4$ by default and fall back to exact computation when $M\le m'$ (details in Section~\ref{sec:exp-ablation}).

\subsection{Permutation-Aware Sparse Inference}
\label{sec:sparse}
As an exact inference backend, prior works naively share the Query prefix by running a separate prefill stage and reusing its KV cache, while the possible single-prefill alternatives either compute the attention between Layouts or do not exploit the structure of Layouts (Section~\ref{sec:bg-redundant}).
Hence, we propose permutation-aware sparse inference, which prefills the Query and all $M$ Layouts in a single prefill stage by exploiting the equal length of the Layouts, without changing their scores (Figure~\ref{fig:method}(c)).
Built on FlashAttention~\citep{dao2024flashattention2}, our kernel skips the attention between Layouts.
Since all Layouts have the same length, the Layout of each key tile follows from its position alone, so the kernel maps key tiles to Layouts statically, without a mask tensor or a per-token lookup.
Each query tile then reads keys from the boundary of its own Layout, and it loads only the Query and its own Layout (details in Appendix~\ref{app:arch}).
When combined with cross-Layout KV reuse, the key--value sequence still consists of $M$ equal-length Layouts, whereas the reused Layouts drop their option-text tokens from the query side and prefill only their label and readout tokens.
Therefore, as illustrated in Figure~\ref{fig:method}, \method{} builds the Binary Balanced Layouts, constructs the option KV cache of the other Layouts from a few exact ones, and scores all Layouts in one prefill.
\section{Experiments}
\label{sec:experiments}

\begin{figure*}[!t]
\centering
\includegraphics[width=\textwidth]{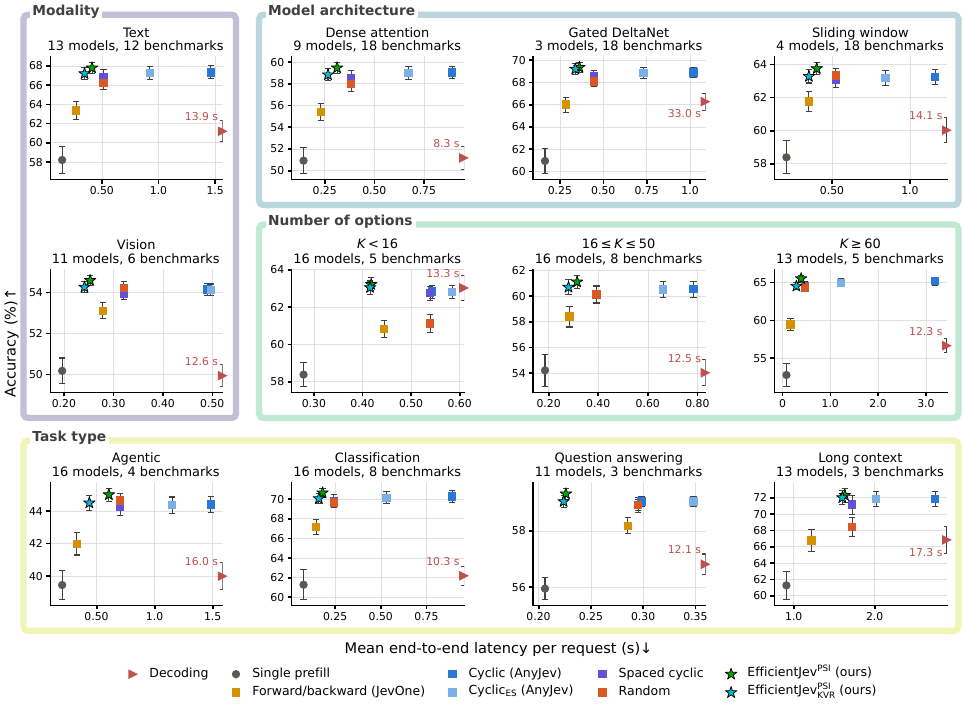}
\caption{Accuracy and end-to-end latency of each method, averaged within each group of modality, architecture, number of options, and task type. Although Decoding tends to be more accurate than Single prefill, it has substantially higher latency and is therefore drawn at the right edge, annotated with its latency. Our methods show the best accuracy--latency tradeoff in every group.}
\label{fig:main}
\end{figure*}

\subsection{Experimental Setup}
\label{sec:setup}

\textbf{Models and benchmarks.}
Table~\ref{tab:setup} summarizes the 16 open-weight models and 18 typed decision benchmarks we evaluate.
Each model is run on the benchmarks of the modalities it supports (details in Appendix~\ref{app:setup}).

\begin{table*}[t]
\centering
\caption{Evaluated models (16 models, 1.7B to 26B) and typed decision benchmarks (18 benchmarks, up to 150 options).}
\label{tab:setup}
\scriptsize
\setlength{\tabcolsep}{3pt}
\renewcommand{\arraystretch}{1.08}
\sbox{\setupA}{\begin{tabular}{llp{4.8cm}}
\toprule
\multicolumn{3}{l}{\textit{Models (5 families, 16 models)}} \\
\midrule
Architecture & Modality & Models \\
\midrule
Dense & Text & {\tiny Qwen3 (1.7B, 4B, 8B), Llama 3.2 (3B), Phi-4-mini} \\
 & Vision & {\tiny Qwen3-VL (2B, 4B), Llama 3.2 (11B-Vision)} \\
 & Both & {\tiny Ministral 3 (3B)} \\
Gated DeltaNet & Both & {\tiny Qwen3.5 (2B, 4B, 9B)} \\
Sliding window & Both & {\tiny Gemma 3 (4B), Gemma 4 (E2B, E4B, 26B-A4B)} \\
\bottomrule
\end{tabular}}%
\sbox{\setupB}{\begin{tabular}{llp{4.8cm}}
\toprule
\multicolumn{3}{l}{\textit{Benchmarks (4 task types, 18 benchmarks)}} \\
\midrule
Task type & Modality & Benchmarks \\
\midrule
Agentic & Text & {\tiny AgentDecisionBench, ToolRet, JevBench} \\
 & Vision & {\tiny Multimodal-Mind2Web} \\
Classification & Text & {\tiny HWU64, MASSIVE, CLINC150, Banking20, Banking77, Newsgroups20} \\
 & Vision & {\tiny DTD, Oxford-IIIT Pets} \\
Question answering & Vision & {\tiny GQA, MVBench, VideoMMMU} \\
Long context & Text & {\tiny LongBench (TREC, PR), MLDR} \\
\bottomrule
\end{tabular}}%
\setlength{\setupH}{\fpeval{0.97*\textwidth/(\wd\setupA/(\ht\setupA+\dp\setupA)+\wd\setupB/(\ht\setupB+\dp\setupB))}pt}%
\resizebox*{!}{\setupH}{\usebox{\setupA}}\hfill\resizebox*{!}{\setupH}{\usebox{\setupB}}
\end{table*}

\textbf{Baselines.}
Decoding generates a reasoning trace and the final answer.
Single prefill reads the decision on the given order (Section~\ref{sec:bg-readout}).
The permutation baselines are Forward/backward, Cyclic, and Cyclic$_{\mathrm{ES}}$ from prior works (Section~\ref{sec:bg-inference}), together with Spaced cyclic and Random, which we construct (Section~\ref{sec:decomp}), all with the prefix batching of prior works~\citep{yu2026visualjev, zhang2026anyjev}.
We report \method{} (using Binary Balanced Layouts) with \textbf{P}refix \textbf{B}atching, with \textbf{P}ermutation-aware \textbf{S}parse \textbf{I}nference, and with cross-Layout \textbf{KV R}euse at $m'=4$, denoted \method{}$^{\mathrm{PB}}$, \method{}$^{\mathrm{PSI}}$, and \method{}$^{\mathrm{PSI}}_{\mathrm{KVR}}$, respectively.
The first two produce the same scores, so we omit the superscript when reporting accuracy.
Token sampling and baseline settings are detailed in Appendix~\ref{app:setup}.

\textbf{Evaluation setup.}
We measure end-to-end per-request latency on an NVIDIA A100 GPU (40GB or 80GB) with our proposed kernel built on FlashAttention~\citep{dao2024flashattention2}.
We also validate our framework under concurrent serving scenarios with SGLang~\citep{zheng2024sglang} (Section~\ref{sec:exp-serving}).
We apply offline calibration to Single prefill and fit the stopping threshold of Cyclic$_{\mathrm{ES}}$ following~\citet{zhang2026anyjev}, where the threshold varies widely from 1.75 to 12.5 across the 16 models.
Permutation methods run without the offline calibration, since averaging over permuted Layouts already reduces the bias toward the label tokens, where calibration changes their accuracy by less than $0.6$ points.
Each test question is evaluated under five given orders, the original option order of the benchmark and four randomly sampled orders, for every model and method.
We report the mean accuracy with its standard deviation and the geometric mean over benchmarks or models.
Calibration details and GPU settings are presented in Appendix~\ref{app:setup}.

\subsection{Main Results}
\label{sec:exp-main}

\textbf{Accuracy and latency tradeoff.}
Figure~\ref{fig:main} demonstrates that \method{}$^{\mathrm{PSI}}$ achieves the highest accuracy and the best accuracy--latency tradeoff in every group (by modality, model architecture, number of options, and task type).
It matches or exceeds the accuracy of Cyclic and Cyclic$_{\mathrm{ES}}$ on 15 of the 16 models at 1.3 to 3.8$\times$ lower latency, and that of Decoding on 13 at 8.5 to 156$\times$ lower latency.
\method{}$^{\mathrm{PSI}}_{\mathrm{KVR}}$ changes the accuracy of \method{} by at most 1.3 points on every model and still matches or exceeds the accuracy of Cyclic in 7 of the 12 groups, at 1.9 to 4.6$\times$ lower latency.
The gains hold across model architectures and grow with the number of options $K$.
Single prefill is the least accurate, as offline calibration cannot remove per-request order bias.
Forward/backward with only two Layouts has high locational error, so it is the least accurate among the permutation methods, and also has high variance.
Cyclic and Cyclic$_{\mathrm{ES}}$ use more Layouts than ours but are less accurate, as their interactional error remains.
Although Cyclic$_{\mathrm{ES}}$ uses fewer Layouts than Cyclic, it reads them sequentially and is sometimes even slower.
Spaced cyclic and Random, with the same number of Layouts as Binary Balanced, show that empirically designed Layout sets do not sufficiently reduce the order bias error.
In contrast, Binary Balanced mitigates both errors with a few Layouts, consistent with Table~\ref{tab:theory} and Figure~\ref{fig:measured} (details in Appendix~\ref{app:results}).
Hence, in practice, \method{}$^{\mathrm{PSI}}$ is preferable for the highest accuracy or few short options, and \method{}$^{\mathrm{PSI}}_{\mathrm{KVR}}$ is preferable when there are many long options.

\begin{wrapfigure}{r}{\icmlcol}
\centering
\includegraphics[width=\linewidth]{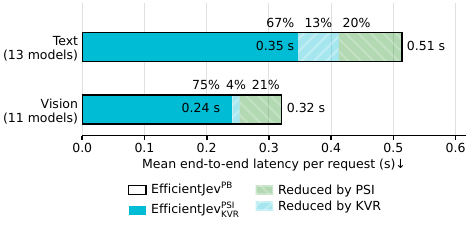}
\caption{End-to-end latency of \method{} with prefix batching (PB), permutation-aware sparse inference (PSI), and cross-Layout KV reuse (KVR), with percentages to that of PB.}
\label{fig:backends}
\end{wrapfigure}
\textbf{Inference acceleration.}
Figure~\ref{fig:backends} shows that our permutation-aware sparse inference reduces the latency of prefix batching on the same Binary Balanced Layouts by 20\%, and our cross-Layout KV reuse reduces it by a further 4 to 13\%.
A single prefill stage removes the launch cost of the second stage, which dominates with a short Query, and the copies of the Query KV cache for the batches, which dominate with a long Query.
For the same reason, \method{}$^{\mathrm{PSI}}$ is even faster than Forward/backward with prefix batching on short benchmarks, although it computes more Layouts.
Cross-Layout KV reuse removes the redundant option computation, so its saving is largest on benchmarks with long option lists, such as AgentDecisionBench and ToolRet (details in Appendix~\ref{app:cost}).

\newpage
\subsection{Ablations}
\label{sec:exp-ablation}

\begin{figure*}[t]
\begin{minipage}[b]{0.485\textwidth}
\centering
\includegraphics[width=\linewidth]{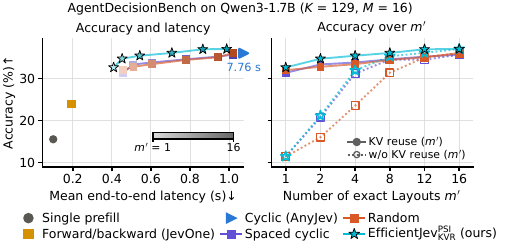}
\end{minipage}
\hfill
\begin{minipage}[b]{0.485\textwidth}
\centering
\includegraphics[width=\linewidth]{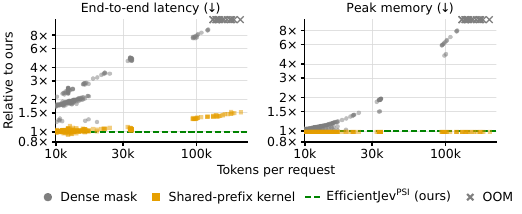}
\end{minipage}\\
\begin{minipage}[t]{0.485\textwidth}
\centering
\captionof{figure}{Accuracy and end-to-end latency with KV reuse as the number of exact Layouts $m'$ varies (left), and accuracy with and without KV reuse from $m'$ Layouts (right). While KV reuse also applies to other permutation methods, \method{}$^{\mathrm{PSI}}_{\mathrm{KVR}}$ remains Pareto-optimal at every $m'$. We use $m'=4$ by default, where the accuracy saturates.}
\label{fig:msweep}
\end{minipage}
\hfill
\begin{minipage}[t]{0.485\textwidth}
\centering
\captionof{figure}{End-to-end latency (left) and peak memory usage (right) of each inference backend, relative to those of our permutation-aware sparse inference (PSI) kernel on the same request, on the requests that are longer than 10k tokens, where the timing has less noise. Each point corresponds to one request.}
\label{fig:kernel}
\end{minipage}
\end{figure*}
\textbf{Number of exact Layouts in cross-Layout KV reuse.}
Figure~\ref{fig:msweep} (left) shows that, as $m'$ decreases, \method{}$^{\mathrm{PSI}}_{\mathrm{KVR}}$ keeps nearly the accuracy of all $M=16$ Layouts while only its latency falls, with a drop of 1.6 points at 45\% lower latency at $m'=4$.
Since its accuracy saturates at $m'=4$, we use $m'=4$ by default.
Compared to computing only $m'$ Layouts without reuse (right), KV reuse raises the accuracy of \method{} at every $m'<M$, by 21.2 points at $m'=1$ and 3.5 points at $m'=4$.
Hence, cross-Layout KV reuse lets a few exact Layouts stand in for the full Layout set at a fraction of its latency, which is also effective for other permutation methods, such as Spaced cyclic and Random, at every $m'<M$ (details in Appendix~\ref{app:kvreuse}).

\textbf{Kernel decomposition.}
Figure~\ref{fig:kernel} shows that our permutation-aware sparse kernel achieves lower end-to-end latency and peak memory than the other inference backends that can be modified to compute all Layouts in one prefill stage (Section~\ref{sec:sparse}), namely a dense mask and a shared-prefix kernel~\citep{zheng2024sglang} on the same Binary Balanced Layouts.
The dense mask computes the attention between Layouts and then masks it out, so it is slower and runs out of memory on the long inputs.
The shared-prefix kernel does not exploit the equal Layout length, so every query tile scans a full Layout-length window behind it and masks out keys from the preceding Layout, making it up to 1.5$\times$ slower on long Layouts.
We note that all of these backends produce the same scores (details in Appendix~\ref{app:cost}).

\begin{figure*}[t]
\begin{minipage}[b]{0.485\textwidth}
\centering
\includegraphics[width=\linewidth]{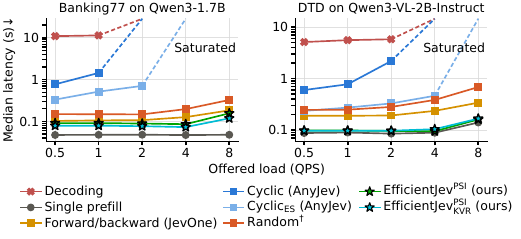}
\end{minipage}
\hfill
\begin{minipage}[b]{0.485\textwidth}
\centering
\includegraphics[width=\linewidth]{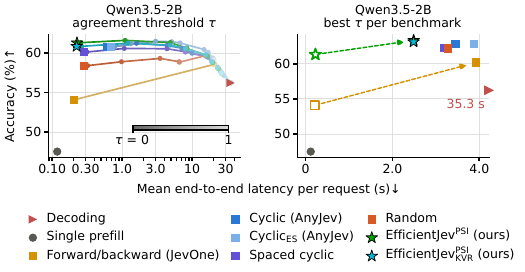}
\end{minipage}\\
\begin{minipage}[t]{0.485\textwidth}
\centering
\captionof{figure}{Median decision latency against the QPS in SGLang. $^{\dagger}$The results of Random are identical to Spaced cyclic, which has the same number of Layouts and inference backend.}
\label{fig:serving}
\end{minipage}
\hfill
\begin{minipage}[t]{0.485\textwidth}
\centering
\captionof{figure}{Accuracy and end-to-end latency with the Decoding fallback, as the agreement threshold $\tau$ for all benchmarks varies (left) and with the best $\tau$ for each method and benchmark (right).}
\label{fig:fallback-ablation}
\end{minipage}
\end{figure*}
\textbf{Concurrent serving.}
\label{sec:exp-serving}
Under concurrent serving, the single prefill stage of \method{}$^{\mathrm{PSI}}$ is more efficient than prefix batching, which waits for twice as many scheduling steps.
As shown in Figure~\ref{fig:serving}, \method{}$^{\mathrm{PSI}}$ has lower serving latency than Decoding and the permutation methods other than Forward/backward on nearly every benchmark.
Its advantage grows with the load, while Cyclic and Cyclic$_{\mathrm{ES}}$ saturate early (details in Appendix~\ref{app:serving}).

\textbf{Decoding fallback.}
\label{sec:exp-fallback}
Figure~\ref{fig:fallback-ablation} shows that \method{}$^{\mathrm{PSI}}$ keeps the best accuracy--latency tradeoff under the Decoding fallback of JEV-as-a-Judge~\citep{li2026judge}, which requires calibration for each benchmark (Appendix~\ref{app:fallback}).
Here, a decision is delegated to Decoding when its agreement, the ratio of Layouts whose decision equals the most frequent one, is below a threshold $\tau$.
With the best $\tau$ for each method and benchmark, \method{}$^{\mathrm{PSI}}$ remains more accurate than Cyclic with the fallback at 1.4$\times$ lower latency and than Decoding at 14$\times$ lower latency.
Since Forward/backward has only two Layouts, it gives only a few distinct points as $\tau$ varies and becomes the slowest permutation method due to frequent fallback (details in Appendix~\ref{app:fallback}).

\section{Future Work}
\label{sec:related}
We leave as future work the mechanism by which the attention of LLMs forms their preference among options and whether this mechanism explains why Binary Balanced outperforms Random beyond our order bias model (Appendix~\ref{app:proof-biasvar}).
As the prefill-only readout of \method{} remains accurate at the scale of edge models, we also leave as future work on-device agents built on it, which keep data private and avoid network latency~\citep{gunter2024apple, zhao2026mobilellmr2}.

\section{Conclusion}
\label{sec:conclusion}

In this work, we introduce \method{}, a novel data-free framework that reduces both the order bias and the inference cost of typed decisions.
We decompose the order bias error into locational and interactional errors, and show that Binary Balanced mitigates both with only $O(\log K)$ Layouts.
We further introduce cross-Layout KV reuse and permutation-aware sparse inference, which reduce the latency of a given Layout set and also apply to other permutation methods.
Across 16 models and 18 benchmarks, \method{} matches or exceeds the accuracy of Cyclic and Cyclic$_{\mathrm{ES}}$ on 15 of the 16 models at 1.3 to 3.8$\times$ lower latency, and that of Decoding on 13 models at 8.5 to 156$\times$ lower latency.
Overall, \method{} achieves both high accuracy and low latency in typed decisions without training or calibration.

\clearpage
\newpage
\bibliographystyle{assets/plainnat}
\bibliography{main}

\clearpage
\newpage
\beginappendix
\raggedbottom

\section{Permutation-Aware Post-Training}
\label{app:posttrain}

We compare Binary Balanced with decision models that are post-trained with permuted option orders, which learn to reduce the order bias during training, whereas Binary Balanced reduces it at inference.
Kev-4B is post-trained from Qwen3-4B-Base with permuted option orders and scores each option with a pointer head over per-option blocks~\citep{kev2026}.
It is trained on Banking77, TREC, AG News, DBpedia, and six other text classification and inference datasets.
Visual-Jev-4B is a LoRA adapter on Qwen3-VL-4B-Instruct, trained on GQA and SNLI-VE with shuffled options~\citep{yu2026visualjev}, and it supports at most 16 options.

\begin{figure}[H]
\centering
\includegraphics[width=1.0\textwidth]{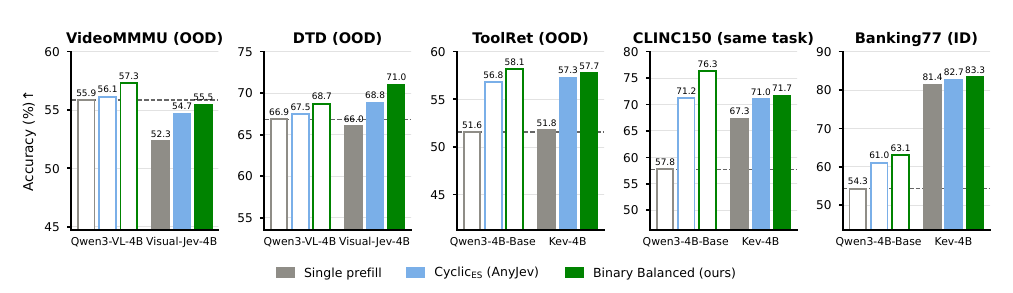}
\caption{Accuracy (\%) of two post-trained models (filled) and their backbones (open) with Single prefill (grey) and Binary Balanced (green), on benchmarks in (ID), sharing the task of (same task), or outside (OOD) the post-training data.}
\label{fig:app-posttrain}
\end{figure}

We evaluate benchmarks in the post-training data (ID), benchmarks of the same task as the post-training data with different contexts (same task), and benchmarks outside it (OOD).
Each model uses its released prompt format and scoring, and the post-trained models run without calibration.
As shown in Figure~\ref{fig:app-posttrain}, post-training raises the accuracy of Single prefill on the ID and same-task benchmarks, but lowers it on two of the three OOD benchmarks.
Moreover, the order bias remains after post-training, and Binary Balanced adds accuracy to both the backbone and the post-trained model.
Hence, post-training adapts a model to its training data, whereas online permutation reduces the order bias that remains at inference, so online permutation remains effective on post-trained models as an orthogonal method.

\clearpage
We also compare Binary Balanced with an order-invariant architecture, candidate-independent (CI) block-causal attention~\citep{amit2026blockcausal}.
CI blocks attention between options, resets their positions, and scores them with a trained head, and its released Qwen3-4B model is trained on decision data including Open-Jev and tool calling (xLAM, ToolACE).
Each option thus attends only to the shared context and not to the other options, so CI scores each option on its own.
However, CI is then unaware of the other options when scoring each one and cannot weigh an option against its alternatives, which a choice among similar options often requires.

\begin{figure}[H]
\centering
\includegraphics[width=1.0\textwidth]{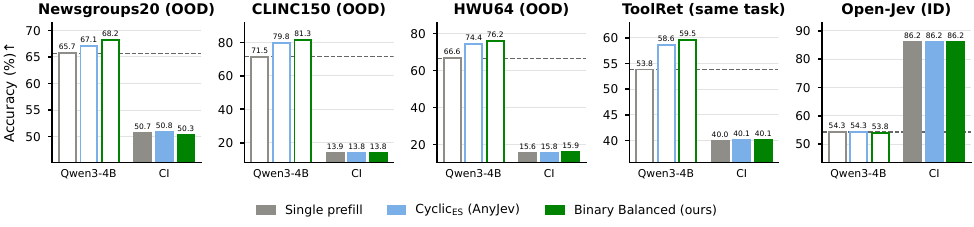}
\caption{Accuracy (\%) of candidate-independent (CI) block-causal attention~\citep{amit2026blockcausal} and its backbone Qwen3-4B, as in Figure~\ref{fig:app-posttrain}.}
\label{fig:app-posttrain-ci}
\end{figure}

As shown in Figure~\ref{fig:app-posttrain-ci}, CI is accurate on its ID benchmark, but falls far below Single prefill on its backbone on the OOD benchmarks and even on the same task.
Since CI removes the interaction between options by design, online permutation barely changes its accuracy, whereas Binary Balanced raises the accuracy of the backbone and is the most accurate method on these OOD and same-task benchmarks.
Prior work also reports lower accuracy outside the training data for CI~\citep{amit2026blockcausal} and for other post-trained decision models~\citep{li2026llmasjev, kumar2026finance}, which relates to forgetting~\citep{mccloskey1989catastrophic, kirkpatrick2017overcoming}.
Hence, an order-invariant architecture removes the order bias at the cost of the generality of the backbone, whereas online permutation reduces it on the unchanged backbone.

\clearpage
\section{Order Bias Model and Error Decomposition}
\label{app:proof}

\subsection{Error Decomposition}
\label{app:proof-decomp}

Throughout this appendix, we fix the target option $o_i$, let the given order $\pi_0$ be uniformly random over its $K!$ orders, and write $r_0=\rho_i(\pi_0)$ for the given position of $o_i$, its position in the given order.
With $T_{j\to i}$ the change when $o_j$ moves from after to before $o_i$, the score of $o_i$ under a Layout $\pi$ is (Section~\ref{sec:decomp}):
\begin{equation}
\begin{aligned}
\tilde{s}_i(\pi) &= \mu_i + U\big(\rho_i(\pi)\big) + T_i(\pi),\\
T_i(\pi) &= \textstyle\sum_{j\neq i}T_{j\to i}\,\mathbb{I}\big[\rho_j(\pi)<\rho_i(\pi)\big]
\end{aligned}
\label{eq:model}
\end{equation}
For a given model and Query, under causal attention, the hidden states of $o_i$ in a Layout $\pi$ depend only on its position and on the set of options that precede it,
\begin{equation}
h_i(\pi)=f\big(\rho_i(\pi),\,\{o_j:\rho_j(\pi)<\rho_i(\pi)\}\big),
\label{eq:causal}
\end{equation}
so the locational response depends only on $\rho_i(\pi)$, the interactional response $T_{j\to i}$ only on whether $o_j$ precedes $o_i$, and neither on the given order $\pi_0$.

\textbf{Normalization of the interactional response.}
The effect $T_{j\to i}$ of each preceding option on $o_i$ is not known in advance, so we split it into the part shared by all options, $\bar{c}=\frac{1}{K-1}\sum_{j\neq i}T_{j\to i}$, and the deviation $T_{j\to i}-\bar{c}$.
The shared part contributes $\bar{c}\sum_{j\neq i}\mathbb{I}[\rho_j(\pi)<\rho_i(\pi)]=\bar{c}\,\rho_i(\pi)$ to $T_i(\pi)$, since the sum counts the options that precede $o_i$, which equals its position.
It thus depends only on the position of $o_i$, not on which options precede it, so we absorb it into the locational response by replacing $U(r)$ with $U(r)+\bar{c}\,r$ and $T_{j\to i}$ with $T_{j\to i}-\bar{c}$, which leaves every score unchanged.
After this replacement, $\sum_{j\neq i}T_{j\to i}=0$, so $T_i$ averages to zero at every position (Lemma~\ref{lem:energy}) and is uncorrelated with $U$ for any Layout set of fixed position maps (Lemma~\ref{lem:decomp}).

\begin{lemma}
\label{lem:energy}
Let $\sum_{j\neq i}T_{j\to i}=0$ and let $\pi$ be a uniformly random Layout.
Then $\mathbb{E}[T_i(\pi)^2]=\frac{1}{6}\sum_{j\neq i}T_{j\to i}^2$, and $\mathbb{E}[T_i(\pi)\mid\rho_i(\pi)=r]=0$ for every position $r$.
\end{lemma}
\begin{proof}
In a uniformly random Layout, another option $o_j$ precedes $o_i$ with probability $1/2$, and two other options $o_j$ and $o_l$ both precede $o_i$ with probability $1/3$, since $o_i$ is last in two of the six relative orders of the three options.
Writing $T_j$ for $T_{j\to i}$,
\begin{equation*}
\mathbb{E}[T_i^2]=\frac{1}{2}\sum_{j}T_j^2+\frac{1}{3}\sum_{j\neq l}T_jT_l=\frac{1}{2}\sum_{j}T_j^2+\frac{1}{3}\Big[\Big(\sum_j T_j\Big)^2-\sum_j T_j^2\Big]=\frac{1}{6}\sum_j T_j^2.
\end{equation*}
Given $\rho_i(\pi)=r$, each other option precedes $o_i$ with probability $r/(K-1)$, so $\mathbb{E}[T_i\mid\rho_i=r]=\frac{r}{K-1}\sum_j T_j=0$.
\end{proof}

\begin{lemma}
\label{lem:decomp}
Let $\mathcal{D}$ consist of $M$ fixed position maps $\sigma_1,\dots,\sigma_M$ applied to the given order, so that the option at given position $q$ is placed at position $\sigma_k(q)$ in the $k$-th Layout.
Then $\mathbb{E}[\bar{U}_{\mathcal{D}}\bar{T}_{\mathcal{D}}]=0$, and $\mathcal{E}_{\mathcal{D}}=\mathbb{E}[\bar{U}_{\mathcal{D}}^{\,2}]+\mathbb{E}[\bar{T}_{\mathcal{D}}^{\,2}]$.
\end{lemma}
\begin{proof}
By Eq.~\eqref{eq:model}, $\bar{s}_i-\mu_i=\bar{U}_{\mathcal{D}}+\bar{T}_{\mathcal{D}}$.
Given $r_0$, the target positions $\sigma_k(r_0)$ are fixed, so $\bar{U}_{\mathcal{D}}$ depends only on $r_0$ and $U$.
The other options occupy the remaining $K-1$ given positions in a uniformly random order.
In the $k$-th Layout, an option at given position $q$ precedes $o_i$ when $\sigma_k(q)<\sigma_k(r_0)$, which holds for exactly $\sigma_k(r_0)$ of the $K-1$ positions $q\neq r_0$.
Each other option therefore precedes $o_i$ with probability $\sigma_k(r_0)/(K-1)$, and $\mathbb{E}[T_i(\pi_k)\mid r_0]=\frac{\sigma_k(r_0)}{K-1}\sum_j T_{j\to i}=0$.
Since neither response depends on the given order (Eq.~\eqref{eq:causal}), conditioning on $U$ leaves the other options in a uniformly random order, so $\mathbb{E}[\bar{U}_{\mathcal{D}}\bar{T}_{\mathcal{D}}\mid r_0,U]=\bar{U}_{\mathcal{D}}\,\mathbb{E}[\bar{T}_{\mathcal{D}}\mid r_0]=0$.
\end{proof}

\subsection{Binary Balanced Construction}
\label{app:xor}

For $K=2^p$, Binary Balanced assigns the $b$-bit binary representations $c_1,\dots,c_p$ of $1,\dots,p$ to the $p$ position bits, with $b=\lceil\log_2(p+1)\rceil$, and uses the $M=2^b$ masks $m_u$ for $u\in\{0,1\}^b$, whose $t$-th bit is $\langle u,c_t\rangle \bmod 2$, so bit $t$ is flipped when $u$ and $c_t$ share an odd number of ones.
For $K$ that is not a power of two, let $N=2^{\lceil\log_2K\rceil}$.
We place the option at given position $r$ on the slot $v_r=\lfloor rN/K\rfloor$, apply the masks for $N$ to the slots, and list the options in the order of their masked slots.
The number of Layouts is that of $N$, for example $M=8$ for $K\in\{20,30,37,47,50,60,77\}$ and $M=16$ for $K\in\{129,150\}$.
For $K=3$, we use the first three of the four Layouts, which leaves a small interactional error.

\subsection{Measured Locational and Interactional Responses}   
\label{app:empirical}

This section details how we measure the order bias error in Figure~\ref{fig:measured}, and Table~\ref{tab:app-empirical} gives the result of each model.
Throughout the appendix, bold and underline mark the best and second-best value among the compared methods, such as the highest accuracy or the lowest error or latency.
Due to limited compute, for each benchmark we score 8 requests under 128 uniformly random Layouts each, or under all $K!$ Layouts when $K!\le128$.
We measure every model on each of its benchmarks with at most 64 options, so that each option is placed at every position at least twice on average among the 128 Layouts.
This includes 8 text benchmarks for the 13 text models and 6 vision benchmarks for the 11 vision models.

We estimate $U(r)$ as the mean score of $o_i$ over the Layouts that place it at position $r$ minus its mean over all Layouts, and $T_{j\to i}$ as the mean score of $o_i$ when $o_j$ precedes it minus the mean when $o_j$ follows it, at the same position of $o_i$ and averaged over positions.
For each Layout set, $\lambda_{\mathcal{D}}=\mathbb{E}[\bar{U}_{\mathcal{D}}^{\,2}]/\mathbb{E}[U^2]$ and $\tau_{\mathcal{D}}=\mathbb{E}[\bar{T}_{\mathcal{D}}^{\,2}]/\mathbb{E}[T_i^2]$ are the fractions of the two responses that remain after averaging, computed over 20 random given orders for $\lambda_{\mathcal{D}}$ and exactly for $\tau_{\mathcal{D}}$.
For Cyclic$_{\mathrm{ES}}$, the Layouts are the shifts that it reads for each datapoint.
To compare the two fractions that largely differ across the benchmarks and models on a common scale, we normalize the locational response to a unit mean square over positions and the interactional response to a unit contrast, in which one other option raises the score of $o_i$ by one and another lowers it by one.
By Lemma~\ref{lem:energy}, a unit contrast has $\mathbb{E}[T_i^2]=\frac{1}{6}(1^2+1^2)=\frac{1}{3}$ under a uniformly random Layout, so Eq.~\eqref{eq:decomp} gives $\mathcal{E}_{\mathcal{D}}=\lambda_{\mathcal{D}}+\tau_{\mathcal{D}}/3$, and a single Layout has $\mathcal{E}_{\mathcal{D}}=4/3$.
We average $\mathcal{E}_{\mathcal{D}}$ over the benchmarks of each model and over the models of each modality.

Binary Balanced gives the smallest error on all 24 model--modality evaluations and \method{}$_{\mathrm{KVR}}$ the second smallest, consistent with Table~\ref{tab:theory}.
Cyclic$_{\mathrm{ES}}$ stops before it reads all $K$ shifts, so it keeps part of the locational error that Cyclic removes. 
Binary Balanced also gives the smallest error with the unweighted sum $\lambda_{\mathcal{D}}+\tau_{\mathcal{D}}$, as detailed in Table~\ref{tab:app-agree}.

\begin{table}[H]
\centering
\caption{Error $\mathcal{E}_{\mathcal{D}}=\lambda_{\mathcal{D}}+\tau_{\mathcal{D}}/3$ obtained by measuring the locational and interactional responses, averaged over the benchmarks. \method{}$_{\mathrm{KVR}}$ uses $m'=4$.}
\label{tab:app-empirical}
\renewcommand{\arraystretch}{0.8}
\small
\resizebox{\ifdim\width>\linewidth\linewidth\else\width\fi}{!}{%
\begin{tabular}{lcccccccc}
\toprule
Model~$\downarrow$ & \shortstack{Single\\prefill} & \shortstack{Forward/\\backward\\(JevOne)} & \shortstack{Cyclic\\(AnyJev)} & \shortstack{Cyclic$_{\mathrm{ES}}$\\(AnyJev)} & \shortstack{Spaced\\cyclic} & Random & \shortstack{Binary\\Balanced} & \shortstack{Binary\\Balanced$_{\mathrm{KVR}}$} \\
\midrule
\multicolumn{9}{l}{\textit{Text (13 models, 8 benchmarks)}} \\
Qwen3-1.7B & 1.322 & 0.282 & 0.156 & 0.318 & 0.190 & 0.182 & \textbf{0.023} & \underline{0.035} \\
Qwen3-4B & 1.295 & 0.349 & 0.156 & 0.418 & 0.212 & 0.182 & \textbf{0.052} & \underline{0.064} \\
Qwen3-8B & 1.328 & 0.313 & 0.156 & 0.441 & 0.180 & 0.181 & \textbf{0.022} & \underline{0.033} \\
Qwen3.5-2B & 1.338 & 0.247 & 0.156 & 0.402 & 0.198 & 0.182 & \textbf{0.044} & \underline{0.056} \\
Qwen3.5-4B & 1.324 & 0.375 & 0.156 & 0.524 & 0.190 & 0.184 & \textbf{0.053} & \underline{0.065} \\
Qwen3.5-9B & 1.322 & 0.349 & 0.156 & 0.507 & 0.187 & 0.187 & \textbf{0.059} & \underline{0.071} \\
Gemma-3-4B-it & 1.344 & 0.211 & 0.156 & 0.288 & 0.185 & 0.184 & \textbf{0.019} & \underline{0.031} \\
Gemma-4-E2B-it & 1.304 & 0.326 & 0.156 & 0.439 & 0.194 & 0.185 & \textbf{0.034} & \underline{0.045} \\
Gemma-4-E4B-it & 1.336 & 0.364 & 0.156 & 0.507 & 0.227 & 0.187 & \textbf{0.049} & \underline{0.061} \\
Gemma-4-26B-A4B-it & 1.347 & 0.389 & 0.156 & 0.547 & 0.200 & 0.183 & \textbf{0.042} & \underline{0.054} \\
Ministral-3-3B-Instruct-2512 & 1.335 & 0.310 & 0.156 & 0.385 & 0.200 & 0.185 & \textbf{0.035} & \underline{0.046} \\
Phi-4-mini-instruct & 1.341 & 0.312 & 0.156 & 0.323 & 0.208 & 0.182 & \textbf{0.032} & \underline{0.043} \\
Llama-3.2-3B-Instruct & 1.325 & 0.321 & 0.156 & 0.243 & 0.192 & 0.185 & \textbf{0.049} & \underline{0.060} \\
Average & 1.328 & 0.319 & 0.156 & 0.411 & 0.197 & 0.184 & \textbf{0.039} & \underline{0.051} \\
\midrule
\multicolumn{9}{l}{\textit{Vision (11 models, 6 benchmarks)}} \\
Qwen3-VL-2B-Instruct & 1.320 & 0.218 & 0.144 & 0.269 & 0.161 & 0.207 & \textbf{0.022} & \underline{0.029} \\
Qwen3-VL-4B-Instruct & 1.290 & 0.275 & 0.142 & 0.375 & 0.187 & 0.202 & \textbf{0.049} & \underline{0.056} \\
Qwen3.5-2B & 1.317 & 0.250 & 0.140 & 0.340 & 0.188 & 0.198 & \textbf{0.029} & \underline{0.036} \\
Qwen3.5-4B & 1.355 & 0.416 & 0.142 & 0.320 & 0.181 & 0.195 & \textbf{0.067} & \underline{0.074} \\
Qwen3.5-9B & 1.306 & 0.278 & 0.136 & 0.342 & 0.168 & 0.186 & \textbf{0.052} & \underline{0.059} \\
Gemma-3-4B-it & 1.313 & 0.255 & 0.132 & 0.195 & 0.164 & 0.187 & \textbf{0.059} & \underline{0.066} \\
Gemma-4-E2B-it & 1.373 & 0.283 & 0.143 & 0.250 & 0.177 & 0.197 & \textbf{0.050} & \underline{0.057} \\
Gemma-4-E4B-it & 1.316 & 0.318 & 0.136 & 0.308 & 0.163 & 0.190 & \textbf{0.068} & \underline{0.075} \\
Gemma-4-26B-A4B-it & 1.329 & 0.344 & 0.135 & 0.384 & 0.169 & 0.183 & \textbf{0.059} & \underline{0.066} \\
Ministral-3-3B-Instruct-2512 & 1.295 & 0.340 & 0.133 & 0.267 & 0.182 & 0.174 & \textbf{0.063} & \underline{0.070} \\
Llama-3.2-11B-Vision-Instruct & 1.302 & 0.198 & 0.138 & 0.304 & 0.168 & 0.194 & \textbf{0.037} & \underline{0.044} \\
Average & 1.320 & 0.289 & 0.138 & 0.305 & 0.173 & 0.192 & \textbf{0.050} & \underline{0.058} \\
\bottomrule
\end{tabular}}
\end{table}

\subsection{Order Bias Model}
\label{app:proof-model}

To analyze the order bias model in detail, we take $K=2^p$ options and specify the two responses as follows, where $\langle k,r\rangle$ is the parity of the bitwise AND of two integers $k$ and $r$.

\textbf{Locational response.}
The positions that a model prefers are not known in advance, so we take $U$ as a random pattern over positions and expand it in the Walsh basis~\citep{walsh1923closed}, which spans every pattern of $K=2^p$ positions and matches the binary structure of Binary Balanced.
$U(r)=\epsilon\,w_k(r)$, where $w_k(r)=(-1)^{\langle k,r\rangle}$ is the Walsh function with a nonzero index $k\in\{1,\dots,K-1\}$, and $k$ and the sign $\epsilon\in\{-1,+1\}$ are uniform and independent of the given order.
Every such pattern takes the value $+1$ at $K/2$ positions and $-1$ at the others, so $\sum_r U(r)=0$ and $\frac{1}{K}\sum_r U(r)^2=1$.
By the orthogonality of the Walsh functions,
\begin{equation}
\mathbb{E}\big[U(r)U(t)\big]=\frac{1}{K-1}\sum_{k=1}^{K-1}w_k(r)\,w_k(t)=\frac{K\,\mathbb{I}[r=t]-1}{K-1}.
\label{eq:app-ucov}
\end{equation}

\textbf{Interactional response.}
Which options affect $o_i$ is not known in advance, and after the normalization of Section~\ref{app:proof-decomp} the effects sum to zero, $\sum_{j\neq i}T_{j\to i}=0$.
Every such pattern is a sum of unit contrasts, in which one option raises the score of $o_i$ and another lowers it by the same amount, so we take a unit contrast between two options chosen uniformly.
That is, $T_{a\to i}=1$ and $T_{b\to i}=-1$ for two distinct options $o_a,o_b\neq o_i$, and $T_{j\to i}=0$ for the other options.
For this unit contrast, $\sum_j T_{j\to i}^2=2$, so $\mathbb{E}[T_i^2]=1/3$ by Lemma~\ref{lem:energy}.
Equivalently, $T_i^2=1$ exactly when $o_i$ lies between $o_a$ and $o_b$, which holds in two of the six relative orders of the three options.
A single Layout therefore has the expected squared error $\mathbb{E}[U^2]+\mathbb{E}[T_i^2]=4/3$.
Figure~\ref{fig:k4} in Section~\ref{sec:decomp} illustrates both responses for $K=4$ with a Forward/backward Layout set.

\subsection{Locational Error of Layouts}
\label{app:proof-loc}

We derive the locational error of each Layout set from the number of distinct positions it places $o_i$ at.

\begin{lemma}
\label{lem:loc}
If $o_i$ occupies $m$ distinct positions, each in $M/m$ of the Layouts, then $\mathbb{E}[\bar{U}_{\mathcal{D}}^{\,2}]=\frac{K-m}{m(K-1)}$.
\end{lemma}
\begin{proof}
Let $r_1,\dots,r_m$ be the distinct positions.
By Eq.~\eqref{eq:app-ucov}, the $m$ diagonal terms are $1$ and $m(m-1)$ others are $-\frac{1}{K-1}$, so
\begin{equation*}
\mathbb{E}[\bar{U}_{\mathcal{D}}^{\,2}]=\frac{1}{m^2}\sum_{k,l}\mathbb{E}[U(r_k)U(r_l)]=\frac{1}{m^2}\Big[m-\frac{m(m-1)}{K-1}\Big]=\frac{K-m}{m(K-1)}.
\end{equation*}
\end{proof}
Single prefill has $m=1$ and Cyclic has $m=K$.
Forward/backward places $o_i$ at $r_0$ and $K-1-r_0$, which differ since $K$ is even, so $m=2$.
Binary Balanced applies $M$ distinct masks, where $M$ is determined by $K$ (Section~\ref{sec:binary}), and Spaced cyclic shifts by multiples of $K/M$ with the same $M$, so both have $m=M$.
Random also uses $M$ distinct Layouts drawn uniformly without replacement.
Over all $K!$ Layouts, $U(\rho_i(\pi))$ has mean zero and mean square 1, and for $M$ values drawn without replacement from a population of size $K!$, the variance of their average is the population variance times $\frac{K!-M}{M(K!-1)}$.
The locational error of Random is therefore $\frac{K!-M}{M(K!-1)}$.

\subsection{Interactional Error of Layouts}
\label{app:proof-int}

We derive the interactional error of each Layout set from how often each other option precedes $o_i$ across its Layouts.

\begin{lemma}
\label{lem:int}
(a) If every other option precedes $o_i$ in exactly half of the Layouts for every given order, then $\bar{T}_{\mathcal{D}}=0$.
(b) For Cyclic, $\mathbb{E}[\bar{T}_{\mathcal{D}}^{\,2}]=\frac{K-1}{6K}$.
(c) For Spaced cyclic with $M$ Layouts, $\mathbb{E}[\bar{T}_{\mathcal{D}}^{\,2}]=\frac{K-2+K/M^2}{6(K-1)}$.
\end{lemma}
\begin{proof}
(a) Let $f_j$ be the fraction of Layouts in which $o_j$ precedes $o_i$, so that $\bar{T}_{\mathcal{D}}=\sum_j T_{j\to i}\,f_j$.
If $f_j=1/2$ for every $j$, then $\bar{T}_{\mathcal{D}}=\frac{1}{2}\sum_j T_{j\to i}=0$.

(b) An option at circular distance $d\in\{1,\dots,K-1\}$ from $o_i$ in the given order, namely $r_0-q\equiv d \pmod K$, precedes $o_i$ in $K-d$ of the $K$ cyclic shifts.
The fractions $f_j$ are therefore the values $w_d=(K-d)/K$.
Since the given order is uniform, the $N=K-1$ other options are assigned to these values uniformly without replacement.
For coefficients that sum to zero, such a uniform assignment $\tau$ gives~\citep{dasgupta2008asymptotic}
\begin{equation}
\mathbb{E}\Big[\Big(\sum_j T_{j\to i}\,w_{\tau(j)}\Big)^2\Big]=\frac{\sum_j T_{j\to i}^2}{N-1}\sum_{d=1}^{N}(w_d-\bar{w})^2.
\label{eq:app-assign}
\end{equation}
The values $w_d$ are $1/K,\dots,N/K$, so $\sum_d(w_d-\bar{w})^2=N(N^2-1)/(12K^2)$.
With $\sum_j T_{j\to i}^2=2$, Eq.~\eqref{eq:app-assign} gives
\begin{equation*}
\mathbb{E}[\bar{T}_{\mathcal{D}}^{\,2}]=\frac{2}{N-1}\cdot\frac{N(N^2-1)}{12K^2}=\frac{N(N+1)}{6K^2}=\frac{K-1}{6K}.
\end{equation*}

(c) Let $L=K/M$, so that the shifts are $0,L,\dots,(M-1)L$, and let $u=r_0 \bmod L$ be the phase of the target.
Over the $K-1$ other given positions, the fractions $f_j$ are $1$ at $u$ positions, $a/M$ at $L$ positions for each $a=1,\dots,M-1$, and $0$ at $L-1-u$ positions.
Hence $\sum f=u+L(M-1)/2$ and $\sum f^2=u+L(M-1)(2M-1)/(6M)$.
Applying Eq.~\eqref{eq:app-assign} with $N=K-1$ and averaging over the uniform phase $u\in\{0,\dots,L-1\}$ gives
\begin{equation*}
\mathbb{E}[\bar{T}_{\mathcal{D}}^{\,2}]=\frac{2}{K-2}\,\mathbb{E}_u\Big[\sum f^2-\frac{(\sum f)^2}{K-1}\Big]=\frac{K-2+K/M^2}{6(K-1)}.
\end{equation*}
\end{proof}
Forward/backward satisfies (a) because the reversed order flips every pairwise order. Random draws its Layouts at random instead of applying fixed position maps, so we derive the total error of Random as below.

\begin{lemma}
\label{lem:random}
Let Random use $M$ distinct Layouts drawn uniformly without replacement. Then
\begin{equation*}
\mathbb{E}[(\bar{s}_i-\mu_i)^2]=\frac{K!-M}{M(K!-1)}+\frac{1}{3}\cdot\frac{K!-M}{M(K!-1)}=\frac{4(K!-M)}{3M(K!-1)}.
\end{equation*}
\end{lemma}
\begin{proof}
By Lemma~\ref{lem:energy}, $T_i(\pi)$ has mean zero and mean square $1/3$ over all $K!$ Layouts and is uncorrelated with $U(\rho_i(\pi))$.
The argument of Section~\ref{app:proof-loc} therefore gives the interactional part in the same form as the locational part, scaled by $1/3$.
\end{proof}
The averaged score of Random matches $\mu_i$ in expectation, so its error is entirely variance~\citep{geman1992bias}.
Using the given order and $M-1$ random Layouts gives the same law, since the given order is itself uniform.

\subsection{Proof of Proposition~\ref{prop:binary}}
\label{app:proof-prop}

\textbf{Error of Binary Balanced.}
We first show the two properties of the Binary Balanced Layouts of Section~\ref{app:xor} that give its error.
\begin{lemma}
\label{lem:masks}
For $K=2^p$, the $M=2^b$ masks are distinct, and each option precedes every other option in exactly half of the Binary Balanced Layouts.
\end{lemma}
\begin{proof}
The map $u\mapsto m_u$ is linear over $\mathrm{GF}(2)$.
Since $2^{b-1}\le p$, the vectors $c_t$ include the binary representations of $1,2,4,\dots,2^{b-1}$, which span $\{0,1\}^b$, so the map is injective and the $M$ masks are distinct.
For two options at positions $x\neq y$, the positions after a mask $m$ are $x\oplus m$ and $y\oplus m$, which differ in the same bits as $x$ and $y$.
Their relative order is determined by the highest such bit $h$, and it flips exactly when bit $h$ of $m$ is 1.
Since $c_h$ is nonzero, $u\mapsto\langle u,c_h\rangle \bmod 2$ takes the value 1 for exactly half of the $u$.
\end{proof}
For $K$ that is not a power of two, the slots are distinct, so Lemma~\ref{lem:masks} applies to every pair of options and the interactional error remains zero.
Hence, for $K=2^p$, Binary Balanced places $o_i$ at $M$ distinct positions, each in one Layout, and every other option precedes $o_i$ in exactly half of the Layouts, so Lemmas~\ref{lem:loc} and~\ref{lem:int}(a) give its error
\begin{equation*}
\mathcal{E}_{\mathrm{BB}}=\frac{K-M}{M(K-1)}+0=\frac{K-M}{M(K-1)}.
\end{equation*}

The order bias model takes the locational response as a random Walsh pattern, but a measured locational response is often smooth in the position, so we also show that Binary Balanced removes its low-degree components exactly.

\begin{lemma}
\label{lem:smooth}
For $K=2^p\ge4$, every position bit is flipped by exactly half of the Binary Balanced masks, and every pair of position bits takes each of the values $00$, $01$, $10$, and $11$ under exactly $M/4$ masks.
Hence the average over the $M$ Layouts of any locational response of degree at most two in the position bits, in particular any linear or quadratic function of the position, is the same for every option.
\end{lemma}
\begin{proof}
The mask bits $t$ and $t'$ are $\langle u,c_t\rangle$ and $\langle u,c_{t'}\rangle$.
Since $c_t$ and $c_{t'}$ are distinct and nonzero, they are linearly independent over $\mathrm{GF}(2)$, so the pair takes each of the four values for $M/4$ of the $u$.
The position bits of $o_i$ are $r_{0,j}\oplus m_{u,j}$, so over the masks the mean of each bit is $1/2$ and the mean of each product of two bits is $1/4$, regardless of $r_0$.
A position $r=\sum_j 2^j r_j$ has degree one in the bits, and $r^2$ has degree two.
\end{proof}
The measured locational response of Section~\ref{app:empirical} is smooth in the position: its linear and quadratic components make up 53.0\% of $\mathbb{E}[U^2]$ on text and 66.7\% on vision.
Lemma~\ref{lem:smooth} removes both exactly when $K$ is a power of two, and for the other numbers of options with $K\ge16$ it still removes the linear component exactly and leaves at most 0.52\% of the quadratic component.
Binary Balanced therefore leaves 3.9\% of the locational response on text and 4.7\% on vision, about a third of Random with the same number of Layouts (13.8\% and 14.5\%).

\textbf{Comparison with other Layout sets.}
By Sections~\ref{app:proof-loc} and~\ref{app:proof-int} and the error of Binary Balanced above, the order bias errors of the Layout sets compare with that of Binary Balanced with $M\ge4$, as follows.
\begin{itemize}
\item Single prefill: $\frac{K-M}{M(K-1)}<1<\frac{4}{3}$.
\item Forward/backward: if $M>2$, $\frac{K-M}{M(K-1)}<\frac{K-2}{2(K-1)}$.
\item Cyclic: for $K=4$, $M=K$, so Binary Balanced has zero error while Cyclic has $\frac{1}{8}$. For $K=8$, $\frac{1}{7}<\frac{7}{48}$. For $K\ge16$, $\frac{K-M}{M(K-1)}<\frac{1}{M}\le\frac{1}{8}<\frac{K-1}{6K}$.
\item Spaced cyclic with the same $M$: it has the same locational error and a positive interactional error.
\item Random with the same $M$: $\frac{N-M}{N-1}$ increases with $N$ for $M>1$, and $K!>K$, so the locational error of Binary Balanced is below that of Random, which also has a positive interactional error.
\end{itemize}
Thus Binary Balanced has the smallest error among the Layout sets in Table~\ref{tab:theory} other than All, and its error is below the variance of Random with the same number of Layouts.
\qed

Comparing Cyclic with Random using the same $K$ Layouts, $\frac{K-1}{6K}>\frac{4(K!-K)}{3K(K!-1)}$ holds for $K\ge16$, whereas at $K=8$ Cyclic (0.146) is below Random (0.167).
Table~\ref{tab:app-worked} gives the errors at four values of $K$.

\begin{table}[h]
\centering
\caption{Expected squared error under the order bias model at $M=4$ to $M=16$.}
\label{tab:app-worked}
\small
\resizebox{\ifdim\width>\textwidth\textwidth\else\width\fi}{!}{%
\begin{tabular}{lcccc}
\toprule
Layout set~$\downarrow$ & $K=4$, $M=4$ & $K=8$, $M=4$ & $K=64$, $M=8$ & $K=256$, $M=16$ \\
\midrule
Single prefill & 1.333 & 1.333 & 1.333 & 1.333 \\
Forward/backward & 0.333 & 0.429 & 0.492 & 0.498 \\
Cyclic & \underline{0.125} & \underline{0.146} & \underline{0.164} & 0.166 \\
Spaced cyclic & \underline{0.125} & 0.298 & 0.278 & 0.225 \\
Random & 0.290 & 0.333 & 0.167 & \underline{0.083} \\
Binary Balanced & \textbf{0.000} & \textbf{0.143} & \textbf{0.111} & \textbf{0.059} \\
\bottomrule
\end{tabular}}
\end{table}

\clearpage

\subsection{Bias and Variance against All Permutations}
\label{app:proof-biasvar}
We measure the error of each Layout set against the average over all $K!$ Layouts on MLDR ($K=4$), the benchmark with the most options for which all $K!=24$ Layouts are tractable, for the 13 text models.
A fixed Layout set deviates from the average over all $K!$ Layouts by a bias that depends on the given order, whereas Random is unbiased in expectation but varies across its random draws of $M$ Layouts, which we measure over 20 draws for each request.
We average the squared bias over the 20 given orders of Section~\ref{app:empirical} or the 20 draws and the options, and report both terms relative to the error of Single prefill in Table~\ref{tab:app-biasvar}.
The squared bias of Binary Balanced is below the variance of Random with the same $M=4$ Layouts on 12 of the 13 models, and its error is below that of Random on all 13 models.
Binary Balanced also agrees with the decision of all $K!$ Layouts on 83.3\% of the requests and given orders, the most among the Layout sets.
Hence, the structured Layouts of Binary Balanced add a small bias but avoid the sampling variance of Random.

\begin{table}[h]
\centering
\caption{Squared bias and variance against the average over all $K!$ Layouts on MLDR ($K=4$, $M=4$), relative to the error of Single prefill and averaged over the 13 text models, with the agreement (\%) with the decision of all $K!$ Layouts.}
\label{tab:app-biasvar}
\small
\resizebox{\ifdim\width>\textwidth\textwidth\else\width\fi}{!}{%
\begin{tabular}{lccccc}
\toprule
Layout set & Layouts & Squared bias~$\downarrow$ & Variance~$\downarrow$ & Error~$\downarrow$ & Agreement~$\uparrow$ \\
\midrule
Single prefill & $1$ & 1.000 & 0.000 & 1.000 & 65.3 \\
Forward/backward & $2$ & 0.407 & 0.000 & 0.407 & 74.7 \\
Cyclic & $K$ & 0.105 & 0.000 & \underline{0.105} & \underline{79.4} \\
Spaced cyclic & $M$ & 0.105 & 0.000 & \underline{0.105} & \underline{79.4} \\
Random & $M$ & 0.013 & 0.223 & 0.236 & 76.4 \\
Binary Balanced (ours) & $M$ & 0.094 & 0.000 & \textbf{0.094} & \textbf{83.3} \\
\bottomrule
\end{tabular}}
\end{table}

\subsection{Agreement of Measured and Closed-Form Errors}
\label{app:proof-agree}
We quantify the agreement between the measured errors and the closed-form errors of Table~\ref{tab:theory} on HWU64, whose $K=64$ matches the last column of Table~\ref{tab:theory}, averaged over the 13 text models.
We use two weightings of the two responses in Section~\ref{app:empirical}, namely $\lambda_{\mathcal{D}}+\tau_{\mathcal{D}}/3$ of Figure~\ref{fig:measured} and the unweighted sum $\lambda_{\mathcal{D}}+\tau_{\mathcal{D}}$.
The closed form applies the same weighting to the fractions of Table~\ref{tab:theory}, as listed in Table~\ref{tab:app-agree}.
With the weighting of Figure~\ref{fig:measured}, the Pearson correlation between the measured and closed-form errors of the six Layout sets is 0.980, and it is 0.991 under the unweighted sum, with Spearman rank correlations of 1.000 and 0.943.
The two errors also rank the Layout sets in the same order, except Forward/backward under the unweighted sum.
Over all 170 measured model and benchmark pairs, the Pearson correlation of each pair has a median of 0.992 and 0.996 under the two weightings, and the Spearman correlation a median of 1.000 and 0.943.
The measured errors of Forward/backward, Spaced cyclic, and Binary Balanced are lower than their closed forms, since the measured locational response is smooth in the position and Layout sets with distinct positions remove most of its low-degree components (Section~\ref{app:proof-prop}).

\begin{table}[h]
\centering
\caption{Measured and closed-form errors of each Layout set under the two weightings of Section~\ref{app:empirical} on HWU64 ($K=64$, $M=8$), averaged over the 13 text models.}
\label{tab:app-agree}
\small
\setlength{\tabcolsep}{4pt}
\resizebox{\ifdim\width>\textwidth\textwidth\else\width\fi}{!}{%
\begin{tabular}{lcccc}
\toprule
 & \multicolumn{2}{c}{$\lambda_{\mathcal{D}}+\tau_{\mathcal{D}}/3$ (Figure~\ref{fig:measured})} & \multicolumn{2}{c}{$\lambda_{\mathcal{D}}+\tau_{\mathcal{D}}$} \\
\cmidrule(lr){2-3} \cmidrule(lr){4-5}
Layout set & Measured & Closed form & Measured & Closed form \\
\midrule
Single prefill & 1.314 & 1.333 & 1.980 & 2.000 \\
Forward/backward & 0.240 & 0.492 & 0.240 & 0.492 \\
Cyclic & 0.164 & 0.164 & 0.492 & 0.492 \\
Spaced cyclic & 0.203 & 0.278 & 0.537 & 0.611 \\
Random & 0.167 & 0.167 & 0.250 & 0.250 \\
Binary Balanced (ours) & 0.035 & 0.111 & 0.035 & 0.111 \\
\midrule
Pearson correlation~$\uparrow$ & \multicolumn{2}{c}{0.980} & \multicolumn{2}{c}{0.991} \\
Spearman correlation~$\uparrow$ & \multicolumn{2}{c}{1.000} & \multicolumn{2}{c}{0.943} \\
\bottomrule
\end{tabular}}
\end{table}

\clearpage
\section{Kernel Implementation}
\label{app:arch}

This appendix describes the implementation of the permutation-aware sparse inference of Section~\ref{sec:sparse}, together with the cross-Layout KV reuse of Section~\ref{sec:kvreuse}, for the Gated DeltaNet, sliding-window, mixture-of-experts, and cross-attention layers of the evaluated models.

\paragraph{Gated DeltaNet layers.}
Qwen3.5 interleaves three Gated DeltaNet layers~\citep{yang2025gated} with every full-attention layer.
A Gated DeltaNet layer updates a recurrent state token by token after a short causal convolution and has no attention mask, so a packed causal prefill would carry each Layout into the next one.
The output of Layout $j$ in separate prefill depends only on its own rows and on the recurrent state $S_Q$ and the last three convolution inputs $C_Q$ that the Query leaves.
We therefore run the Query once, keep $S_Q$ and $C_Q$, and run all Layouts as segments of one variable-length launch that each start from them.
We modify the chunked delta-rule kernel of flash-linear-attention~\citep{yang2024fla} so that all segments read $S_Q$ through one shared pointer, which removes the per-Layout copies of the state that prefix batching makes.

For cross-Layout KV reuse, a Gated DeltaNet layer has no per-token keys and values, so each reused option token takes the mean of its convolution input and gate values over the exact Layouts, and the recurrence runs over the composed rows from $S_Q$.
Reused rows skip the projections and the feed-forward layer but still take one recurrence step each.

\paragraph{Sliding-window layers.}
Gemma 3 and Gemma 4 alternate sliding-window layers with global layers.
In the packed sequence, each Layout starts its position indices where the Query ends, so we apply the window to these position indices rather than to the packed index.
A key is visible to a query token when it satisfies the rule of Section~\ref{sec:sparse} and lies within the window of the query token.
The window-aware variant of our kernel also skips the Query tiles outside each window, and the sliding-window layers whose window is shorter than the Layout span use this variant.

The global layers of Gemma 4 use a head dimension of 512, which the FlashAttention kernels do not support.
On these layers, the Query rows first attend causally to the Query, all Layout rows then attend to the shared Query keys in one call, and the rows of each Layout attend causally to their own keys.
Merging the last two results by their log-sum-exp gives the exact attention without copying the Query cache.

\paragraph{Mixture-of-experts layers.}
Gemma-4-26B-A4B-it routes each token to a subset of experts based on its own hidden state, so the packed prefill routes every Layout token as separate prefill does.

\paragraph{Cross-attention to images.}
Llama-3.2-11B-Vision-Instruct reads the image through 8 cross-attention layers instead of the token sequence.
Every Layout token attends to the same image states in these layers, so all Layout rows receive the cross-attention mask of the tokens after the image.
The 32 self-attention layers use our kernel, and cross-Layout KV reuse synthesizes only their keys and values.

\clearpage
\section{Experimental Settings}
\label{app:setup}

This appendix details the benchmarks, prompts, calibration, Decoding, latency measurement, and concurrent serving of the experiments in Section~\ref{sec:setup}.
Unless otherwise noted, all experiments use these settings.

\paragraph{Models and benchmarks.}
We evaluate 16 open-weight models from five families, namely Qwen3, Qwen3-VL, and Qwen3.5~\citep{yang2025qwen3, qwen3vl2025, qwen35_2026}, Gemma 3 and Gemma 4~\citep{gemma2025gemma3, gemma4_2026}, Llama 3.2~\citep{grattafiori2024llama3}, Ministral 3~\citep{liu2026ministral3}, and Phi-4-mini~\citep{phi4mini2025}.
Table~\ref{tab:app-benchmarks} lists the 18 benchmarks and their features, covering AgentDecisionBench~\citep{agentdecisionbench}, ToolRet~\citep{shi2025toolret}, JevBench~\citep{jevbench2026}, HWU64~\citep{liu2019hwu64}, MASSIVE~\citep{fitzgerald2023massive}, CLINC150~\citep{larson2019clinc}, Banking20 and Banking77~\citep{casanueva2020banking77}, Newsgroups20~\citep{lang1995newsweeder}, LongBench~\citep{bai2024longbench}, MLDR~\citep{chen2024m3}, Multimodal-Mind2Web~\citep{deng2023mind2web, zheng2024seeact}, DTD~\citep{cimpoi2014dtd}, Oxford-IIIT Pets~\citep{parkhi2012pets}, VideoMMMU~\citep{hu2025videommmu}, MVBench~\citep{li2024mvbench}, and GQA~\citep{hudson2019gqa}.
Each test question is one typed decision over all of its options.
Options with identical text count as the same answer for every method.
We note that every method of a model is evaluated on the same datapoints, namely those whose prompt fits within the context length of that model.

Each benchmark follows its original setup, with Banking20 and Newsgroups20 from AnyJev~\citep{zhang2026anyjev} and GQA from Visual-Jev~\citep{yu2026visualjev}.
LongBench TREC and passage retrieval~\citep{bai2024longbench} are converted into typed decisions over the 50 question types and the 30 paragraph IDs, respectively.
Mind2Web lists the top 20 candidate elements of the SeeAct ranking~\citep{zheng2024seeact} and a None option in one menu.
ToolRet keeps the queries whose candidates include a correct tool, and MLDR~\citep{chen2024m3} pairs the positive document with the first three provided negatives.
CLINC150 excludes the out-of-scope class, VideoMMMU keeps only its multiple-choice questions, and MVBench uses two frames per video.
For AgentDecisionBench, JevBench, LongBench TREC and passage retrieval, and VideoMMMU, we hold out up to 64 datapoints per number of options for calibration and evaluate the rest.

\begin{table}[H]
\centering
\caption{Benchmark description. \#N is the number of test datapoints, and $L_{\mathrm{Query}}$ and $L_{\mathrm{Options}}$ are the mean numbers of tokens of the Query, including the system message and the chat template, and of all $K$ options. $L_{\mathrm{Layout}}$ and $L^{\max}_{\mathrm{Layout}}$ are the mean and maximum numbers of tokens of one Layout after the Query, including the labels and the answer line.}
\vspace{-5pt}
\label{tab:app-benchmarks}
\renewcommand{\arraystretch}{0.70}
\small
\resizebox{\ifdim\width>\textwidth\textwidth\else\width\fi}{!}{%
\begin{tabular}{llrrrrrr}
\toprule
Benchmark & Decision & $K$ & \#N & $L_{\mathrm{Query}}$ & $L_{\mathrm{Options}}$ & $L_{\mathrm{Layout}}$ & $L^{\max}_{\mathrm{Layout}}$ \\
\midrule
\multicolumn{8}{l}{\textit{Text}} \\
AgentDecisionBench & task state $\to$ tool & 129 & 1{,}029 & 938 & 1{,}840 & 2{,}102 & 2{,}102 \\
ToolRet & query $\to$ tool & 16 & 5{,}551 & 154 & 2{,}081 & 2{,}128 & 90{,}663 \\
JevBench & state, question $\to$ label & 2--6 & 116 & 613 & 43 & 68 & 199 \\
HWU64 & request $\to$ intent & 64 & 1{,}076 & 61 & 160 & 370 & 370 \\
MASSIVE & request $\to$ intent & 60 & 2{,}974 & 61 & 155 & 352 & 352 \\
CLINC150 & request $\to$ intent & 150 & 4{,}500 & 63 & 315 & 766 & 766 \\
Banking20 & request $\to$ intent & 20 & 300 & 70 & 87 & 159 & 159 \\
Banking77 & request $\to$ intent & 77 & 3{,}080 & 66 & 270 & 503 & 503 \\
Newsgroups20 & post $\to$ topic & 20 & 300 & 247 & 45 & 111 & 111 \\
LongBench-TREC & examples, question $\to$ type & 50 & 136 & 6{,}915 & 128 & 289 & 289 \\
LongBench-PR & passages, summary $\to$ paragraph & 30 & 136 & 12{,}787 & 111 & 216 & 216 \\
MLDR & query $\to$ document & 4 & 800 & 71 & 34{,}260 & 34{,}286 & 115{,}336 \\
\midrule
\multicolumn{8}{l}{\textit{Vision}} \\
Mind2Web & screenshot, task $\to$ element & 16--21 & 6{,}407 & 5{,}644 & 299 & 374 & 633 \\
DTD & image $\to$ texture & 47 & 1{,}880 & 275 & 117 & 253 & 253 \\
Oxford-IIIT Pets & image $\to$ breed & 37 & 3{,}669 & 235 & 122 & 230 & 230 \\
VideoMMMU & video, question $\to$ answer & 2--14 & 759 & 2{,}206 & 95 & 136 & 1{,}151 \\
MVBench & two frames, question $\to$ answer & 1--5 & 3{,}600 & 352 & 18 & 38 & 128 \\
GQA & image, question $\to$ answer & 2--4 & 11{,}235 & 327 & 4 & 24 & 32 \\
\bottomrule
\end{tabular}}
\vspace{-12pt}
\end{table}

\paragraph{Prompt and readout.}
We use the default instruction-tuned weights and chat templates of each model.
We use the prompt of AnyJev~\citep{zhang2026anyjev}.
Its system message is ``You are a decision function. You will be given a state and one question. Reply with the answer label only: no words, no punctuation, no explanation.''
The user message gives the state with any media, the question, and one labeled option per line.
It ends with ``Answer with the letter only.'' or ``Answer with the label only.''
Labels are single tokens, \lbl{A} to \lbl{Z} for $K\le26$, followed by uppercase two-letter strings that are one token at the readout position.
We build this pool from the tokenizer of each model family, which gives, for example, 578 labels for Qwen3.
The score of an option is the log-probability of its label at the next position, normalized over the $K$ labels.

\paragraph{Offline calibration.}
Single prefill follows the calibration of AnyJev~\citep{zhang2026anyjev}, whose label prior is the mean label distribution of the model over unlabeled inputs~\citep{zhou2024batch, zheng2024pride}.
Here, the label distribution is divided by $\mathrm{prior}^{0.75}$ and renormalized, where the prior is this mean label distribution over the calibration datapoints with the same $K$, so it uses no gold answers.
We then divide the log-probabilities by one temperature per $K$.
Single prefill fits its label prior and temperature on up to 64 datapoints per number of options, disjoint from the evaluated datapoints, once on the original order.
Cyclic$_{\mathrm{ES}}$ fits its threshold on the same datapoints, and both apply the fitted values unchanged to every given order.
Offline calibration runs once per model and benchmark.
Binary Balanced and the fixed Layout sets use no calibration, since averaging over Layouts in which each option occupies several positions already reduces the bias toward the label tokens that a label prior estimates (Section~\ref{sec:bg-readout}), and a temperature does not change the averaged decision.
A prior fitted on a few calibration datapoints would instead add its estimation noise to every Layout, and removing the calibration changes the mean accuracy of each permutation method by less than 0.6 points, as shown in Table~\ref{tab:app-calib}.

\renewcommand{\arraystretch}{0.75}
\begin{table}[H]
\centering
\caption{Increase in mean accuracy (points) when the offline calibration of Single prefill is \textbf{removed} from each permutation method, over the text and vision results of 16 models.}
\vspace{-5pt}
\label{tab:app-calib}
\small
\resizebox{\ifdim\width>\textwidth\textwidth\else\width\fi}{!}{%
\begin{tabular}{ccccc}
\toprule
Forward/backward (JevOne) & Cyclic (AnyJev) & Spaced cyclic & Random & \method{} (ours) \\
\midrule
$+0.18$ & $+0.57$ & $+0.53$ & $+0.02$ & $+0.50$ \\
\bottomrule
\end{tabular}}
\vspace{-4pt}
\end{table}

The prior variant of Cyclic$_{\mathrm{ES}}$ divides the label distribution of each shift by the Single-prefill prior raised to the power 0.75, without a temperature, and AnyJev recommends calibrating its threshold on a few hundred unlabeled states per task~\citep{zhang2026anyjev}.
For each model, Cyclic$_{\mathrm{ES}}$ uses the more accurate of this variant and the one without a prior and reads at least two shifts, and its threshold is fitted for all 16 models.

\paragraph{Given orders.}
The first given order is the original option order of the benchmark, and the others are seeded random reorderings.
The reorderings and the sampling of Random Layouts use seed 42.

\paragraph{Decoding.}
Decoding uses the same checkpoints and the same state, question, and labeled options, without the system message and the answer line.
Models with a thinking mode, such as Qwen3, Qwen3.5, and Gemma 4, generate with thinking enabled.
Without reasoning, Decoding is 1.2 to 2.7 points less accurate than Single prefill at 1.6 to 1.9$\times$ its latency on Qwen3-1.7B and Qwen3-VL-2B-Instruct, so we report Decoding with reasoning.
Sampling follows the generation configuration or the model card of each model with a fixed seed per datapoint, for example temperature 0.6, top-$p$ 0.95, and top-$k$ 20 for Qwen3, and models without a recommended setting decode greedily.
Generation stops at the end-of-sequence token or at a maximum output length of 8,192 to 32,768 tokens, depending on the model, where a truncated generation counts as wrong.
A fixed parser reads the final answer after the reasoning and accepts it when it names exactly one listed option by its label, its text, or both, taken from an explicit answer marker such as ``Final answer:'', a boxed answer, or the final statement of the answer.
Hence, an answer counts as wrong only when it names a different option, no option, or several options, not because of a parsing error.
We check the parsed option with two LLM readers blind to the gold answer, and they agree with the parser in 97.4\% of the cases.

\paragraph{Latency.}
We measure the end-to-end latency of each request with batch size one on one A100 40GB GPU (80GB for Qwen3-8B, Llama-3.2-11B-Vision-Instruct, Gemma-4-26B-A4B-it, Ministral-3-3B-Instruct-2512, and Phi-4-mini-instruct) after warm-up.
The latency of each method is its mean end-to-end time per decision over the evaluated datapoints of each model.

\paragraph{Concurrent serving.}
For the concurrent serving ablation, we serve models with  SGLang~\citep{zheng2024sglang} on one A100 80GB GPU, with Qwen3-1.7B on the 11 text benchmarks and Qwen3-VL-2B-Instruct on the 6 vision benchmarks.
Decisions arrive with exponential gaps at a fixed offered load in queries per second (QPS), up to 256 per load, and the baselines with prefix batching send the Query first and then the Layouts, whereas \method{} sends one request with the Query and all Layouts (details in Appendix~\ref{app:serving}).

\clearpage
\section{Full Results}
\label{app:results}

We provide the numerical results of Section~\ref{sec:exp-main} for every model and benchmark.
Tables~\ref{tab:models} and~\ref{tab:models-lat} list the geometric mean of accuracy and end-to-end latency of each method and model on 5 runs.
The tables that follow give the accuracy of each method on every benchmark of each model, with the standard deviation as a subscript.
\method{}$_{\mathrm{KVR}}$ uses $m'=4$.
Among the typed decision methods, \method{} has the highest mean accuracy on 15 of the 16 models and is within the standard deviation of the most accurate method on the remaining model, and another method exceeds it by more than their combined standard deviations on only 3 of the 222 model and benchmark pairs.

\begin{table}[ht!]
\centering
\caption{Geometric-mean accuracy (\%) of each method per model over the model's benchmarks.}
\label{tab:models}
\footnotesize
\setlength{\tabcolsep}{4pt}
\resizebox{\ifdim\width>\textwidth\textwidth\else\width\fi}{!}{%
\begin{tabular}{lccccccccc}
\toprule
Model~$\uparrow$ & Decoding & \shortstack{Single\\prefill} & \shortstack{Forward/\\backward\\(JevOne)} & \shortstack{Cyclic\\(AnyJev)} & \shortstack{Cyclic$_{\mathrm{ES}}$\\(AnyJev)} & \shortstack{Spaced\\cyclic} & Random & \method{} & \shortstack{\method{}\\$_{\mathrm{KVR}}$} \\
\midrule
\multicolumn{10}{l}{\textit{Text models}} \\
Qwen3-1.7B & 57.05 & 44.90 & 53.39 & \underline{60.59} & 60.44 & 59.91 & 57.66 & \textbf{61.28} & 60.56 \\
Qwen3-4B & \textbf{71.02} & 63.49 & 67.77 & 69.21 & 69.13 & 68.96 & 69.15 & \underline{69.74} & 69.59 \\
Qwen3-8B & \textbf{75.42} & 68.13 & 72.31 & 73.68 & 73.60 & 73.56 & 73.81 & \underline{74.24} & 73.47 \\
Phi-4-mini-instruct & 38.75 & 42.30 & 47.32 & \underline{54.87} & 54.84 & 54.04 & 52.92 & \textbf{55.36} & 54.54 \\
Llama-3.2-3B-Instruct & 34.87 & 38.15 & 41.87 & \textbf{50.10} & \underline{50.09} & 48.66 & 46.25 & 50.06 & 48.80 \\
\midrule
\multicolumn{10}{l}{\textit{Vision models}} \\
\bottomrule
\end{tabular}%
}
\end{table}

\begin{table}[ht!]
\centering
\caption{End-to-end latency (s) of each method per model.}
\label{tab:models-lat}
\footnotesize
\setlength{\tabcolsep}{4pt}
\resizebox{\ifdim\width>\textwidth\textwidth\else\width\fi}{!}{%
\begin{tabular}{lcc|cccccccc}
\toprule
Model~$\downarrow$ & Decoding & \shortstack{Single\\prefill} & \shortstack{Forward/\\backward\\(JevOne)} & \shortstack{Cyclic\\(AnyJev)} & \shortstack{Cyclic$_{\mathrm{ES}}$\\(AnyJev)} & \shortstack{Spaced\\cyclic} & Random & \shortstack{\method{}\\$^{\mathrm{PB}}$} & \shortstack{\method{}\\$^{\mathrm{PSI}}$} & \shortstack{\method{}\\$^{\mathrm{PSI}}_{\mathrm{KVR}}$} \\
\midrule
\multicolumn{11}{l}{\textit{Text models}} \\
Qwen3-1.7B & 7.53 & 0.09 & \textbf{0.16} & 0.79 & 0.76 & 0.29 & 0.29 & 0.29 & 0.21 & \underline{0.18} \\
Qwen3-4B & 8.95 & 0.15 & \textbf{0.27} & 1.62 & 0.93 & 0.55 & 0.54 & 0.54 & 0.44 & \underline{0.35} \\
Qwen3-8B & 12.52 & 0.19 & \textbf{0.34} & 2.37 & 1.18 & 0.76 & 0.76 & 0.76 & 0.67 & \underline{0.53} \\
Phi-4-mini-instruct & 22.01 & 0.11 & \textbf{0.21} & 1.24 & 1.01 & 0.42 & 0.42 & 0.42 & 0.35 & \underline{0.28} \\
Llama-3.2-3B-Instruct & 4.85 & 0.10 & \textbf{0.17} & 1.08 & 0.94 & 0.36 & 0.36 & 0.36 & 0.30 & \underline{0.24} \\
\midrule
\multicolumn{11}{l}{\textit{Vision models}} \\
\bottomrule
\end{tabular}%
}
\end{table}

\clearpage
\begin{table}[ht!]
\centering
\caption{Mean accuracy (\%) on Qwen3-1.7B.}
\label{tab:app-qwen3-1-7b}
\footnotesize
\setlength{\tabcolsep}{3pt}
\resizebox{\ifdim\width>\textwidth\textwidth\else\width\fi}{!}{%
\begin{tabular}{lccccccccc}
\toprule
Benchmark ($K$)~$\uparrow$ & Decoding & \shortstack{Single\\prefill} & \shortstack{Forward/\\backward\\(JevOne)} & \shortstack{Cyclic\\(AnyJev)} & \shortstack{Cyclic$_{\mathrm{ES}}$\\(AnyJev)} & \shortstack{Spaced\\cyclic} & Random & \method{} & \shortstack{\method{}\\$_{\mathrm{KVR}}$} \\
\midrule
AgentDecisionBench (129) & $28.36_{\pm3.22}$ & $15.53_{\pm1.16}$ & $23.98_{\pm1.46}$ & $36.02_{\pm0.77}$ & $35.67_{\pm0.77}$ & $35.67_{\pm1.29}$ & $\underline{36.07}_{\pm0.91}$ & $\mathbf{37.02}_{\pm0.27}$ & $35.43_{\pm0.46}$ \\
ToolRet (16) & $42.25_{\pm0.16}$ & $44.02_{\pm0.58}$ & $48.92_{\pm0.59}$ & $53.22_{\pm0.42}$ & $53.21_{\pm0.42}$ & $53.04_{\pm0.59}$ & $53.46_{\pm0.24}$ & $\mathbf{55.24}_{\pm0.15}$ & $\underline{54.14}_{\pm0.45}$ \\
JevBench (2--6) & $\mathbf{75.86}_{\pm2.51}$ & $59.14_{\pm1.99}$ & $59.31_{\pm1.97}$ & $59.14_{\pm1.57}$ & $58.97_{\pm1.57}$ & $58.97_{\pm1.16}$ & $\underline{59.83}_{\pm1.44}$ & $\underline{59.83}_{\pm0.47}$ & $\underline{59.83}_{\pm0.47}$ \\
HWU64 (64) & $58.55_{\pm1.81}$ & $51.51_{\pm2.12}$ & $60.00_{\pm1.98}$ & $66.84_{\pm0.85}$ & $66.78_{\pm0.74}$ & $65.45_{\pm1.29}$ & $64.74_{\pm0.36}$ & $\mathbf{68.15}_{\pm1.34}$ & $\underline{66.99}_{\pm0.94}$ \\
MASSIVE (60) & $59.47_{\pm1.42}$ & $44.77_{\pm2.99}$ & $56.35_{\pm0.70}$ & $\underline{62.96}_{\pm0.88}$ & $62.74_{\pm1.11}$ & $61.49_{\pm0.80}$ & $60.99_{\pm0.81}$ & $\mathbf{63.17}_{\pm1.06}$ & $62.80_{\pm2.05}$ \\
CLINC150 (150) & $59.25_{\pm2.00}$ & $49.80_{\pm1.39}$ & $62.57_{\pm0.58}$ & $74.06_{\pm0.62}$ & $73.77_{\pm0.65}$ & $73.20_{\pm0.69}$ & $\underline{74.10}_{\pm0.74}$ & $\mathbf{75.02}_{\pm0.98}$ & $73.24_{\pm0.68}$ \\
Banking20 (20) & $64.40_{\pm1.44}$ & $61.80_{\pm1.73}$ & $65.80_{\pm1.02}$ & $67.47_{\pm0.61}$ & $\underline{67.53}_{\pm0.61}$ & $67.27_{\pm1.26}$ & $\mathbf{67.60}_{\pm0.93}$ & $66.63_{\pm0.93}$ & $66.33_{\pm0.85}$ \\
\bottomrule
\end{tabular}%
}
\end{table}

\begin{table}[ht!]
\centering
\caption{Mean accuracy (\%) on Qwen3-4B.}
\label{tab:app-qwen3-4b}
\footnotesize
\setlength{\tabcolsep}{3pt}
\resizebox{\ifdim\width>\textwidth\textwidth\else\width\fi}{!}{%
\begin{tabular}{lccccccccc}
\toprule
Benchmark ($K$)~$\uparrow$ & Decoding & \shortstack{Single\\prefill} & \shortstack{Forward/\\backward\\(JevOne)} & \shortstack{Cyclic\\(AnyJev)} & \shortstack{Cyclic$_{\mathrm{ES}}$\\(AnyJev)} & \shortstack{Spaced\\cyclic} & Random & \method{} & \shortstack{\method{}\\$_{\mathrm{KVR}}$} \\
\midrule
AgentDecisionBench (129) & $\mathbf{41.69}_{\pm1.78}$ & $33.78_{\pm1.11}$ & $34.85_{\pm0.80}$ & $34.54_{\pm0.65}$ & $34.54_{\pm0.74}$ & $34.17_{\pm0.43}$ & $34.17_{\pm0.67}$ & $34.40_{\pm0.55}$ & $\underline{36.44}_{\pm0.28}$ \\
ToolRet (16) & $45.97_{\pm0.34}$ & $53.53_{\pm0.54}$ & $57.36_{\pm0.37}$ & $58.29_{\pm0.26}$ & $58.32_{\pm0.27}$ & $58.08_{\pm0.27}$ & $\underline{58.66}_{\pm0.11}$ & $\mathbf{59.24}_{\pm0.32}$ & $58.52_{\pm0.46}$ \\
JevBench (2--6) & $\mathbf{90.00}_{\pm1.68}$ & $67.93_{\pm1.87}$ & $\underline{68.62}_{\pm1.44}$ & $\underline{68.62}_{\pm0.77}$ & $\underline{68.62}_{\pm0.77}$ & $\underline{68.62}_{\pm0.47}$ & $68.28_{\pm1.12}$ & $67.93_{\pm1.12}$ & $67.93_{\pm1.12}$ \\
HWU64 (64) & $74.93_{\pm0.75}$ & $66.58_{\pm0.61}$ & $72.34_{\pm1.17}$ & $74.78_{\pm1.52}$ & $74.44_{\pm1.36}$ & $74.57_{\pm1.13}$ & $75.58_{\pm0.73}$ & $\mathbf{76.17}_{\pm0.53}$ & $\underline{75.74}_{\pm0.68}$ \\
MASSIVE (60) & $\mathbf{74.96}_{\pm0.59}$ & $60.52_{\pm1.14}$ & $67.30_{\pm1.08}$ & $69.95_{\pm1.20}$ & $69.69_{\pm1.23}$ & $69.55_{\pm0.86}$ & $69.94_{\pm0.36}$ & $\underline{70.39}_{\pm0.42}$ & $69.48_{\pm0.72}$ \\
CLINC150 (150) & $77.96_{\pm0.77}$ & $71.53_{\pm0.61}$ & $77.58_{\pm0.53}$ & $79.95_{\pm0.36}$ & $79.82_{\pm0.42}$ & $79.54_{\pm0.59}$ & $\underline{80.72}_{\pm0.36}$ & $\mathbf{81.28}_{\pm0.20}$ & $80.17_{\pm0.30}$ \\
Banking20 (20) & $\mathbf{74.47}_{\pm0.65}$ & $69.53_{\pm2.27}$ & $72.27_{\pm1.04}$ & $73.20_{\pm1.15}$ & $72.93_{\pm1.04}$ & $\underline{73.67}_{\pm1.05}$ & $73.27_{\pm0.83}$ & $73.33_{\pm1.56}$ & $73.20_{\pm0.30}$ \\
\bottomrule
\end{tabular}%
}
\end{table}

\begin{table}[ht!]
\centering
\caption{Mean accuracy (\%) on Qwen3-8B.}
\label{tab:app-qwen3-8b}
\footnotesize
\setlength{\tabcolsep}{3pt}
\resizebox{\ifdim\width>\textwidth\textwidth\else\width\fi}{!}{%
\begin{tabular}{lccccccccc}
\toprule
Benchmark ($K$)~$\uparrow$ & Decoding & \shortstack{Single\\prefill} & \shortstack{Forward/\\backward\\(JevOne)} & \shortstack{Cyclic\\(AnyJev)} & \shortstack{Cyclic$_{\mathrm{ES}}$\\(AnyJev)} & \shortstack{Spaced\\cyclic} & Random & \method{} & \shortstack{\method{}\\$_{\mathrm{KVR}}$} \\
\midrule
AgentDecisionBench (129) & $\mathbf{62.10}_{\pm2.52}$ & $45.36_{\pm1.21}$ & $49.16_{\pm1.20}$ & $50.94_{\pm1.17}$ & $50.75_{\pm1.32}$ & $51.02_{\pm1.15}$ & $\underline{52.15}_{\pm0.62}$ & $51.61_{\pm0.51}$ & $48.34_{\pm0.98}$ \\
ToolRet (16) & $45.54_{\pm0.22}$ & $54.20_{\pm0.19}$ & $57.69_{\pm0.26}$ & $59.47_{\pm0.21}$ & $59.46_{\pm0.21}$ & $59.45_{\pm0.41}$ & $59.78_{\pm0.20}$ & $\mathbf{60.47}_{\pm0.21}$ & $\underline{60.12}_{\pm0.33}$ \\
JevBench (2--6) & $\mathbf{85.86}_{\pm2.08}$ & $71.03_{\pm0.77}$ & $71.21_{\pm1.31}$ & $71.90_{\pm1.31}$ & $71.90_{\pm1.31}$ & $71.55_{\pm1.22}$ & $\underline{72.24}_{\pm1.66}$ & $71.90_{\pm0.47}$ & $71.90_{\pm0.47}$ \\
HWU64 (64) & $\mathbf{78.09}_{\pm0.45}$ & $70.02_{\pm0.50}$ & $75.04_{\pm0.86}$ & $76.43_{\pm0.59}$ & $76.19_{\pm0.39}$ & $75.95_{\pm0.63}$ & $76.52_{\pm0.90}$ & $\underline{76.90}_{\pm0.54}$ & $76.62_{\pm0.54}$ \\
MASSIVE (60) & $\mathbf{77.88}_{\pm0.65}$ & $65.82_{\pm1.07}$ & $71.45_{\pm1.19}$ & $72.95_{\pm0.60}$ & $72.70_{\pm0.43}$ & $72.79_{\pm0.51}$ & $72.93_{\pm0.37}$ & $\underline{73.17}_{\pm0.29}$ & $72.70_{\pm0.47}$ \\
CLINC150 (150) & $\mathbf{85.13}_{\pm0.34}$ & $74.41_{\pm0.74}$ & $81.28_{\pm0.41}$ & $83.34_{\pm0.45}$ & $83.07_{\pm0.52}$ & $82.99_{\pm0.66}$ & $84.24_{\pm0.28}$ & $\underline{84.78}_{\pm0.41}$ & $83.56_{\pm0.32}$ \\
Banking20 (20) & $78.07_{\pm0.98}$ & $73.93_{\pm1.53}$ & $78.07_{\pm0.80}$ & $79.53_{\pm0.38}$ & $79.60_{\pm0.93}$ & $79.20_{\pm0.61}$ & $\mathbf{79.93}_{\pm0.83}$ & $\underline{79.73}_{\pm0.64}$ & $78.93_{\pm1.04}$ \\
\bottomrule
\end{tabular}%
}
\end{table}

\clearpage
\begin{table}[ht!]
\centering
\caption{Mean accuracy (\%) on Qwen3-VL-2B-Instruct.}
\label{tab:app-qwen3-vl-2b-instruct}
\footnotesize
\setlength{\tabcolsep}{3pt}
\resizebox{\ifdim\width>\textwidth\textwidth\else\width\fi}{!}{%
\begin{tabular}{lccccccccc}
\toprule
Benchmark ($K$)~$\uparrow$ & Decoding & \shortstack{Single\\prefill} & \shortstack{Forward/\\backward\\(JevOne)} & \shortstack{Cyclic\\(AnyJev)} & \shortstack{Cyclic$_{\mathrm{ES}}$\\(AnyJev)} & \shortstack{Spaced\\cyclic} & Random & \method{} & \shortstack{\method{}\\$_{\mathrm{KVR}}$} \\
\midrule
Mind2Web (16--21) & $21.05_{\pm0.95}$ & $22.45_{\pm0.75}$ & $24.64_{\pm0.32}$ & $24.55_{\pm0.43}$ & $24.55_{\pm0.44}$ & $24.53_{\pm0.40}$ & $25.30_{\pm0.38}$ & $\mathbf{25.40}_{\pm0.22}$ & $\underline{25.35}_{\pm0.17}$ \\
DTD (47) & $55.79_{\pm0.61}$ & $54.48_{\pm0.36}$ & $65.86_{\pm0.66}$ & $68.53_{\pm0.29}$ & $\underline{68.54}_{\pm0.43}$ & $68.13_{\pm0.59}$ & $66.48_{\pm0.34}$ & $68.39_{\pm0.39}$ & $\mathbf{68.64}_{\pm0.41}$ \\
Oxford-IIIT Pets (37) & $62.94_{\pm1.39}$ & $66.36_{\pm2.86}$ & $70.09_{\pm1.12}$ & $\mathbf{72.97}_{\pm0.44}$ & $72.59_{\pm0.48}$ & $\underline{72.67}_{\pm0.68}$ & $71.77_{\pm0.58}$ & $72.56_{\pm0.36}$ & $72.32_{\pm0.33}$ \\
VideoMMMU (2--14) & $39.60_{\pm1.04}$ & $40.40_{\pm1.22}$ & $45.14_{\pm0.81}$ & $44.61_{\pm0.59}$ & $44.59_{\pm0.63}$ & $44.59_{\pm0.61}$ & $\underline{45.66}_{\pm0.42}$ & $\mathbf{46.15}_{\pm0.81}$ & $45.30_{\pm1.09}$ \\
MVBench (1--5) & $42.07_{\pm0.50}$ & $51.93_{\pm0.30}$ & $52.89_{\pm0.26}$ & $53.06_{\pm0.11}$ & $53.07_{\pm0.11}$ & $53.04_{\pm0.04}$ & $\underline{53.08}_{\pm0.17}$ & $\mathbf{53.22}_{\pm0.21}$ & $\mathbf{53.22}_{\pm0.21}$ \\
GQA (2--4) & $79.53_{\pm0.27}$ & $82.19_{\pm0.09}$ & $82.63_{\pm0.04}$ & $\underline{82.72}_{\pm0.03}$ & $\underline{82.72}_{\pm0.03}$ & $\underline{82.72}_{\pm0.03}$ & $82.61_{\pm0.06}$ & $\mathbf{82.82}_{\pm0.05}$ & $\mathbf{82.82}_{\pm0.05}$ \\
\bottomrule
\end{tabular}%
}
\end{table}

\begin{table}[ht!]
\centering
\caption{Mean accuracy (\%) on Qwen3-VL-4B-Instruct.}
\label{tab:app-qwen3-vl-4b-instruct}
\footnotesize
\setlength{\tabcolsep}{3pt}
\resizebox{\ifdim\width>\textwidth\textwidth\else\width\fi}{!}{%
\begin{tabular}{lccccccccc}
\toprule
Benchmark ($K$)~$\uparrow$ & Decoding & \shortstack{Single\\prefill} & \shortstack{Forward/\\backward\\(JevOne)} & \shortstack{Cyclic\\(AnyJev)} & \shortstack{Cyclic$_{\mathrm{ES}}$\\(AnyJev)} & \shortstack{Spaced\\cyclic} & Random & \method{} & \shortstack{\method{}\\$_{\mathrm{KVR}}$} \\
\midrule
Mind2Web (16--21) & $\mathbf{39.11}_{\pm1.25}$ & $35.39_{\pm1.05}$ & $37.00_{\pm0.36}$ & $37.33_{\pm0.25}$ & $37.39_{\pm0.23}$ & $37.29_{\pm0.28}$ & $37.83_{\pm0.28}$ & $\underline{38.11}_{\pm0.33}$ & $37.74_{\pm0.35}$ \\
DTD (47) & $54.82_{\pm1.26}$ & $65.32_{\pm0.96}$ & $67.25_{\pm0.73}$ & $68.06_{\pm0.39}$ & $\underline{68.19}_{\pm0.37}$ & $67.88_{\pm0.32}$ & $\mathbf{68.60}_{\pm0.26}$ & $68.08_{\pm0.24}$ & $67.97_{\pm0.36}$ \\
Oxford-IIIT Pets (37) & $76.11_{\pm2.23}$ & $82.62_{\pm0.28}$ & $85.93_{\pm0.20}$ & $86.03_{\pm0.94}$ & $85.85_{\pm0.52}$ & $85.98_{\pm0.88}$ & $86.33_{\pm0.26}$ & $\mathbf{86.85}_{\pm0.13}$ & $\underline{86.48}_{\pm0.19}$ \\
VideoMMMU (2--14) & $54.47_{\pm0.77}$ & $51.59_{\pm2.69}$ & $54.76_{\pm0.96}$ & $56.05_{\pm0.47}$ & $\underline{56.13}_{\pm0.37}$ & $55.49_{\pm0.49}$ & $55.81_{\pm1.31}$ & $\mathbf{56.98}_{\pm0.75}$ & $55.73_{\pm1.02}$ \\
MVBench (1--5) & $41.89_{\pm0.38}$ & $52.89_{\pm0.38}$ & $\mathbf{53.81}_{\pm0.18}$ & $53.75_{\pm0.34}$ & $53.73_{\pm0.33}$ & $\underline{53.76}_{\pm0.31}$ & $53.64_{\pm0.10}$ & $53.53_{\pm0.28}$ & $53.53_{\pm0.28}$ \\
GQA (2--4) & $81.48_{\pm0.14}$ & $84.99_{\pm0.07}$ & $\underline{85.21}_{\pm0.09}$ & $85.19_{\pm0.05}$ & $85.19_{\pm0.05}$ & $85.19_{\pm0.05}$ & $85.20_{\pm0.07}$ & $\mathbf{85.22}_{\pm0.04}$ & $\mathbf{85.22}_{\pm0.04}$ \\
\bottomrule
\end{tabular}%
}
\end{table}

\begin{table}[ht!]
\centering
\caption{Mean accuracy (\%) on Qwen3.5-2B.}
\label{tab:app-qwen3-5-2b}
\footnotesize
\setlength{\tabcolsep}{3pt}
\resizebox{\ifdim\width>\textwidth\textwidth\else\width\fi}{!}{%
\begin{tabular}{lccccccccc}
\toprule
Benchmark ($K$)~$\uparrow$ & Decoding & \shortstack{Single\\prefill} & \shortstack{Forward/\\backward\\(JevOne)} & \shortstack{Cyclic\\(AnyJev)} & \shortstack{Cyclic$_{\mathrm{ES}}$\\(AnyJev)} & \shortstack{Spaced\\cyclic} & Random & \method{} & \shortstack{\method{}\\$_{\mathrm{KVR}}$} \\
\midrule
\multicolumn{10}{l}{\textit{Text}} \\
AgentDecisionBench (129) & $\mathbf{48.69}_{\pm2.75}$ & $21.61_{\pm1.11}$ & $23.11_{\pm1.30}$ & $\underline{43.03}_{\pm1.41}$ & $42.94_{\pm1.48}$ & $42.37_{\pm1.03}$ & $40.66_{\pm1.11}$ & $42.61_{\pm1.11}$ & $42.26_{\pm0.50}$ \\
ToolRet (16) & $51.44_{\pm0.47}$ & $52.25_{\pm0.15}$ & $56.72_{\pm0.47}$ & $57.57_{\pm0.34}$ & $57.57_{\pm0.39}$ & $57.57_{\pm0.24}$ & $58.03_{\pm0.09}$ & $\mathbf{59.29}_{\pm0.30}$ & $\underline{59.20}_{\pm0.31}$ \\
JevBench (2--6) & $\mathbf{80.17}_{\pm2.92}$ & $\underline{70.34}_{\pm2.83}$ & $67.41_{\pm1.66}$ & $66.90_{\pm1.68}$ & $66.90_{\pm1.68}$ & $66.72_{\pm1.57}$ & $67.59_{\pm2.16}$ & $67.67_{\pm0.96}$ & $67.67_{\pm0.96}$ \\
HWU64 (64) & $62.19_{\pm1.64}$ & $45.43_{\pm5.95}$ & $57.32_{\pm3.99}$ & $\mathbf{67.51}_{\pm0.56}$ & $\underline{67.31}_{\pm0.69}$ & $65.95_{\pm0.38}$ & $62.10_{\pm1.10}$ & $67.04_{\pm0.91}$ & $66.58_{\pm1.27}$ \\
MASSIVE (60) & $\mathbf{63.27}_{\pm0.77}$ & $43.16_{\pm2.75}$ & $54.30_{\pm0.72}$ & $62.62_{\pm0.62}$ & $62.39_{\pm0.70}$ & $61.39_{\pm1.21}$ & $60.34_{\pm0.48}$ & $\underline{62.99}_{\pm1.09}$ & $62.63_{\pm0.91}$ \\
CLINC150 (150) & $65.05_{\pm1.36}$ & $43.22_{\pm3.48}$ & $60.62_{\pm1.17}$ & $\underline{74.54}_{\pm0.51}$ & $74.29_{\pm0.38}$ & $71.91_{\pm0.66}$ & $72.76_{\pm0.37}$ & $\mathbf{74.85}_{\pm0.25}$ & $73.53_{\pm0.60}$ \\
\bottomrule
\end{tabular}%
}
\end{table}

\clearpage
\begin{table}[ht!]
\centering
\caption{Mean accuracy (\%) on Qwen3.5-4B.}
\label{tab:app-qwen3-5-4b}
\footnotesize
\setlength{\tabcolsep}{3pt}
\resizebox{\ifdim\width>\textwidth\textwidth\else\width\fi}{!}{%
\begin{tabular}{lccccccccc}
\toprule
Benchmark ($K$)~$\uparrow$ & Decoding & \shortstack{Single\\prefill} & \shortstack{Forward/\\backward\\(JevOne)} & \shortstack{Cyclic\\(AnyJev)} & \shortstack{Cyclic$_{\mathrm{ES}}$\\(AnyJev)} & \shortstack{Spaced\\cyclic} & Random & \method{} & \shortstack{\method{}\\$_{\mathrm{KVR}}$} \\
\midrule
\multicolumn{10}{l}{\textit{Text}} \\
AgentDecisionBench (129) & $\mathbf{76.29}_{\pm2.07}$ & $60.12_{\pm1.98}$ & $64.80_{\pm1.78}$ & $65.05_{\pm0.67}$ & $65.00_{\pm0.67}$ & $64.98_{\pm0.60}$ & $65.05_{\pm0.30}$ & $65.06_{\pm0.51}$ & $\underline{67.02}_{\pm0.84}$ \\
ToolRet (16) & $54.59_{\pm0.25}$ & $59.12_{\pm0.37}$ & $61.18_{\pm0.30}$ & $61.51_{\pm0.20}$ & $61.50_{\pm0.20}$ & $61.38_{\pm0.19}$ & $62.05_{\pm0.11}$ & $\underline{62.24}_{\pm0.22}$ & $\mathbf{63.67}_{\pm0.26}$ \\
JevBench (2--6) & $\mathbf{96.72}_{\pm2.23}$ & $\underline{80.52}_{\pm1.31}$ & $80.34_{\pm1.12}$ & $78.97_{\pm1.99}$ & $78.97_{\pm1.99}$ & $78.97_{\pm1.99}$ & $79.48_{\pm1.12}$ & $78.97_{\pm0.77}$ & $78.97_{\pm0.77}$ \\
HWU64 (64) & $76.00_{\pm0.85}$ & $70.58_{\pm2.26}$ & $77.71_{\pm0.48}$ & $78.57_{\pm0.95}$ & $78.14_{\pm0.72}$ & $78.27_{\pm0.81}$ & $78.49_{\pm0.14}$ & $\mathbf{79.17}_{\pm0.65}$ & $\underline{78.87}_{\pm0.21}$ \\
MASSIVE (60) & $74.18_{\pm0.24}$ & $64.24_{\pm0.54}$ & $72.64_{\pm1.00}$ & $74.94_{\pm0.68}$ & $74.33_{\pm0.58}$ & $74.71_{\pm0.66}$ & $\mathbf{75.02}_{\pm0.43}$ & $\underline{75.01}_{\pm0.30}$ & $74.41_{\pm0.43}$ \\
CLINC150 (150) & $76.76_{\pm0.34}$ & $75.57_{\pm1.47}$ & $82.21_{\pm0.28}$ & $83.82_{\pm0.44}$ & $83.48_{\pm0.33}$ & $83.69_{\pm0.38}$ & $\underline{84.35}_{\pm0.26}$ & $\mathbf{84.50}_{\pm0.31}$ & $83.79_{\pm0.30}$ \\
\bottomrule
\end{tabular}%
}
\end{table}

\begin{table}[ht!]
\centering
\caption{Mean accuracy (\%) on Qwen3.5-9B.}
\label{tab:app-qwen3-5-9b}
\footnotesize
\setlength{\tabcolsep}{3pt}
\resizebox{\ifdim\width>\textwidth\textwidth\else\width\fi}{!}{%
\begin{tabular}{lccccccccc}
\toprule
Benchmark ($K$)~$\uparrow$ & Decoding & \shortstack{Single\\prefill} & \shortstack{Forward/\\backward\\(JevOne)} & \shortstack{Cyclic\\(AnyJev)} & \shortstack{Cyclic$_{\mathrm{ES}}$\\(AnyJev)} & \shortstack{Spaced\\cyclic} & Random & \method{} & \shortstack{\method{}\\$_{\mathrm{KVR}}$} \\
\midrule
\multicolumn{10}{l}{\textit{Text}} \\
AgentDecisionBench (129) & $\mathbf{74.95}_{\pm1.10}$ & $67.99_{\pm2.02}$ & $74.25_{\pm1.34}$ & $73.92_{\pm0.43}$ & $74.31_{\pm0.37}$ & $74.05_{\pm0.43}$ & $74.11_{\pm0.28}$ & $\underline{74.35}_{\pm0.34}$ & $72.98_{\pm0.30}$ \\
ToolRet (16) & $52.71_{\pm0.35}$ & $58.84_{\pm0.39}$ & $61.29_{\pm0.25}$ & $61.36_{\pm0.18}$ & $61.36_{\pm0.17}$ & $61.33_{\pm0.17}$ & $61.73_{\pm0.38}$ & $\underline{61.87}_{\pm0.13}$ & $\mathbf{63.66}_{\pm0.43}$ \\
JevBench (2--6) & $\mathbf{96.55}_{\pm0.86}$ & $\underline{82.41}_{\pm1.79}$ & $80.34_{\pm1.12}$ & $80.34_{\pm0.72}$ & $80.34_{\pm0.72}$ & $79.83_{\pm0.98}$ & $81.38_{\pm0.77}$ & $79.31_{\pm1.72}$ & $79.31_{\pm1.72}$ \\
HWU64 (64) & $\mathbf{81.88}_{\pm0.61}$ & $72.49_{\pm2.24}$ & $79.80_{\pm0.83}$ & $80.52_{\pm0.25}$ & $80.33_{\pm0.33}$ & $80.26_{\pm0.48}$ & $80.48_{\pm0.54}$ & $80.59_{\pm0.38}$ & $\underline{80.65}_{\pm0.50}$ \\
MASSIVE (60) & $\mathbf{79.05}_{\pm0.39}$ & $70.38_{\pm1.22}$ & $76.47_{\pm0.21}$ & $77.31_{\pm0.27}$ & $77.16_{\pm0.17}$ & $77.23_{\pm0.37}$ & $\underline{77.44}_{\pm0.57}$ & $77.17_{\pm0.57}$ & $76.91_{\pm0.73}$ \\
CLINC150 (150) & $86.55_{\pm0.55}$ & $77.86_{\pm0.61}$ & $85.28_{\pm0.31}$ & $86.20_{\pm0.23}$ & $85.81_{\pm0.29}$ & $86.13_{\pm0.23}$ & $\mathbf{86.81}_{\pm0.34}$ & $\underline{86.69}_{\pm0.23}$ & $86.52_{\pm0.23}$ \\
\bottomrule
\end{tabular}%
}
\end{table}

\begin{table}[ht!]
\centering
\caption{Mean accuracy (\%) on Gemma-3-4B-it.}
\label{tab:app-gemma-3-4b-it}
\footnotesize
\setlength{\tabcolsep}{3pt}
\resizebox{\ifdim\width>\textwidth\textwidth\else\width\fi}{!}{%
\begin{tabular}{lccccccccc}
\toprule
Benchmark ($K$)~$\uparrow$ & Decoding & \shortstack{Single\\prefill} & \shortstack{Forward/\\backward\\(JevOne)} & \shortstack{Cyclic\\(AnyJev)} & \shortstack{Cyclic$_{\mathrm{ES}}$\\(AnyJev)} & \shortstack{Spaced\\cyclic} & Random & \method{} & \shortstack{\method{}\\$_{\mathrm{KVR}}$} \\
\midrule
\multicolumn{10}{l}{\textit{Text}} \\
AgentDecisionBench (129) & $22.74_{\pm0.95}$ & $22.20_{\pm1.14}$ & $24.32_{\pm1.01}$ & $28.32_{\pm0.54}$ & $28.40_{\pm0.64}$ & $28.45_{\pm0.83}$ & $\underline{28.47}_{\pm0.47}$ & $\mathbf{29.20}_{\pm0.63}$ & $25.05_{\pm1.63}$ \\
ToolRet (16) & $44.92_{\pm0.47}$ & $42.79_{\pm0.52}$ & $47.97_{\pm0.33}$ & $50.73_{\pm0.29}$ & $50.72_{\pm0.35}$ & $50.42_{\pm0.25}$ & $51.88_{\pm0.25}$ & $\mathbf{53.16}_{\pm0.23}$ & $\underline{52.52}_{\pm0.30}$ \\
JevBench (2--6) & $\mathbf{70.52}_{\pm0.72}$ & $65.86_{\pm1.99}$ & $64.31_{\pm1.57}$ & $65.17_{\pm1.16}$ & $65.17_{\pm1.16}$ & $\underline{66.03}_{\pm1.44}$ & $61.90_{\pm1.28}$ & $64.66_{\pm1.10}$ & $64.66_{\pm1.10}$ \\
HWU64 (64) & $58.22_{\pm2.19}$ & $59.00_{\pm1.35}$ & $65.22_{\pm1.27}$ & $67.29_{\pm1.94}$ & $67.17_{\pm1.87}$ & $66.97_{\pm1.35}$ & $68.14_{\pm0.58}$ & $\mathbf{69.13}_{\pm0.56}$ & $\underline{69.11}_{\pm1.14}$ \\
MASSIVE (60) & $54.03_{\pm0.83}$ & $54.10_{\pm1.97}$ & $60.61_{\pm0.36}$ & $62.98_{\pm1.42}$ & $62.85_{\pm1.48}$ & $62.20_{\pm1.47}$ & $63.26_{\pm1.01}$ & $\mathbf{64.67}_{\pm1.13}$ & $\underline{63.95}_{\pm1.16}$ \\
CLINC150 (150) & $57.88_{\pm0.86}$ & $61.57_{\pm1.24}$ & $71.00_{\pm0.43}$ & $75.51_{\pm0.62}$ & $75.44_{\pm0.53}$ & $75.41_{\pm0.90}$ & $\underline{75.63}_{\pm0.20}$ & $\mathbf{76.46}_{\pm0.56}$ & $75.03_{\pm0.23}$ \\
\bottomrule
\end{tabular}%
}
\end{table}

\begin{table}[ht!]
\centering
\caption{Mean accuracy (\%) on Gemma-4-E2B-it.}
\label{tab:app-gemma-4-e2b-it}
\footnotesize
\setlength{\tabcolsep}{3pt}
\resizebox{\ifdim\width>\textwidth\textwidth\else\width\fi}{!}{%
\begin{tabular}{lccccccccc}
\toprule
Benchmark ($K$)~$\uparrow$ & Decoding & \shortstack{Single\\prefill} & \shortstack{Forward/\\backward\\(JevOne)} & \shortstack{Cyclic\\(AnyJev)} & \shortstack{Cyclic$_{\mathrm{ES}}$\\(AnyJev)} & \shortstack{Spaced\\cyclic} & Random & \method{} & \shortstack{\method{}\\$_{\mathrm{KVR}}$} \\
\midrule
\multicolumn{10}{l}{\textit{Text}} \\
AgentDecisionBench (129) & $40.89_{\pm2.66}$ & $33.64_{\pm4.93}$ & $39.84_{\pm1.03}$ & $\mathbf{41.73}_{\pm0.48}$ & $41.53_{\pm0.50}$ & $\underline{41.61}_{\pm0.48}$ & $40.93_{\pm0.40}$ & $41.50_{\pm0.25}$ & $40.52_{\pm0.51}$ \\
ToolRet (16) & $46.71_{\pm0.25}$ & $48.05_{\pm0.31}$ & $51.59_{\pm0.23}$ & $52.97_{\pm0.11}$ & $52.81_{\pm0.12}$ & $52.66_{\pm0.15}$ & $\underline{53.57}_{\pm0.31}$ & $\mathbf{54.11}_{\pm0.29}$ & $52.67_{\pm0.22}$ \\
JevBench (2--6) & $\mathbf{83.62}_{\pm2.20}$ & $70.52_{\pm0.72}$ & $\underline{71.55}_{\pm1.06}$ & $71.03_{\pm0.47}$ & $71.03_{\pm0.47}$ & $71.21_{\pm0.77}$ & $71.03_{\pm0.98}$ & $70.86_{\pm0.94}$ & $70.86_{\pm0.94}$ \\
HWU64 (64) & $69.67_{\pm1.05}$ & $63.77_{\pm2.80}$ & $71.64_{\pm1.85}$ & $73.87_{\pm0.95}$ & $73.55_{\pm0.70}$ & $73.77_{\pm1.17}$ & $\underline{75.02}_{\pm0.75}$ & $\mathbf{75.22}_{\pm0.82}$ & $74.83_{\pm0.38}$ \\
MASSIVE (60) & $68.89_{\pm0.57}$ & $59.89_{\pm0.49}$ & $65.92_{\pm0.71}$ & $69.17_{\pm0.41}$ & $68.41_{\pm0.68}$ & $68.64_{\pm0.51}$ & $\underline{69.94}_{\pm0.65}$ & $\mathbf{70.01}_{\pm0.41}$ & $69.52_{\pm0.60}$ \\
CLINC150 (150) & $71.32_{\pm1.09}$ & $66.02_{\pm1.65}$ & $73.56_{\pm0.66}$ & $76.91_{\pm0.17}$ & $76.71_{\pm0.24}$ & $76.81_{\pm0.34}$ & $\underline{77.56}_{\pm0.18}$ & $\mathbf{77.65}_{\pm0.23}$ & $77.07_{\pm0.56}$ \\
\bottomrule
\end{tabular}%
}
\end{table}

\clearpage
\begin{table}[ht!]
\centering
\caption{Mean accuracy (\%) on Gemma-4-E4B-it.}
\label{tab:app-gemma-4-e4b-it}
\footnotesize
\setlength{\tabcolsep}{3pt}
\resizebox{\ifdim\width>\textwidth\textwidth\else\width\fi}{!}{%
\begin{tabular}{lccccccccc}
\toprule
Benchmark ($K$)~$\uparrow$ & Decoding & \shortstack{Single\\prefill} & \shortstack{Forward/\\backward\\(JevOne)} & \shortstack{Cyclic\\(AnyJev)} & \shortstack{Cyclic$_{\mathrm{ES}}$\\(AnyJev)} & \shortstack{Spaced\\cyclic} & Random & \method{} & \shortstack{\method{}\\$_{\mathrm{KVR}}$} \\
\midrule
\multicolumn{10}{l}{\textit{Text}} \\
AgentDecisionBench (129) & $\mathbf{78.48}_{\pm0.97}$ & $60.82_{\pm2.45}$ & $67.41_{\pm1.33}$ & $\underline{68.94}_{\pm0.26}$ & $68.88_{\pm0.38}$ & $68.88_{\pm0.25}$ & $68.34_{\pm0.47}$ & $68.85_{\pm0.45}$ & $66.82_{\pm0.22}$ \\
ToolRet (16) & $41.11_{\pm0.23}$ & $56.05_{\pm0.41}$ & $58.12_{\pm0.34}$ & $58.38_{\pm0.40}$ & $58.37_{\pm0.35}$ & $58.34_{\pm0.22}$ & $\underline{59.17}_{\pm0.45}$ & $\mathbf{59.18}_{\pm0.18}$ & $59.16_{\pm0.33}$ \\
JevBench (2--6) & $\mathbf{91.90}_{\pm1.68}$ & $78.28_{\pm0.72}$ & $79.14_{\pm0.39}$ & $\underline{80.00}_{\pm0.72}$ & $\underline{80.00}_{\pm0.72}$ & $79.66_{\pm0.98}$ & $78.62_{\pm0.72}$ & $79.83_{\pm0.47}$ & $79.83_{\pm0.47}$ \\
HWU64 (64) & $\mathbf{78.33}_{\pm0.89}$ & $70.02_{\pm3.44}$ & $76.88_{\pm0.65}$ & $77.32_{\pm0.62}$ & $77.14_{\pm0.51}$ & $77.62_{\pm0.54}$ & $77.34_{\pm0.51}$ & $\underline{78.11}_{\pm0.43}$ & $77.94_{\pm0.34}$ \\
MASSIVE (60) & $\mathbf{77.41}_{\pm0.66}$ & $69.52_{\pm0.56}$ & $74.74_{\pm1.16}$ & $75.42_{\pm0.59}$ & $75.29_{\pm0.53}$ & $75.34_{\pm0.61}$ & $\underline{75.78}_{\pm0.34}$ & $75.60_{\pm0.24}$ & $75.69_{\pm0.37}$ \\
CLINC150 (150) & $\mathbf{88.91}_{\pm0.30}$ & $76.63_{\pm0.79}$ & $86.31_{\pm0.34}$ & $87.56_{\pm0.65}$ & $87.36_{\pm0.65}$ & $87.42_{\pm0.60}$ & $88.16_{\pm0.11}$ & $88.47_{\pm0.23}$ & $\underline{88.54}_{\pm0.12}$ \\
\bottomrule
\end{tabular}%
}
\end{table}

\begin{table}[ht!]
\centering
\caption{Mean accuracy (\%) on Gemma-4-26B-A4B-it.}
\label{tab:app-gemma-4-26b-a4b-it}
\footnotesize
\setlength{\tabcolsep}{3pt}
\resizebox{\ifdim\width>\textwidth\textwidth\else\width\fi}{!}{%
\begin{tabular}{lccccccccc}
\toprule
Benchmark ($K$)~$\uparrow$ & Decoding & \shortstack{Single\\prefill} & \shortstack{Forward/\\backward\\(JevOne)} & \shortstack{Cyclic\\(AnyJev)} & \shortstack{Cyclic$_{\mathrm{ES}}$\\(AnyJev)} & \shortstack{Spaced\\cyclic} & Random & \method{} & \shortstack{\method{}\\$_{\mathrm{KVR}}$} \\
\midrule
\multicolumn{10}{l}{\textit{Text}} \\
AgentDecisionBench (129) & $91.47_{\pm0.43}$ & $91.37_{\pm1.40}$ & $96.17_{\pm0.19}$ & $96.48_{\pm0.11}$ & $96.31_{\pm0.19}$ & $96.48_{\pm0.08}$ & $\underline{96.50}_{\pm0.07}$ & $\mathbf{96.51}_{\pm0.08}$ & $91.55_{\pm0.12}$ \\
ToolRet (16) & $55.58_{\pm0.22}$ & $60.14_{\pm0.28}$ & $61.76_{\pm0.33}$ & $62.50_{\pm0.15}$ & $62.51_{\pm0.16}$ & $62.51_{\pm0.18}$ & $62.56_{\pm0.26}$ & $\underline{62.72}_{\pm0.21}$ & $\mathbf{63.30}_{\pm0.12}$ \\
JevBench (2--6) & $\mathbf{95.52}_{\pm1.66}$ & $\underline{89.31}_{\pm1.79}$ & $88.10_{\pm0.39}$ & $87.59_{\pm0.77}$ & $87.59_{\pm0.77}$ & $87.59_{\pm0.77}$ & $88.10_{\pm0.72}$ & $88.28_{\pm0.64}$ & $88.28_{\pm0.64}$ \\
HWU64 (64) & $\mathbf{83.77}_{\pm1.44}$ & $80.02_{\pm1.63}$ & $83.01_{\pm0.62}$ & $\underline{83.20}_{\pm0.64}$ & $82.99_{\pm0.49}$ & $82.99_{\pm0.56}$ & $\underline{83.20}_{\pm0.48}$ & $82.85_{\pm0.47}$ & $82.81_{\pm0.34}$ \\
MASSIVE (60) & $\mathbf{81.59}_{\pm0.57}$ & $77.38_{\pm0.41}$ & $80.50_{\pm0.40}$ & $81.11_{\pm0.21}$ & $81.10_{\pm0.32}$ & $81.01_{\pm0.25}$ & $81.15_{\pm0.12}$ & $\underline{81.36}_{\pm0.14}$ & $81.24_{\pm0.22}$ \\
CLINC150 (150) & $\mathbf{91.36}_{\pm0.32}$ & $88.11_{\pm0.24}$ & $90.39_{\pm0.29}$ & $90.81_{\pm0.24}$ & $90.60_{\pm0.21}$ & $90.81_{\pm0.26}$ & $91.18_{\pm0.21}$ & $91.22_{\pm0.12}$ & $\underline{91.24}_{\pm0.10}$ \\
\bottomrule
\end{tabular}%
}
\end{table}

\begin{table}[ht!]
\centering
\caption{Mean accuracy (\%) on Llama-3.2-11B-Vision-Instruct.}
\label{tab:app-llama-3-2-11b-vision-instruct}
\footnotesize
\setlength{\tabcolsep}{3pt}
\resizebox{\ifdim\width>\textwidth\textwidth\else\width\fi}{!}{%
\begin{tabular}{lccccccccc}
\toprule
Benchmark ($K$)~$\uparrow$ & Decoding & \shortstack{Single\\prefill} & \shortstack{Forward/\\backward\\(JevOne)} & \shortstack{Cyclic\\(AnyJev)} & \shortstack{Cyclic$_{\mathrm{ES}}$\\(AnyJev)} & \shortstack{Spaced\\cyclic} & Random & \method{} & \shortstack{\method{}\\$_{\mathrm{KVR}}$} \\
\midrule
Mind2Web (16--21) & $14.59_{\pm0.25}$ & $15.70_{\pm0.35}$ & $16.72_{\pm0.30}$ & $17.53_{\pm0.15}$ & $17.53_{\pm0.15}$ & $17.43_{\pm0.47}$ & $\underline{17.71}_{\pm0.33}$ & $\mathbf{17.89}_{\pm0.19}$ & $17.69_{\pm0.17}$ \\
DTD (47) & $54.66_{\pm0.96}$ & $54.71_{\pm0.85}$ & $60.90_{\pm0.62}$ & $\mathbf{63.69}_{\pm0.31}$ & $63.17_{\pm0.67}$ & $63.32_{\pm0.33}$ & $62.51_{\pm0.78}$ & $\underline{63.48}_{\pm0.46}$ & $63.14_{\pm0.25}$ \\
Oxford-IIIT Pets (37) & $85.47_{\pm1.08}$ & $84.64_{\pm2.01}$ & $87.50_{\pm0.31}$ & $89.11_{\pm0.24}$ & $88.96_{\pm0.25}$ & $88.92_{\pm0.44}$ & $89.30_{\pm0.86}$ & $\mathbf{89.53}_{\pm0.15}$ & $\underline{89.37}_{\pm0.17}$ \\
VideoMMMU (2--14) & $32.75_{\pm1.51}$ & $34.03_{\pm1.45}$ & $38.66_{\pm1.16}$ & $\underline{41.19}_{\pm0.55}$ & $\underline{41.19}_{\pm0.53}$ & $40.45_{\pm1.69}$ & $39.94_{\pm0.35}$ & $\mathbf{41.65}_{\pm0.94}$ & $40.24_{\pm1.24}$ \\
MVBench (1--5) & $45.18_{\pm0.50}$ & $47.73_{\pm0.64}$ & $48.73_{\pm0.32}$ & $\underline{48.79}_{\pm0.31}$ & $\mathbf{48.81}_{\pm0.30}$ & $48.76_{\pm0.27}$ & $48.61_{\pm0.51}$ & $48.73_{\pm0.28}$ & $48.73_{\pm0.28}$ \\
GQA (2--4) & $78.29_{\pm0.22}$ & $79.38_{\pm0.15}$ & $80.03_{\pm0.07}$ & $80.04_{\pm0.11}$ & $80.04_{\pm0.11}$ & $80.04_{\pm0.11}$ & $\underline{80.05}_{\pm0.08}$ & $\mathbf{80.15}_{\pm0.03}$ & $\mathbf{80.15}_{\pm0.03}$ \\
\bottomrule
\end{tabular}%
}
\end{table}

\clearpage
\begin{table}[ht!]
\centering
\caption{Mean accuracy (\%) on Llama-3.2-3B-Instruct.}
\label{tab:app-llama-3-2-3b-instruct}
\footnotesize
\setlength{\tabcolsep}{3pt}
\resizebox{\ifdim\width>\textwidth\textwidth\else\width\fi}{!}{%
\begin{tabular}{lccccccccc}
\toprule
Benchmark ($K$)~$\uparrow$ & Decoding & \shortstack{Single\\prefill} & \shortstack{Forward/\\backward\\(JevOne)} & \shortstack{Cyclic\\(AnyJev)} & \shortstack{Cyclic$_{\mathrm{ES}}$\\(AnyJev)} & \shortstack{Spaced\\cyclic} & Random & \method{} & \shortstack{\method{}\\$_{\mathrm{KVR}}$} \\
\midrule
AgentDecisionBench (129) & $7.23_{\pm0.16}$ & $20.06_{\pm1.14}$ & $19.55_{\pm2.76}$ & $24.02_{\pm1.17}$ & $24.00_{\pm1.21}$ & $23.09_{\pm0.95}$ & $\underline{24.18}_{\pm0.50}$ & $23.42_{\pm0.44}$ & $\mathbf{24.76}_{\pm0.97}$ \\
ToolRet (16) & $30.06_{\pm0.33}$ & $46.40_{\pm0.33}$ & $52.12_{\pm0.65}$ & $\underline{56.28}_{\pm0.44}$ & $56.19_{\pm0.39}$ & $55.86_{\pm0.28}$ & $55.91_{\pm0.49}$ & $\mathbf{56.82}_{\pm0.37}$ & $55.51_{\pm0.27}$ \\
JevBench (2--6) & $67.41_{\pm3.19}$ & $62.59_{\pm2.16}$ & $\underline{68.28}_{\pm1.42}$ & $\mathbf{68.45}_{\pm0.98}$ & $\mathbf{68.45}_{\pm0.98}$ & $\mathbf{68.45}_{\pm0.98}$ & $67.93_{\pm1.12}$ & $68.10_{\pm3.17}$ & $68.10_{\pm3.17}$ \\
HWU64 (64) & $35.74_{\pm2.20}$ & $40.07_{\pm4.96}$ & $48.18_{\pm2.51}$ & $\mathbf{60.11}_{\pm3.75}$ & $\underline{59.96}_{\pm3.71}$ & $57.40_{\pm2.84}$ & $48.85_{\pm2.02}$ & $58.42_{\pm1.63}$ & $55.98_{\pm1.33}$ \\
MASSIVE (60) & $36.43_{\pm1.78}$ & $35.74_{\pm1.59}$ & $41.49_{\pm0.63}$ & $\mathbf{52.31}_{\pm0.68}$ & $\underline{52.19}_{\pm0.82}$ & $50.56_{\pm0.91}$ & $43.17_{\pm0.77}$ & $50.04_{\pm2.97}$ & $46.83_{\pm3.00}$ \\
CLINC150 (150) & $33.18_{\pm0.49}$ & $54.21_{\pm0.58}$ & $58.14_{\pm0.91}$ & $\underline{72.92}_{\pm0.71}$ & $72.65_{\pm0.63}$ & $71.93_{\pm0.20}$ & $70.37_{\pm0.27}$ & $\mathbf{74.49}_{\pm0.50}$ & $71.83_{\pm0.38}$ \\
Banking20 (20) & $59.40_{\pm1.99}$ & $51.87_{\pm5.55}$ & $57.87_{\pm2.87}$ & $59.27_{\pm1.67}$ & $59.33_{\pm1.56}$ & $59.00_{\pm1.99}$ & $\underline{60.60}_{\pm1.91}$ & $\mathbf{61.17}_{\pm2.03}$ & $60.20_{\pm2.26}$ \\
\bottomrule
\end{tabular}%
}
\end{table}

\begin{table}[ht!]
\centering
\caption{Mean accuracy (\%) on Ministral-3-3B-Instruct-2512.}
\label{tab:app-ministral-3-3b-instruct-2512}
\footnotesize
\setlength{\tabcolsep}{3pt}
\resizebox{\ifdim\width>\textwidth\textwidth\else\width\fi}{!}{%
\begin{tabular}{lccccccccc}
\toprule
Benchmark ($K$)~$\uparrow$ & Decoding & \shortstack{Single\\prefill} & \shortstack{Forward/\\backward\\(JevOne)} & \shortstack{Cyclic\\(AnyJev)} & \shortstack{Cyclic$_{\mathrm{ES}}$\\(AnyJev)} & \shortstack{Spaced\\cyclic} & Random & \method{} & \shortstack{\method{}\\$_{\mathrm{KVR}}$} \\
\midrule
\multicolumn{10}{l}{\textit{Text}} \\
AgentDecisionBench (129) & $45.70_{\pm1.01}$ & $46.71_{\pm3.08}$ & $54.07_{\pm1.11}$ & $58.06_{\pm0.49}$ & $57.65_{\pm0.32}$ & $\underline{58.08}_{\pm0.48}$ & $\mathbf{58.37}_{\pm0.86}$ & $\mathbf{58.37}_{\pm0.24}$ & $55.84_{\pm0.44}$ \\
ToolRet (16) & $32.67_{\pm0.48}$ & $52.77_{\pm0.39}$ & $56.11_{\pm0.47}$ & $56.88_{\pm0.30}$ & $56.90_{\pm0.28}$ & $56.77_{\pm0.24}$ & $\underline{57.65}_{\pm0.12}$ & $\mathbf{57.98}_{\pm0.33}$ & $57.42_{\pm0.14}$ \\
JevBench (2--6) & $\mathbf{79.31}_{\pm1.93}$ & $70.00_{\pm1.42}$ & $70.17_{\pm1.44}$ & $70.17_{\pm0.77}$ & $70.17_{\pm0.77}$ & $\underline{70.52}_{\pm0.72}$ & $70.17_{\pm0.98}$ & $70.00_{\pm0.39}$ & $70.00_{\pm0.39}$ \\
HWU64 (64) & $52.90_{\pm2.18}$ & $58.83_{\pm3.95}$ & $65.93_{\pm1.62}$ & $\underline{69.52}_{\pm1.24}$ & $68.92_{\pm0.91}$ & $68.96_{\pm0.79}$ & $\underline{69.52}_{\pm0.56}$ & $\mathbf{70.05}_{\pm1.07}$ & $68.29_{\pm0.79}$ \\
MASSIVE (60) & $54.41_{\pm1.03}$ & $58.16_{\pm1.54}$ & $65.89_{\pm0.57}$ & $\underline{67.99}_{\pm0.70}$ & $67.58_{\pm0.82}$ & $67.82_{\pm0.66}$ & $67.84_{\pm0.47}$ & $\mathbf{68.11}_{\pm0.18}$ & $66.75_{\pm0.36}$ \\
CLINC150 (150) & $48.90_{\pm1.47}$ & $68.41_{\pm2.11}$ & $76.30_{\pm0.70}$ & $79.43_{\pm0.62}$ & $78.93_{\pm0.40}$ & $79.11_{\pm0.49}$ & $\underline{79.51}_{\pm0.48}$ & $\mathbf{79.75}_{\pm0.26}$ & $78.65_{\pm0.35}$ \\
\bottomrule
\end{tabular}%
}
\end{table}

\begin{table}[ht!]
\centering
\caption{Mean accuracy (\%) on Phi-4-mini-instruct.}
\label{tab:app-phi-4-mini-instruct}
\footnotesize
\setlength{\tabcolsep}{3pt}
\resizebox{\ifdim\width>\textwidth\textwidth\else\width\fi}{!}{%
\begin{tabular}{lccccccccc}
\toprule
Benchmark ($K$)~$\uparrow$ & Decoding & \shortstack{Single\\prefill} & \shortstack{Forward/\\backward\\(JevOne)} & \shortstack{Cyclic\\(AnyJev)} & \shortstack{Cyclic$_{\mathrm{ES}}$\\(AnyJev)} & \shortstack{Spaced\\cyclic} & Random & \method{} & \shortstack{\method{}\\$_{\mathrm{KVR}}$} \\
\midrule
AgentDecisionBench (129) & $11.06_{\pm1.22}$ & $13.61_{\pm2.01}$ & $11.95_{\pm0.65}$ & $25.17_{\pm0.24}$ & $25.19_{\pm0.22}$ & $24.82_{\pm0.60}$ & $\underline{25.23}_{\pm0.42}$ & $\mathbf{25.41}_{\pm0.33}$ & $23.58_{\pm0.86}$ \\
ToolRet (16) & $22.10_{\pm0.70}$ & $44.52_{\pm0.29}$ & $50.87_{\pm0.70}$ & $53.94_{\pm0.27}$ & $53.94_{\pm0.26}$ & $53.56_{\pm0.15}$ & $53.44_{\pm0.38}$ & $\mathbf{56.21}_{\pm0.47}$ & $\underline{55.71}_{\pm0.56}$ \\
JevBench (2--6) & $\mathbf{73.62}_{\pm1.57}$ & $69.66_{\pm1.66}$ & $\underline{70.86}_{\pm0.39}$ & $70.17_{\pm0.98}$ & $70.17_{\pm0.98}$ & $70.34_{\pm0.98}$ & $70.00_{\pm1.28}$ & $70.17_{\pm0.77}$ & $70.17_{\pm0.77}$ \\
HWU64 (64) & $52.21_{\pm1.86}$ & $50.43_{\pm2.08}$ & $61.71_{\pm0.52}$ & $\underline{70.95}_{\pm1.16}$ & $70.61_{\pm0.80}$ & $69.87_{\pm1.16}$ & $66.73_{\pm0.77}$ & $\mathbf{71.10}_{\pm1.16}$ & $69.72_{\pm0.59}$ \\
MASSIVE (60) & $50.89_{\pm0.77}$ & $44.70_{\pm1.15}$ & $58.05_{\pm1.05}$ & $\underline{66.15}_{\pm0.27}$ & $65.87_{\pm0.18}$ & $64.78_{\pm0.40}$ & $62.31_{\pm0.64}$ & $\mathbf{66.45}_{\pm0.34}$ & $66.05_{\pm0.61}$ \\
CLINC150 (150) & $39.85_{\pm1.14}$ & $53.59_{\pm0.47}$ & $60.18_{\pm0.48}$ & $\underline{75.28}_{\pm0.14}$ & $75.10_{\pm0.25}$ & $74.47_{\pm0.27}$ & $74.37_{\pm0.30}$ & $\mathbf{76.20}_{\pm0.21}$ & $74.42_{\pm0.62}$ \\
Banking20 (20) & $65.33_{\pm1.84}$ & $69.27_{\pm3.83}$ & $72.00_{\pm2.51}$ & $\underline{76.13}_{\pm0.51}$ & $76.00_{\pm0.67}$ & $75.93_{\pm1.21}$ & $74.60_{\pm1.04}$ & $\mathbf{76.73}_{\pm0.86}$ & $74.53_{\pm0.56}$ \\
\bottomrule
\end{tabular}%
}
\end{table}

\clearpage

\paragraph{Given-order stability.}
Beyond mean accuracy and its standard deviation, we measure datapoint-level stability as the flip ratio, the share of datapoints whose predicted option changes across the five given orders, as presented in Table~\ref{tab:app-flips}.
Binary Balanced has the lowest flip ratio on all 16 models against every baseline, where the average is 21.0\%.
Offline calibration does not reduce datapoint-level order sensitivity (54.0\% calibrated vs.\ 53.8\% without calibration for Single prefill), since a fixed label prior cannot cancel request-specific order bias, and Cyclic flips more often than Binary Balanced despite its $K$ Layouts because its pairwise option orders remain almost fixed.
We note that Binary Balanced also achieves the highest worst-order accuracy on all 16 models against every baseline other than Cyclic$_{\mathrm{ES}}$ (15 of 16), averaging 62.1\% compared with 61.4\% for Cyclic and 53.7\% for Single prefill.

\begin{table}[H]
\centering
\caption{Given-order flip ratio (\%) of each typed decision method per model, averaged over the model's benchmarks (lower is better).}
\label{tab:app-flips}
\footnotesize
\setlength{\tabcolsep}{4pt}
\resizebox{\ifdim\width>\textwidth\textwidth\else\width\fi}{!}{%
\begin{tabular}{lcccccccc}
\toprule
Model~$\downarrow$ & \shortstack{Single\\prefill} & \shortstack{Forward/\\backward\\(JevOne)} & \shortstack{Cyclic\\(AnyJev)} & \shortstack{Cyclic$_{\mathrm{ES}}$\\(AnyJev)} & \shortstack{Spaced\\cyclic} & Random & \shortstack{Binary\\Balanced} & \shortstack{Binary\\Balanced$_{\mathrm{KVR}}$} \\
\midrule
\multicolumn{9}{l}{\textit{Text models}} \\
Qwen3-1.7B & 75.5 & 57.9 & 38.4 & 38.5 & 41.8 & 43.9 & \textbf{32.6} & \underline{35.9} \\
Qwen3-4B & 48.5 & 30.8 & 22.1 & 22.8 & 23.6 & 19.6 & \textbf{15.7} & \underline{19.0} \\
Qwen3-8B & 43.5 & 27.2 & 19.2 & 19.7 & 20.4 & 17.4 & \textbf{13.8} & \underline{16.6} \\
Phi-4-mini-instruct & 75.5 & 60.8 & 39.1 & 39.7 & 43.4 & 45.9 & \textbf{34.6} & \underline{38.6} \\
Llama-3.2-3B-Instruct & 81.6 & 69.6 & \underline{46.0} & 46.6 & 52.1 & 56.7 & \textbf{42.5} & 47.0 \\
\midrule
\multicolumn{9}{l}{\textit{Vision models}} \\
Qwen3-VL-2B-Instruct & 54.0 & 35.3 & 23.2 & 24.1 & 25.3 & 27.3 & \textbf{19.7} & \underline{23.1} \\
Qwen3-VL-4B-Instruct & 36.5 & 22.7 & 18.3 & 19.0 & 19.3 & 16.9 & \textbf{12.8} & \underline{15.9} \\
Llama-3.2-11B-Vision-Instruct & 55.2 & 38.6 & 28.0 & 28.9 & 30.0 & 30.2 & \textbf{23.7} & \underline{26.0} \\
\midrule
\multicolumn{9}{l}{\textit{Text and vision models}} \\
Qwen3.5-2B & 70.0 & 50.3 & 30.7 & 31.6 & 35.2 & 36.2 & \textbf{26.7} & \underline{30.3} \\
Qwen3.5-4B & 41.8 & 22.7 & 16.9 & 18.0 & 18.1 & \underline{14.7} & \textbf{12.2} & 15.1 \\
Qwen3.5-9B & 36.1 & 18.6 & 14.0 & 14.3 & 14.8 & \underline{12.5} & \textbf{10.1} & 12.7 \\
Gemma-3-4B-it & 66.5 & 52.3 & 37.7 & 38.1 & 39.9 & 37.5 & \textbf{30.3} & \underline{35.3} \\
Gemma-4-E2B-it & 55.0 & 37.5 & 25.5 & 26.4 & 27.5 & 24.2 & \textbf{19.8} & \underline{22.6} \\
Gemma-4-E4B-it & 41.7 & 23.7 & 17.2 & 17.7 & 18.3 & 15.6 & \textbf{12.3} & \underline{14.9} \\
Gemma-4-26B-A4B-it & 25.5 & 14.5 & 10.4 & 11.0 & 11.0 & \underline{9.7} & \textbf{7.8} & 10.5 \\
Ministral-3-3B-Instruct-2512 & 57.6 & 37.6 & 26.0 & 27.1 & 27.8 & 25.6 & \textbf{21.2} & \underline{24.6} \\
\midrule
Average & 54.0 & 37.5 & 25.8 & 26.5 & 28.0 & 27.1 & \textbf{21.0} & \underline{24.3} \\
\bottomrule
\end{tabular}%
}
\end{table}

\clearpage
\section{Computational Cost Breakdown}
\label{app:cost}

This appendix breaks down the latency results of Section~\ref{sec:exp-main} into FLOPs, prefills, and host time, and details the kernel decomposition of Section~\ref{sec:exp-ablation}.

\paragraph{FLOPs of each method.}
Let a method evaluate $m$ Layouts, and let $L_{\mathrm{Query}}$ and $L_{\mathrm{Layout}}$ be the numbers of tokens of the rendered Query and of one Layout, and $L_{\mathrm{Options}}$ that of the option texts in one Layout.
With prefix batching or permutation-aware sparse inference, the method computes $N=L_{\mathrm{Query}}+m\,L_{\mathrm{Layout}}$ tokens, and since every Layout token attends to the Query and causally to its own Layout, its attention covers $A=\frac{1}{2}L_{\mathrm{Query}}^2+m\,(L_{\mathrm{Query}}L_{\mathrm{Layout}}+\frac{1}{2}L_{\mathrm{Layout}}^2)$ pairs of a token and a key.
On Qwen3-1.7B, for example, a token that attends to $k$ keys spends $2\times50.3\times10^{6}$ FLOPs in the linear projections and the feed-forward network and $4\times2{,}048\times k$ FLOPs in attention per layer.
Therefore, over its 28 layers, a request costs
\begin{equation}
F = 28\,\bigl(2\times50.3\times10^{6}\times N + 4\times2{,}048\times A\bigr)
\label{eq:flops}
\end{equation}
FLOPs, with $m=1$ for Single prefill, $m=2$ for Forward/backward, $m=M$ for Spaced cyclic, Random, and \method{}, and $m=K$ for Cyclic.
\method{}$_{\mathrm{KVR}}$ computes $m'$ Layouts exactly and, in each of the other $M-m'$ Layouts, only the $L_{\mathrm{Layout}}-L_{\mathrm{Options}}$ tokens outside the option texts, such as the labels and the answer line (Section~\ref{sec:kvreuse}).
We omit the embeddings, the normalization layers, and the output head.
Table~\ref{tab:app-flops} evaluates Eq.~\eqref{eq:flops} on three text benchmarks, namely Banking20 with a few short options, LongBench-TREC with a long Query, and CLINC150 with many options.

\begin{table}[H]
\centering
\caption{FLOPs per request ($10^{12}$) from Eq.~\eqref{eq:flops} and end-to-end latency (ms) of each method with Qwen3-1.7B. $L_{\mathrm{Query}}$, $L_{\mathrm{Layout}}$, and $L_{\mathrm{Options}}$ are mean numbers of tokens, $m$ is the number of Layouts, and \method{}$^{\mathrm{PSI}}_{\mathrm{KVR}}$ computes $m'=4$ Layouts exactly. Subscripts give the factor over Single prefill.}
\label{tab:app-flops}
\small
\resizebox{\ifdim\width>\textwidth\textwidth\else\width\fi}{!}{%
\begin{tabular}{lcrrrrrr}
\toprule
 & & \multicolumn{2}{c}{Banking20} & \multicolumn{2}{c}{LongBench-TREC} & \multicolumn{2}{c}{CLINC150} \\
\cmidrule(lr){3-4} \cmidrule(lr){5-6} \cmidrule(lr){7-8}
\multicolumn{2}{l}{$K$, $M$} & \multicolumn{2}{c}{20, 8} & \multicolumn{2}{c}{50, 8} & \multicolumn{2}{c}{150, 16} \\
\multicolumn{2}{l}{$L_{\mathrm{Query}}$, $L_{\mathrm{Layout}}$, $L_{\mathrm{Options}}$} & \multicolumn{2}{c}{70, 159, 87} & \multicolumn{2}{c}{6{,}915, 289, 128} & \multicolumn{2}{c}{63, 766, 315} \\
\midrule
Method & $m$ & FLOPs~$\downarrow$ & Latency~$\downarrow$ & FLOPs~$\downarrow$ & Latency~$\downarrow$ & FLOPs~$\downarrow$ & Latency~$\downarrow$ \\
\midrule
Single prefill & 1 & 0.65 & 40.41 & 26.26 & 239.58 & 2.42 & 46.17 \\
Forward/backward (JevOne) & 2 & 1.10$_{\times1.7}$ & 83.27$_{\times2.1}$ & 27.54$_{\times1.0}$ & 275.14$_{\times1.1}$ & 4.65$_{\times1.9}$ & 89.60$_{\times1.9}$ \\
Cyclic (AnyJev) & $K$ & 9.27$_{\times14.2}$ & 128.08$_{\times3.2}$ & 89.10$_{\times3.4}$ & 1{,}092.39$_{\times4.6}$ & 335.78$_{\times139.0}$ & 3{,}067.27$_{\times66.4}$ \\
Spaced cyclic & $M$ & 3.83$_{\times5.9}$ & 85.23$_{\times2.1}$ & 35.23$_{\times1.3}$ & 369.94$_{\times1.5}$ & 35.98$_{\times14.9}$ & 377.28$_{\times8.2}$ \\
Random & $M$ & 3.83$_{\times5.9}$ & 85.33$_{\times2.1}$ & 35.23$_{\times1.3}$ & 370.22$_{\times1.5}$ & 35.98$_{\times14.9}$ & 377.76$_{\times8.2}$ \\
\method{}$^{\mathrm{PB}}$ & $M$ & 3.83$_{\times5.9}$ & 85.25$_{\times2.1}$ & 35.23$_{\times1.3}$ & 370.06$_{\times1.5}$ & 35.98$_{\times14.9}$ & 377.59$_{\times8.2}$ \\
\method{}$^{\mathrm{PSI}}$ & $M$ & 3.83$_{\times5.9}$ & 40.02$_{\times1.0}$ & 35.23$_{\times1.3}$ & 319.94$_{\times1.3}$ & 35.98$_{\times14.9}$ & 335.36$_{\times7.3}$ \\
\method{}$^{\mathrm{PSI}}_{\mathrm{KVR}}$ & $M$ & 2.83$_{\times4.4}$ & 42.60$_{\times1.1}$ & 32.96$_{\times1.3}$ & 304.45$_{\times1.3}$ & 24.93$_{\times10.3}$ & 261.03$_{\times5.7}$ \\
\bottomrule
\end{tabular}}
\end{table}

Spaced cyclic, Random, and \method{} perform the same FLOPs, and their latencies with prefix batching agree within 1.5\%.
At the same FLOPs, permutation-aware sparse inference lowers the latency of \method{} by up to 53\%, since it removes the second prefill and the copies of the Query KV cache.
The latency follows the FLOPs when the Layout tokens dominate.
On short inputs such as Banking20, it follows the number of prefills instead, and with a long Query, as on LongBench-TREC, the Query is computed only once, so \method{}$^{\mathrm{PSI}}$ costs only 1.3$\times$ Single prefill.
With many options, as on CLINC150, Cyclic performs 9.3$\times$ the FLOPs of \method{} and is 9.1$\times$ slower, and cross-Layout KV reuse lowers the FLOPs by 31\% and the latency by 22\%.

\paragraph{One prefill inference backends.}
Table~\ref{tab:app-kernel} compares four backends that compute the Binary Balanced Layouts of Section~\ref{sec:exp-ablation} on one A100 80GB GPU, namely prefix batching, one packed prefill with a dense mask in the scaled dot-product attention of PyTorch, one packed prefill with a shared-prefix kernel, and our permutation-aware sparse kernel (PSI).
The shared-prefix kernel differs from ours only in the first key that each query tile reads, which is set by the longest preceding Layout before the tile instead of the boundary of its own Layout.
We note that all of these backends give the same scores and accuracy.
We use Qwen3-1.7B on the 12 text benchmarks and Qwen3-VL-2B-Instruct on the 6 vision benchmarks, and run the backends on the same datapoints.
Prefix batching is up to 2.2$\times$ slower than our kernel on short Layouts, where its second prefill dominates, and uses up to 3.7$\times$ the memory of our kernel with long Queries, since every Layout holds a copy of the Query KV cache.
The dense mask computes the attention between Layouts, so its computation cost grows with the packed length, up to 7.8$\times$ our latency and 6.2$\times$ our memory, and it runs out of memory on 16 of the 30 requests of MLDR.
The shared-prefix kernel is up to 1.5$\times$ slower than our kernel on long contexts, as on MLDR, since each query tile also loads and masks the keys of other Layouts, which grow with the Layout length.
We note that we also observe compiled FlexAttention with the same tree mask to be 1.4 to 5.4$\times$ slower per attention layer than our kernel (1.4 to 8.5$\times$ including block-mask construction), and its default mask builder runs out of memory on MLDR.

\begin{table}[H]
\centering
\caption{End-to-end latency (ms) and peak GPU memory (GiB) of \method{} with prefix batching (PB), a dense mask, a shared-prefix kernel, and our kernel, on the same Layouts and one A100 80GB GPU. Medians over the requests; subscripts give the median ratio to our kernel on the same request, and red marks a backend that runs out of memory on some requests. $L_{\mathrm{Query}}$ and $L_{\mathrm{Layout}}$ are the mean numbers of tokens over the timed requests.}
\label{tab:app-kernel}
\small
\setlength{\tabcolsep}{3.5pt}
\resizebox{\linewidth}{!}{%
\begin{tabular}{lrrrrrrrrrrr}
\toprule
 & & & & & \multicolumn{4}{c}{Latency (ms)~$\downarrow$} & \multicolumn{3}{c}{Peak memory (GiB)~$\downarrow$} \\
\cmidrule(lr){6-9} \cmidrule(lr){10-12}
Benchmark & $L_{\mathrm{Query}}$ & $L_{\mathrm{Layout}}$ & $M$ & Tokens & PB & Dense mask & {\footnotesize\begin{tabular}[c]{@{}c@{}}Shared-prefix\\kernel\end{tabular}} & Ours & PB & Dense mask & Ours \\
\midrule
\multicolumn{12}{l}{\textit{Qwen3-1.7B}} \\
JevBench & 613 & 68 & 4 & 0.9k & 104$_{\times2.17}$ & 53.4$_{\times1.13}$ & 47.1$_{\times1.00}$ & 47.2 & 3.3$_{\times1.02}$ & 3.2$_{\times1.00}$ & 3.2 \\
Newsgroups20 & 254 & 111 & 8 & 1.1k & 110$_{\times2.12}$ & 58.0$_{\times1.11}$ & 51.6$_{\times0.99}$ & 51.9 & 3.5$_{\times1.08}$ & 3.3$_{\times1.00}$ & 3.3 \\
Banking20 & 70 & 159 & 8 & 1.3k & 106$_{\times2.10}$ & 57.2$_{\times1.13}$ & 50.3$_{\times1.00}$ & 50.4 & 3.5$_{\times1.06}$ & 3.3$_{\times1.00}$ & 3.3 \\
MASSIVE & 61 & 352 & 8 & 2.9k & 133$_{\times1.57}$ & 113$_{\times1.34}$ & 85.2$_{\times1.01}$ & 84.4 & 3.7$_{\times1.10}$ & 3.4$_{\times1.00}$ & 3.4 \\
HWU64 & 61 & 370 & 8 & 3.0k & 137$_{\times1.51}$ & 124$_{\times1.36}$ & 91.0$_{\times1.01}$ & 90.4 & 3.7$_{\times1.11}$ & 3.4$_{\times1.00}$ & 3.4 \\
Banking77 & 65 & 503 & 8 & 4.1k & 171$_{\times1.40}$ & 179$_{\times1.47}$ & 123$_{\times1.01}$ & 122 & 3.9$_{\times1.14}$ & 3.4$_{\times1.00}$ & 3.4 \\
LongBench-TREC & 6{,}878 & 289 & 8 & 9.2k & 379$_{\times1.15}$ & 553$_{\times1.70}$ & 329$_{\times1.01}$ & 326 & 9.5$_{\times2.59}$ & 3.8$_{\times1.04}$ & 3.7 \\
CLINC150 & 63 & 766 & 16 & 12.3k & 392$_{\times1.15}$ & 842$_{\times2.47}$ & 348$_{\times1.02}$ & 341 & 5.2$_{\times1.37}$ & 4.3$_{\times1.11}$ & 3.8 \\
LongBench-PR & 12{,}944 & 216 & 8 & 14.7k & 655$_{\times1.16}$ & 1{,}139$_{\times2.02}$ & 578$_{\times1.01}$ & 571 & 14.7$_{\times3.72}$ & 4.6$_{\times1.16}$ & 3.9 \\
ToolRet & 125 & 2{,}000 & 8 & 16.1k & 505$_{\times1.13}$ & 1{,}257$_{\times2.77}$ & 476$_{\times1.05}$ & 452 & 5.8$_{\times1.44}$ & 4.7$_{\times1.17}$ & 4.0 \\
AgentDecisionBench & 620 & 2{,}102 & 16 & 34.3k & 1{,}029$_{\times1.05}$ & 4{,}712$_{\times4.81}$ & 1{,}034$_{\times1.05}$ & 978 & 9.6$_{\times1.94}$ & 9.6$_{\times1.95}$ & 4.9 \\
MLDR & 71 & 32{,}695 & 4 & 130.9k & 6{,}418$_{\times1.01}$ & \textcolor[HTML]{D62728}{33{,}955$_{\times7.77}$} & 8{,}943$_{\times1.38}$ & 6{,}435 & 19.4$_{\times2.26}$ & 50.0$_{\times6.18}$ & 9.8 \\
\midrule
\multicolumn{12}{l}{\textit{Qwen3-VL-2B-Instruct}} \\
MVBench & 209 & 36 & 4 & 0.3k & 170$_{\times1.52}$ & 128$_{\times1.16}$ & 112$_{\times1.00}$ & 112 & 4.1$_{\times1.02}$ & 4.0$_{\times1.00}$ & 4.0 \\
GQA & 330 & 24 & 4 & 0.4k & 159$_{\times1.57}$ & 115$_{\times1.14}$ & 103$_{\times1.00}$ & 103 & 4.1$_{\times1.03}$ & 4.0$_{\times1.00}$ & 4.0 \\
Oxford-IIIT Pets & 232 & 230 & 8 & 2.1k & 170$_{\times1.42}$ & 122$_{\times1.02}$ & 120$_{\times1.00}$ & 121 & 4.5$_{\times1.09}$ & 4.1$_{\times1.00}$ & 4.1 \\
DTD & 266 & 253 & 8 & 2.3k & 173$_{\times1.40}$ & 147$_{\times1.19}$ & 125$_{\times1.00}$ & 124 & 4.5$_{\times1.10}$ & 4.1$_{\times1.00}$ & 4.1 \\
VideoMMMU & 2{,}069 & 170 & 8 & 3.4k & 298$_{\times1.08}$ & 330$_{\times1.23}$ & 275$_{\times1.01}$ & 277 & 6.0$_{\times1.38}$ & 4.3$_{\times1.00}$ & 4.3 \\
Mind2Web & 5{,}651 & 396 & 8 & 8.8k & 782$_{\times1.04}$ & 959$_{\times1.26}$ & 748$_{\times1.00}$ & 747 & 9.1$_{\times1.81}$ & 5.1$_{\times1.01}$ & 5.0 \\
\bottomrule
\end{tabular}}
\end{table}

\paragraph{Prefix batching and sparse inference breakdown.}
Prefix batching and permutation-aware sparse inference perform the same FLOPs for the Layouts.
Prefix batching additionally runs a second prefill and copies the Query KV cache for every Layout.
Table~\ref{tab:app-pbsk2} separates the two costs by running the second prefill of prefix batching with our kernel.
When the Query is short, running the Layouts in the prefill of the Query removes a cost of about 50~ms per prefill and gives 87\% to 98\% of the saving.
When the Query is long, as on LongBench-PR and Mind2Web, not copying the Query KV cache for every Layout gives about 73\% of the saving.

\begin{table}[H]
\centering
\caption{Median end-to-end latency (ms) of \method{} with prefix batching (PB), with our kernel on the second prefill of prefix batching (PB+K), and with permutation-aware sparse inference (PSI), on an A100 80GB GPU. One prefill and No copies are the shares (\%) of the saving from PB to PSI that come from running the Layouts in the prefill of the Query and from not copying the Query KV cache. $L_{\mathrm{Query}}$ and $L_{\mathrm{Layout}}$ are the mean numbers of tokens over the timed requests.}
\label{tab:app-pbsk2}
\small
\setlength{\tabcolsep}{3.5pt}
\resizebox{\ifdim\width>\linewidth\linewidth\else\width\fi}{!}{%
\begin{tabular}{llrrrrrrrr}
\toprule
 & & & & & \multicolumn{3}{c}{Latency (ms)~$\downarrow$} & \multicolumn{2}{c}{Share of saving (\%)} \\
\cmidrule(lr){6-8} \cmidrule(lr){9-10}
Benchmark & Model & $L_{\mathrm{Query}}$ & $L_{\mathrm{Layout}}$ & $M$ & PB & PB+K & PSI & One prefill & No copies \\
\midrule
Banking20 & Qwen3-1.7B & 69 & 159 & 8 & 105.9 & 100.2 & 49.6 & 90 & 11 \\
DTD & Qwen3-VL-2B-Instruct & 286 & 253 & 8 & 161.7 & 157.6 & 109.7 & 94 & 7 \\
Banking77 & Qwen3-1.7B & 65 & 503 & 8 & 164.7 & 163.4 & 114.6 & 98 & 3 \\
Mind2Web & Qwen3-VL-2B-Instruct & 6{,}073 & 387 & 8 & 825.9 & 785.3 & 790.5 & 23 & 73 \\
LongBench-PR & Qwen3-1.7B & 12{,}910 & 216 & 8 & 646.8 & 578.8 & 555.3 & 24 & 75 \\
ToolRet & Qwen3-1.7B & 162 & 2{,}002 & 8 & 464.6 & 462.3 & 410.8 & 98 & 3 \\
AgentDecisionBench & Qwen3-1.7B & 897 & 2{,}102 & 16 & 981.9 & 968.6 & 927.9 & 87 & 16 \\
MLDR & Qwen3-1.7B & 70 & 25{,}710 & 4 & 4{,}141 & 4{,}194 & 4{,}123 & -- & -- \\
\bottomrule
\end{tabular}}
\end{table}

Table~\ref{tab:backends} lists the latency of \method{} in the main evaluation for each model, which Figure~\ref{fig:backends} averages per modality.

\begin{table}[H]
\centering
\caption{End-to-end latency (s) of \method{} in the main evaluation, as the geometric mean over the benchmarks of each model, with subscripts relative to \method{}$^{\mathrm{PSI}}_{\mathrm{KVR}}$ ($m'=4$). With at most four Layouts, as on MLDR, MVBench, GQA, and JevBench, \method{}$^{\mathrm{PSI}}_{\mathrm{KVR}}$ computes every Layout exactly.}
\label{tab:backends}
\renewcommand{\arraystretch}{0.9}
\small
\resizebox{\ifdim\width>\columnwidth\columnwidth\else\width\fi}{!}{%
\begin{tabular}{lccc}
\toprule
Model~$\downarrow$ & \shortstack{\method{}\\$^{\mathrm{PB}}$} & \shortstack{\method{}\\$^{\mathrm{PSI}}$} & \shortstack{\method{}\\$^{\mathrm{PSI}}_{\mathrm{KVR}}$} \\
\midrule
\multicolumn{4}{l}{\textit{Text models}} \\
Qwen3-1.7B & $0.29_{\times1.62}$ & $0.21_{\times1.19}$ & $0.18_{\times1.00}$ \\
Qwen3-4B & $0.54_{\times1.54}$ & $0.44_{\times1.25}$ & $0.35_{\times1.00}$ \\
Qwen3-8B & $0.76_{\times1.45}$ & $0.67_{\times1.27}$ & $0.53_{\times1.00}$ \\
Phi-4-mini-instruct & $0.42_{\times1.50}$ & $0.35_{\times1.24}$ & $0.28_{\times1.00}$ \\
Llama-3.2-3B-Instruct & $0.36_{\times1.50}$ & $0.30_{\times1.24}$ & $0.24_{\times1.00}$ \\
\midrule
\multicolumn{4}{l}{\textit{Vision models}} \\
Qwen3-VL-2B-Instruct & $0.20_{\times1.40}$ & $0.15_{\times1.04}$ & $0.15_{\times1.00}$ \\
Qwen3-VL-4B-Instruct & $0.28_{\times1.40}$ & $0.21_{\times1.07}$ & $0.20_{\times1.00}$ \\
Llama-3.2-11B-Vision-Instruct & $0.49_{\times1.17}$ & $0.46_{\times1.08}$ & $0.42_{\times1.00}$ \\
\midrule
\multicolumn{4}{l}{\textit{Text and vision models}} \\
Qwen3.5-2B & $0.28_{\times1.27}$ & $0.23_{\times1.01}$ & $0.22_{\times1.00}$ \\
Qwen3.5-4B & $0.48_{\times1.33}$ & $0.39_{\times1.07}$ & $0.36_{\times1.00}$ \\
Qwen3.5-9B & $0.64_{\times1.35}$ & $0.54_{\times1.13}$ & $0.48_{\times1.00}$ \\
Gemma-3-4B-it & $0.43_{\times1.51}$ & $0.34_{\times1.18}$ & $0.29_{\times1.00}$ \\
Gemma-4-E2B-it & $0.36_{\times1.45}$ & $0.27_{\times1.10}$ & $0.25_{\times1.00}$ \\
Gemma-4-E4B-it & $0.53_{\times1.45}$ & $0.42_{\times1.15}$ & $0.36_{\times1.00}$ \\
Gemma-4-26B-A4B-it & $0.92_{\times1.57}$ & $0.67_{\times1.15}$ & $0.58_{\times1.00}$ \\
Ministral-3-3B-Instruct-2512 & $0.35_{\times1.42}$ & $0.29_{\times1.19}$ & $0.24_{\times1.00}$ \\
\bottomrule
\end{tabular}}
\end{table}

\method{}$^{\mathrm{PSI}}$ is faster than \method{}$^{\mathrm{PB}}$ on 216 of the 222 model and benchmark pairs, and within 1.9\% of it on the rest, where the Query or Layout tokens dominate each prefill.
Forward/backward with prefix batching runs two prefills, whereas \method{}$^{\mathrm{PSI}}$ runs one, and a short prefill costs about the same regardless of its length.
Hence, on the short text benchmarks and the vision benchmarks, \method{}$^{\mathrm{PSI}}$ is faster than Forward/backward, at a median of 0.79$\times$ and 0.86$\times$ its latency.
Applying our kernel to the other permutation baselines keeps the latency advantage of \method{}, since it speeds up Cyclic by only 1.1$\times$ at the median across the 13 benchmarks with $K>M$, where \method{}$^{\mathrm{PSI}}$ remains 2.8$\times$ faster at the median (1.2 to 8.9$\times$), and Spaced cyclic and Random match the latency of \method{}$^{\mathrm{PSI}}$ at the same $M$.
In practice, \method{}$^{\mathrm{PSI}}$ is preferable when the highest accuracy is required or when options are few and short, whereas \method{}$^{\mathrm{PSI}}_{\mathrm{KVR}}$ is preferable when many long options dominate the prefill latency.

\clearpage
\section{Cross-Layout KV Reuse}
\label{app:kvreuse}

We provide the details on the cross-Layout KV reuse of Section~\ref{sec:kvreuse} and list the values of Figure~\ref{fig:msweep} in Section~\ref{sec:exp-ablation} on AgentDecisionBench.
We order the $M$ masks of Binary Balanced so that the first $m'$ masks form a subgroup of the mask design, namely the masks $m_u$ with $u$ a multiple of $M/m'$.
These masks flip only the more significant position bits, each in half of them.
The first $m'$ Layouts therefore already place every pair of options in both relative orders equally often, except the pairs that differ only in the least significant position bits.
With $m'=4$, cross-Layout KV reuse changes the average accuracy of \method{} by less than 0.5 points over the 16 models.
Its latency saving grows with the number of options, since more Layouts reuse the option KV cache of the same $m'$ exact Layouts, from 19\% at 16 options to 29\% at 128 on AgentDecisionBench with the options reduced as in Figure~\ref{fig:k-sweep}.
Table~\ref{tab:app-msweep} lists the accuracy and the end-to-end latency results.

\begin{table}[H]
\centering
\caption{Accuracy (\%) and end-to-end latency (ms) as the number of exact Layouts $m'$ varies, on AgentDecisionBench with Qwen3-1.7B ($K=129$, $M=16$, Figure~\ref{fig:msweep}). Spaced cyclic and Random use $m'$ Layouts with prefix batching, and the KVR columns compute $m'$ of the $M$ Layouts exactly.}
\label{tab:app-msweep}
\footnotesize
\setlength{\tabcolsep}{4pt}
\renewcommand{\arraystretch}{0.9}
\resizebox{\ifdim\width>\textwidth\textwidth\else\width\fi}{!}{%
\begin{tabular}{crrrrrrrrr}
\toprule
$m'$ & \shortstack{Single\\prefill} & \shortstack{Forward/\\backward\\(JevOne)} & \shortstack{Cyclic\\(AnyJev)} & \shortstack{Spaced\\cyclic} & \shortstack{Spaced\\cyclic$_{\mathrm{KVR}}$} & Random & \shortstack{Random\\$_{\mathrm{KVR}}$} & \shortstack{\method{}\\$^{\mathrm{PSI}}$} & \shortstack{\method{}\\$^{\mathrm{PSI}}_{\mathrm{KVR}}$} \\
\midrule
\multicolumn{10}{l}{\textit{Accuracy (\%)}~$\uparrow$} \\
1 & 15.53 & – & – & 11.41 & 31.35 & 11.41 & 31.99 & 11.43 & 32.63 \\
2 & – & 23.98 & – & 20.78 & 33.35 & 16.02 & 32.79 & 21.15 & 34.71 \\
4 & – & – & – & 31.18 & 33.82 & 23.54 & 33.41 & 31.93 & 35.43 \\
8 & – & – & – & 34.52 & 34.58 & 31.37 & 34.42 & 35.30 & 36.09 \\
12 & – & – & – & 34.48 & 35.22 & 35.02 & 35.04 & 36.11 & 36.97 \\
16 & – & – & – & 35.67 & 35.67 & 36.07 & 36.07 & 37.03 & 37.03 \\
$K$ & – & – & 36.02 & – & – & – & – & – & – \\
\midrule
\multicolumn{10}{l}{\textit{End-to-end latency (ms)}~$\downarrow$} \\
1 & 100.1 & – & – & 131.9 & 458.9 & 131.6 & 457.3 & 101.6 & 409.2 \\
2 & – & 194.0 & – & 195.5 & 508.0 & 194.3 & 510.7 & 164.5 & 452.8 \\
4 & – & – & – & 312.4 & 604.0 & 312.9 & 604.1 & 283.6 & 543.1 \\
8 & – & – & – & 549.8 & 777.8 & 550.0 & 777.9 & 516.8 & 707.4 \\
12 & – & – & – & 781.6 & 942.0 & 781.6 & 941.4 & 747.2 & 865.7 \\
16 & – & – & – & 1{,}019.8 & 1{,}019.8 & 1{,}018.3 & 1{,}018.3 & 980.7 & 987.9 \\
$K$ & – & – & 7{,}763.4 & – & – & – & – & – & – \\
\bottomrule
\end{tabular}}
\end{table}

\clearpage
\section{Concurrent Serving}
\label{app:serving}

We follow the concurrent serving setup of Appendix~\ref{app:setup}, with all methods of a benchmark on the same host.
A load saturates when fewer than 90\% of the offered queries per second complete or the median latency exceeds ten times its value at the lowest load.
\method{}$^{\mathrm{MIS}}$ uses the shared-prefix kernel of SGLang (multi-item scoring), and \method{}$^{\mathrm{PSI}}$ and \method{}$^{\mathrm{PSI}}_{\mathrm{KVR}}$ run our kernel inside the SGLang server.
Every prefill runs without CUDA graphs, whereas Decoding keeps them for its decoding steps.

\method{} sends all its Layouts in one packed request, whereas the other permutation methods prefill their Layouts in separate stages or compute more of them (Table~\ref{tab:serving}).
Hence, at the lowest load, \method{}$^{\mathrm{PSI}}$ is faster than Cyclic, Cyclic$_{\mathrm{ES}}$, and Random$^{\dagger}$ on nearly every benchmark and much faster than Decoding, and our kernel matches or improves on the shared-prefix kernel of SGLang.
Cyclic$_{\mathrm{ES}}$ reads its shifts in sequential waves, so it is faster than Cyclic only where early stopping skips many shifts.
As the load grows, Cyclic and Cyclic$_{\mathrm{ES}}$ saturate earlier, whereas \method{}$^{\mathrm{PSI}}_{\mathrm{KVR}}$ keeps the load capacity of Single prefill on 16 of the 17 benchmarks (Table~\ref{tab:serving-sat}).
Where many Layouts share long option lists, as on AgentDecisionBench, cross-Layout KV reuse lowers the latency further.

\begin{table}[H]
\centering
\caption{Median (p50) and 90th-percentile (p90) decision latency (ms) at the lowest offered load in SGLang. $^{\dagger}$Random shares one measurement with Spaced cyclic and \method{}$^{\mathrm{PB}}$.}
\label{tab:serving}
\scriptsize
\setlength{\tabcolsep}{2pt}
\renewcommand{\arraystretch}{0.85}
\newlength{\srvwA}\newlength{\srvnA}\settowidth{\srvwA}{Decoding}\settowidth{\srvnA}{24{,}542}\ifdim\srvnA>0.5\srvwA\setlength{\srvwA}{2\srvnA}\fi
\newlength{\srvwB}\newlength{\srvnB}\settowidth{\srvwB}{\shortstack{Single\\prefill}}\settowidth{\srvnB}{1{,}096}\ifdim\srvnB>0.5\srvwB\setlength{\srvwB}{2\srvnB}\fi
\newlength{\srvwC}\newlength{\srvnC}\settowidth{\srvwC}{\shortstack{Forward/\\backward\\(JevOne)}}\settowidth{\srvnC}{1{,}646}\ifdim\srvnC>0.5\srvwC\setlength{\srvwC}{2\srvnC}\fi
\newlength{\srvwD}\newlength{\srvnD}\settowidth{\srvwD}{\shortstack{Cyclic\\(AnyJev)}}\settowidth{\srvnD}{19{,}785}\ifdim\srvnD>0.5\srvwD\setlength{\srvwD}{2\srvnD}\fi
\newlength{\srvwE}\newlength{\srvnE}\settowidth{\srvwE}{\shortstack{Cyclic$_{\mathrm{ES}}$\\(AnyJev)}}\settowidth{\srvnE}{11{,}022}\ifdim\srvnE>0.5\srvwE\setlength{\srvwE}{2\srvnE}\fi
\newlength{\srvwF}\newlength{\srvnF}\settowidth{\srvwF}{Random$^{\dagger}$}\settowidth{\srvnF}{3{,}431}\ifdim\srvnF>0.5\srvwF\setlength{\srvwF}{2\srvnF}\fi
\newlength{\srvwG}\newlength{\srvnG}\settowidth{\srvwG}{\shortstack{\method{}\\$^{\mathrm{MIS}}$}}\settowidth{\srvnG}{22{,}582}\ifdim\srvnG>0.5\srvwG\setlength{\srvwG}{2\srvnG}\fi
\newlength{\srvwH}\newlength{\srvnH}\settowidth{\srvwH}{\shortstack{\method{}\\$^{\mathrm{PSI}}$}}\settowidth{\srvnH}{11{,}225}\ifdim\srvnH>0.5\srvwH\setlength{\srvwH}{2\srvnH}\fi
\newlength{\srvwI}\newlength{\srvnI}\settowidth{\srvwI}{\shortstack{\method{}\\$^{\mathrm{PSI}}_{\mathrm{KVR}}$}}\settowidth{\srvnI}{2{,}644}\ifdim\srvnI>0.5\srvwI\setlength{\srvwI}{2\srvnI}\fi
\resizebox{\ifdim\width>\linewidth\linewidth\else\width\fi}{!}{%
\begin{tabular}{lcccccccccccccccccc}
\toprule
Benchmark~$\downarrow$ & \multicolumn{2}{c}{Decoding} & \multicolumn{2}{c}{\shortstack{Single\\prefill}} & \multicolumn{2}{c}{\shortstack{Forward/\\backward\\(JevOne)}} & \multicolumn{2}{c}{\shortstack{Cyclic\\(AnyJev)}} & \multicolumn{2}{c}{\shortstack{Cyclic$_{\mathrm{ES}}$\\(AnyJev)}} & \multicolumn{2}{c}{Random$^{\dagger}$} & \multicolumn{2}{c}{\shortstack{\method{}\\$^{\mathrm{MIS}}$}} & \multicolumn{2}{c}{\shortstack{\method{}\\$^{\mathrm{PSI}}$}} & \multicolumn{2}{c}{\shortstack{\method{}\\$^{\mathrm{PSI}}_{\mathrm{KVR}}$}} \\
\cmidrule(lr){2-3} \cmidrule(lr){4-5} \cmidrule(lr){6-7} \cmidrule(lr){8-9} \cmidrule(lr){10-11} \cmidrule(lr){12-13} \cmidrule(lr){14-15} \cmidrule(lr){16-17} \cmidrule(lr){18-19}
 & \makebox[0.5\srvwA]{p50} & \makebox[0.5\srvwA]{p90} & \makebox[0.5\srvwB]{p50} & \makebox[0.5\srvwB]{p90} & \makebox[0.5\srvwC]{p50} & \makebox[0.5\srvwC]{p90} & \makebox[0.5\srvwD]{p50} & \makebox[0.5\srvwD]{p90} & \makebox[0.5\srvwE]{p50} & \makebox[0.5\srvwE]{p90} & \makebox[0.5\srvwF]{p50} & \makebox[0.5\srvwF]{p90} & \makebox[0.5\srvwG]{p50} & \makebox[0.5\srvwG]{p90} & \makebox[0.5\srvwH]{p50} & \makebox[0.5\srvwH]{p90} & \makebox[0.5\srvwI]{p50} & \makebox[0.5\srvwI]{p90} \\
\midrule
AgentDecisionBench & 8{,}132 & 24{,}542 & 79 & 98 & 156 & 169 & 9{,}100 & 19{,}785 & 11{,}022 & 22{,}155 & 725 & 857 & 725 & 849 & 673 & 765 & 393 & 448 \\
ToolRet & 34{,}016 & 85{,}677 & 56 & 86 & 140 & 202 & 631 & 1{,}209 & 632 & 1{,}219 & 344 & 619 & 310 & 642 & 290 & 553 & 189 & 351 \\
HWU64 & 2{,}345 & 6{,}377 & 47 & 51 & 103 & 128 & 507 & 888 & 543 & 3{,}105 & 126 & 159 & 71 & 74 & 71 & 76 & 63 & 67 \\
MASSIVE & 5{,}245 & 14{,}340 & 47 & 52 & 103 & 123 & 464 & 791 & 413 & 3{,}070 & 122 & 143 & 73 & 76 & 71 & 75 & 59 & 63 \\
CLINC150 & 6{,}178 & 22{,}041 & 49 & 55 & 103 & 114 & 2{,}462 & 5{,}411 & 284 & 8{,}022 & 296 & 339 & 242 & 256 & 235 & 245 & 186 & 194 \\
Banking20 & 5{,}297 & 12{,}083 & 45 & 50 & 98 & 116 & 140 & 172 & 104 & 549 & 105 & 120 & 48 & 54 & 48 & 53 & 50 & 54 \\
Banking77 & 10{,}888 & 21{,}777 & 48 & 52 & 103 & 129 & 770 & 1{,}476 & 332 & 4{,}043 & 150 & 187 & 94 & 99 & 91 & 95 & 79 & 83 \\
Newsgroups20 & 2{,}190 & 6{,}122 & 45 & 50 & 103 & 134 & 126 & 154 & 118 & 608 & 113 & 142 & 49 & 54 & 48 & 54 & 51 & 57 \\
LongBench-TREC & 2{,}300 & 6{,}942 & 170 & 268 & 229 & 344 & 692 & 1{,}056 & 1{,}421 & 2{,}558 & 275 & 391 & 232 & 357 & 235 & 355 & 226 & 350 \\
LongBench-PR & 4{,}588 & 7{,}318 & 330 & 400 & 402 & 701 & 669 & 981 & 460 & 1{,}245 & 445 & 754 & 396 & 509 & 396 & 510 & 392 & 509 \\
MLDR & 7{,}466 & 20{,}993 & 784 & 1{,}096 & 1{,}646 & 2{,}731 & 3{,}411 & 7{,}009 & 3{,}492 & 7{,}571 & 3{,}431 & 7{,}032 & 9{,}525 & 22{,}582 & 4{,}089 & 11{,}225 & 4{,}089 & 11{,}225 \\
Mind2Web & 6{,}297 & 38{,}770 & 866 & 2{,}528 & 1{,}046 & 3{,}491 & 1{,}416 & 4{,}224 & 2{,}306 & 6{,}092 & 1{,}161 & 3{,}768 & 960 & 2{,}730 & 963 & 2{,}731 & 941 & 2{,}644 \\
DTD & 5{,}104 & 8{,}336 & 88 & 99 & 190 & 234 & 598 & 1{,}034 & 235 & 2{,}586 & 246 & 325 & 98 & 108 & 98 & 109 & 97 & 109 \\
Oxford-IIIT Pets & 7{,}981 & 11{,}227 & 87 & 95 & 189 & 232 & 498 & 815 & 243 & 2{,}385 & 247 & 322 & 96 & 105 & 95 & 104 & 95 & 109 \\
VideoMMMU & 2{,}980 & 14{,}401 & 194 & 257 & 411 & 578 & 1{,}451 & 3{,}194 & 1{,}614 & 3{,}196 & 1{,}095 & 2{,}172 & 221 & 294 & 221 & 294 & 216 & 287 \\
MVBench & 2{,}367 & 46{,}821 & 86 & 95 & 188 & 229 & 191 & 242 & 275 & 349 & 191 & 229 & 89 & 101 & 87 & 98 & 87 & 98 \\
GQA & 866 & 1{,}297 & 96 & 115 & 201 & 244 & 196 & 251 & 199 & 304 & 202 & 264 & 94 & 112 & 93 & 108 & 93 & 108 \\
\bottomrule
\end{tabular}}
\end{table}

\begin{table}[H]
\centering
\caption{First saturated offered load (QPS) of each method, where -- marks no saturated load on the grid of the benchmark.}
\label{tab:serving-sat}
\scriptsize
\setlength{\tabcolsep}{3pt}
\renewcommand{\arraystretch}{0.85}
\resizebox{\ifdim\width>\linewidth\linewidth\else\width\fi}{!}{%
\begin{tabular}{lccccccccc}
\toprule
Benchmark~$\uparrow$ & Decoding & \shortstack{Single\\prefill} & \shortstack{Forward/\\backward\\(JevOne)} & \shortstack{Cyclic\\(AnyJev)} & \shortstack{Cyclic$_{\mathrm{ES}}$\\(AnyJev)} & Random$^{\dagger}$ & \shortstack{\method{}\\$^{\mathrm{MIS}}$} & \shortstack{\method{}\\$^{\mathrm{PSI}}$} & \shortstack{\method{}\\$^{\mathrm{PSI}}_{\mathrm{KVR}}$} \\
\midrule
AgentDecisionBench & 1 & -- & -- & 0.25 & 0.25 & 2 & 2 & 2 & -- \\
ToolRet & 1 & -- & -- & 2 & 2 & 4 & 4 & 4 & -- \\
HWU64 & 8 & -- & -- & 4 & 8 & -- & -- & -- & -- \\
MASSIVE & 2 & -- & -- & 4 & 8 & -- & -- & -- & -- \\
CLINC150 & 1 & -- & -- & 1 & 2 & -- & -- & -- & -- \\
Banking20 & 4 & -- & -- & -- & -- & -- & -- & -- & -- \\
Banking77 & 2 & -- & -- & 2 & 4 & -- & -- & -- & -- \\
Newsgroups20 & 8 & -- & -- & -- & -- & -- & -- & -- & -- \\
LongBench-TREC & 2 & -- & -- & 4 & 4 & -- & -- & -- & -- \\
LongBench-PR & 1 & 4 & 4 & 2 & 4 & 4 & 4 & 4 & 4 \\
MLDR & 0.5 & 2 & 1 & 0.5 & 0.5 & 0.5 & 0.25 & 0.5 & 0.5 \\
Mind2Web & 0.5 & 1 & 1 & 1 & 1 & 1 & 1 & 1 & 1 \\
DTD & 4 & -- & -- & 4 & 8 & -- & -- & -- & -- \\
Oxford-IIIT Pets & 2 & -- & -- & 4 & 8 & -- & -- & -- & -- \\
VideoMMMU & 1 & 8 & 4 & 1 & 1 & 2 & 8 & 8 & 8 \\
MVBench & 1 & -- & -- & -- & -- & -- & -- & -- & -- \\
GQA & -- & -- & -- & -- & -- & -- & -- & -- & -- \\
\bottomrule
\end{tabular}}
\end{table}

\clearpage
\section{Decoding Fallback}
\label{app:fallback}

Generating an answer with reasoning improves accuracy over Single prefill on certain models in typed decisions, but it takes hundreds to thousands of decoding steps for each decision~\citep{guo2025deepseekr1, chen2024overthinking}, whereas the decision readout takes one or several prefills.
Therefore, falling back to such reasoning only when the readout is uncertain, as determined by a calibrated threshold, has been proposed~\citep{li2026judge}, which is orthogonal to our work.
Hence, we analyze the errors of Decoding and detail the fallback of Section~\ref{sec:exp-fallback}, which reveals that prefill-based typed decisions and decoding are complementary.

\paragraph{Accuracy of Decoding.}
We first analyze the failures of Decoding over all models.
Of the wrong answers of Decoding, 71.7\% name one wrong listed option, and the other 28.3\% give an answer outside the list, name several options, or are cut off at the maximum output length, so they are errors of Decoding rather than parsing errors (Appendix~\ref{app:setup}).
We note that on the vision benchmarks of Qwen3.5-2B and the text benchmarks of Llama-3.2-3B-Instruct, Single prefill is ahead of Decoding because of offline calibration, which removes the bias of the model toward particular label tokens.
These limited gains of Decoding align with earlier works that also report small or negative returns from chain-of-thought decoding outside math and logic~\citep{sprague2024cot, liu2024mindyourstep, gema2025inverse, zheng2025curse, kancheti2026cot}.

\begin{figure}[ht!]
\centering
\includegraphics[width=\textwidth]{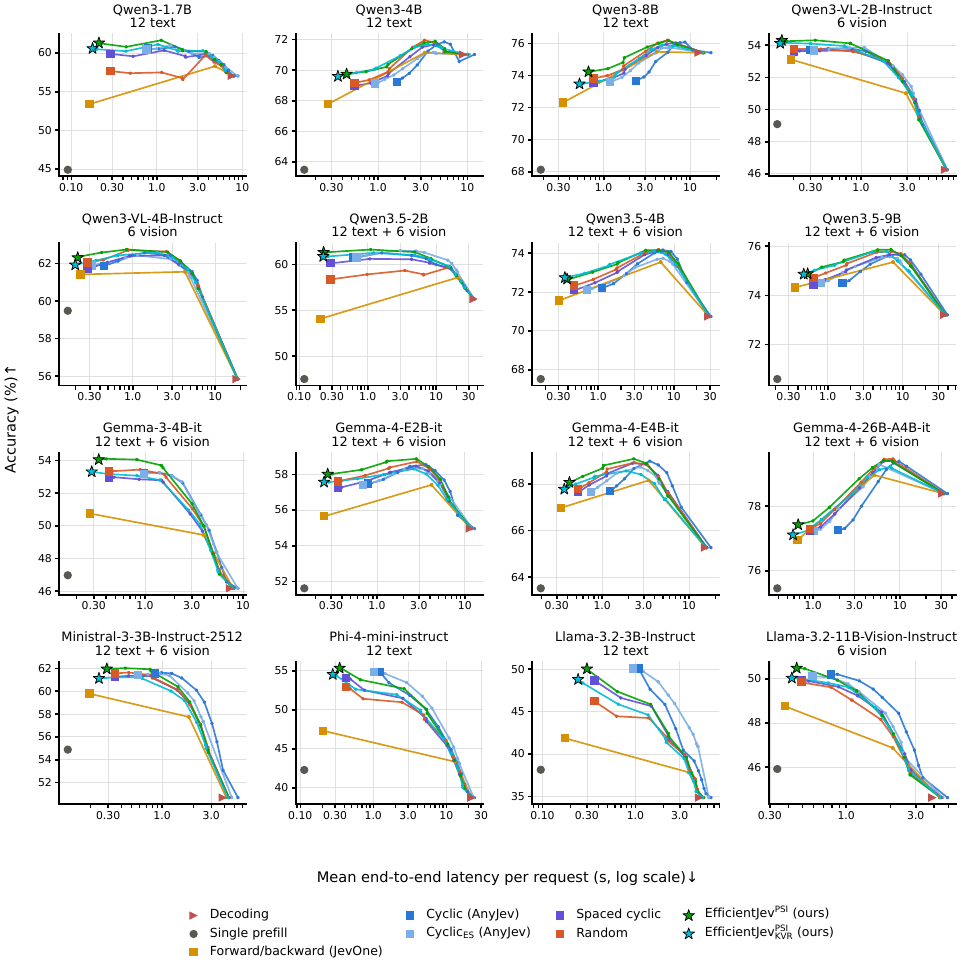}
\caption{Accuracy and end-to-end latency of the fallback from each permutation method to Decoding as the agreement threshold $\tau$ varies from 0 to 1, with one $\tau$ for all benchmarks of a model and the method alone as the large marker.}
\label{fig:app-fallback}
\end{figure}

\paragraph{Prefill agreement and Decoding fallback.}
The uncertainty of a decision can be indicated by the agreement of its Layouts, for example, JEV-as-a-Judge escalates uncertain verdicts to a reasoning judge~\citep{li2026judge}.
Similarly, we use the agreement of the Layouts to escalate to Decoding (Section~\ref{sec:exp-fallback}) and measure the accuracy and latency of the fallback from each permutation method over all models and benchmarks, as shown in Figure~\ref{fig:app-fallback}.
The agreement of a datapoint is the share of its Layouts whose own decision equals the most frequent decision, which requires no additional computation.
A fallback answers a datapoint with Decoding when the agreement is below a threshold $\tau$, and with the permutation method otherwise.
Hence, the latency of the fallback is the latency of the method plus the share of datapoints answered by Decoding times the latency of Decoding.

Figure~\ref{fig:app-fallback} varies $\tau$ for every permutation method, with one $\tau$ for all benchmarks of a model, and Table~\ref{tab:app-fallback-groups} compares Decoding with \method{} on the same datapoints, grouped by agreement.
When all Layouts agree, \method{} is more accurate than Decoding on every model.
When fewer than half agree, the decision changes with the order of the options, and ours is more accurate there on 9 of the 16 models.
Importantly, the two methods are wrong on different datapoints, so answering only the datapoints with low agreement by Decoding raises the accuracy above both \method{} and Decoding.

\begin{figure}[ht!]
\centering
\includegraphics[width=\textwidth]{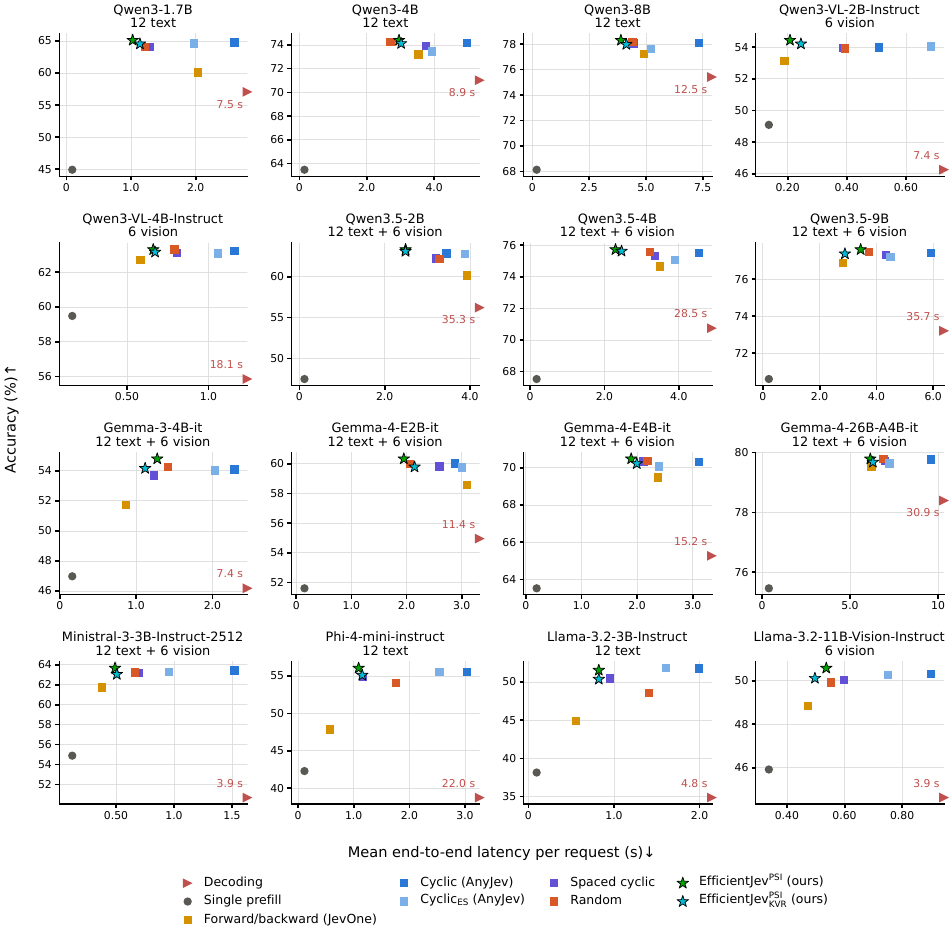}
\caption{Accuracy and end-to-end latency of each method on each model with the Decoding fallback at the $\tau$ of Table~\ref{tab:app-fallback}.}
\label{fig:app-fallback-tradeoff}
\end{figure}

\paragraph{Fallback for every permutation method.}
Since the best $\tau$ for Decoding fallback differs strongly between benchmarks, choosing it needs calibration datapoints for every benchmark.
Nevertheless, in addition to the benchmark-agnostic main evaluation, we report the best fallback result in Table~\ref{tab:app-fallback} and Figure~\ref{fig:app-fallback-tradeoff}.
For each method, model, and benchmark, we choose the $\tau$ with the highest accuracy, from $\tau=0$, which keeps the method, to $\tau=1.01$, which answers every datapoint by Decoding.
The fallback from \method{}$^{\mathrm{PSI}}$ is then more accurate than Decoding on every model with 3.0 to 35.5$\times$ lower latency.
With the fallback, \method{} is more accurate than every permutation baseline on 13 of the 16 models.
Forward/backward answers far more datapoints by Decoding, so it has either a higher latency than ours or an accuracy up to 8.2 points lower.

\clearpage
\renewcommand{\arraystretch}{0.8}
\begin{table}[H]
\centering
\caption{Decoding compared with \method{} on the same datapoints, grouped by the agreement $a$, the share of the Layouts whose decision equals the most frequent decision. Ratio is the share (\%) of the datapoints of a model in each group, and $\Delta$ is the accuracy of \method{} minus that of Decoding (points).}
\label{tab:app-fallback-groups}
\small
\resizebox{\ifdim\width>\linewidth\linewidth\else\width\fi}{!}{%
\begin{tabular}{lcccccccc}
\toprule
 & \multicolumn{2}{c}{$a<0.5$} & \multicolumn{2}{c}{$0.5\le a<0.75$} & \multicolumn{2}{c}{$0.75\le a<1$} & \multicolumn{2}{c}{$a=1$} \\
\cmidrule(lr){2-3}\cmidrule(lr){4-5}\cmidrule(lr){6-7}\cmidrule(lr){8-9}
Model & Ratio & $\Delta$ & Ratio & $\Delta$ & Ratio & $\Delta$ & Ratio & $\Delta$ \\
\midrule
\multicolumn{9}{l}{\textit{Text models}} \\
Qwen3-1.7B & 45.6 & \textcolor[HTML]{1A7F37}{$+7.1$} & 28.4 & \textcolor[HTML]{1A7F37}{$+13.9$} & 18.1 & \textcolor[HTML]{1A7F37}{$+14.7$} & 7.9 & \textcolor[HTML]{1A7F37}{$+10.5$} \\
Qwen3-4B & 16.1 & \textcolor[HTML]{C62828}{$-1.2$} & 25.6 & \textcolor[HTML]{1A7F37}{$+1.3$} & 27.0 & \textcolor[HTML]{1A7F37}{$+6.3$} & 31.3 & \textcolor[HTML]{1A7F37}{$+5.2$} \\
Qwen3-8B & 14.2 & \textcolor[HTML]{C62828}{$-1.5$} & 23.7 & \textcolor[HTML]{1A7F37}{$+2.0$} & 25.3 & \textcolor[HTML]{1A7F37}{$+4.4$} & 36.8 & \textcolor[HTML]{1A7F37}{$+3.8$} \\
Phi-4-mini-instruct & 44.2 & \textcolor[HTML]{1A7F37}{$+20.7$} & 29.9 & \textcolor[HTML]{1A7F37}{$+29.6$} & 18.7 & \textcolor[HTML]{1A7F37}{$+33.4$} & 7.2 & \textcolor[HTML]{1A7F37}{$+28.7$} \\
Llama-3.2-3B-Instruct & 61.9 & \textcolor[HTML]{1A7F37}{$+19.7$} & 24.5 & \textcolor[HTML]{1A7F37}{$+28.5$} & 9.7 & \textcolor[HTML]{1A7F37}{$+36.0$} & 3.9 & \textcolor[HTML]{1A7F37}{$+25.5$} \\
\midrule
\multicolumn{9}{l}{\textit{Vision models}} \\
Qwen3-VL-2B-Instruct & 8.1 & \textcolor[HTML]{1A7F37}{$+0.8$} & 21.9 & \textcolor[HTML]{1A7F37}{$+6.5$} & 15.7 & \textcolor[HTML]{1A7F37}{$+10.5$} & 54.3 & \textcolor[HTML]{1A7F37}{$+5.5$} \\
Qwen3-VL-4B-Instruct & 4.7 & \textcolor[HTML]{C62828}{$-3.0$} & 14.4 & \textcolor[HTML]{1A7F37}{$+2.2$} & 12.4 & \textcolor[HTML]{1A7F37}{$+7.6$} & 68.6 & \textcolor[HTML]{1A7F37}{$+6.0$} \\
Llama-3.2-11B-Vision-Instruct & 15.4 & \textcolor[HTML]{1A7F37}{$+1.7$} & 20.0 & \textcolor[HTML]{1A7F37}{$+3.5$} & 12.2 & \textcolor[HTML]{1A7F37}{$+8.0$} & 52.4 & \textcolor[HTML]{1A7F37}{$+2.7$} \\
\midrule
\multicolumn{9}{l}{\textit{Text and vision models}} \\
Qwen3.5-2B & 35.7 & \textcolor[HTML]{1A7F37}{$+3.9$} & 23.6 & \textcolor[HTML]{1A7F37}{$+8.6$} & 13.1 & \textcolor[HTML]{1A7F37}{$+10.2$} & 27.6 & \textcolor[HTML]{1A7F37}{$+5.5$} \\
Qwen3.5-4B & 6.2 & \textcolor[HTML]{C62828}{$-3.8$} & 17.2 & \textcolor[HTML]{1A7F37}{$+1.1$} & 19.8 & \textcolor[HTML]{1A7F37}{$+6.5$} & 56.8 & \textcolor[HTML]{1A7F37}{$+4.9$} \\
Qwen3.5-9B & 4.6 & \textcolor[HTML]{1A7F37}{$+1.2$} & 16.7 & \textcolor[HTML]{1A7F37}{$+2.5$} & 18.5 & \textcolor[HTML]{1A7F37}{$+6.3$} & 60.2 & \textcolor[HTML]{1A7F37}{$+3.5$} \\
Gemma-3-4B-it & 17.3 & \textcolor[HTML]{1A7F37}{$+2.8$} & 29.6 & \textcolor[HTML]{1A7F37}{$+7.2$} & 19.7 & \textcolor[HTML]{1A7F37}{$+12.4$} & 33.5 & \textcolor[HTML]{1A7F37}{$+4.3$} \\
Gemma-4-E2B-it & 14.0 & \textcolor[HTML]{C62828}{$-1.6$} & 26.3 & \textcolor[HTML]{1A7F37}{$+2.0$} & 22.0 & \textcolor[HTML]{1A7F37}{$+8.4$} & 37.6 & \textcolor[HTML]{1A7F37}{$+3.3$} \\
Gemma-4-E4B-it & 6.5 & \textcolor[HTML]{C62828}{$-4.0$} & 19.7 & \textcolor[HTML]{1A7F37}{$+2.1$} & 19.4 & \textcolor[HTML]{1A7F37}{$+7.2$} & 54.3 & \textcolor[HTML]{1A7F37}{$+4.0$} \\
Gemma-4-26B-A4B-it & 3.9 & \textcolor[HTML]{C62828}{$-7.7$} & 13.9 & \textcolor[HTML]{C62828}{$-5.9$} & 14.4 & \textcolor[HTML]{C62828}{$-0.5$} & 67.8 & \textcolor[HTML]{1A7F37}{$+1.5$} \\
Ministral-3-3B-Instruct-2512 & 12.3 & \textcolor[HTML]{1A7F37}{$+6.7$} & 26.3 & \textcolor[HTML]{1A7F37}{$+12.0$} & 22.1 & \textcolor[HTML]{1A7F37}{$+18.8$} & 39.3 & \textcolor[HTML]{1A7F37}{$+10.4$} \\
\bottomrule
\end{tabular}}
\end{table}
\renewcommand{\arraystretch}{1.0}

\begin{table}[H]
\centering
\caption{Accuracy (\%) and end-to-end latency (s) of each permutation method with the Decoding fallback, as geometric means over the benchmarks of each model. For each benchmark, the fallback uses the $\tau$ with the highest accuracy. Subscripts give the change from the same method without the fallback, in points for accuracy and as a factor for latency. $f_{\mathrm{dec}}$ is the decoding fallback ratio, the share (\%) of datapoints answered by Decoding. Qwen3-1.7B and Qwen3-VL-2B-Instruct use the 5 given orders evaluated with Decoding.}
\label{tab:app-fallback}
\scriptsize
\setlength{\tabcolsep}{2.5pt}
\resizebox{\linewidth}{!}{%
\begin{tabular}{lccccccccccccccccccccc}
\toprule
 & \multicolumn{3}{c}{Forward/backward (JevOne)} & \multicolumn{3}{c}{Cyclic (AnyJev)} & \multicolumn{3}{c}{Cyclic$_{\mathrm{ES}}$ (AnyJev)} & \multicolumn{3}{c}{Spaced cyclic} & \multicolumn{3}{c}{Random} & \multicolumn{3}{c}{\method{}$^{\mathrm{PSI}}$} & \multicolumn{3}{c}{\method{}$^{\mathrm{PSI}}_{\mathrm{KVR}}$} \\
\cmidrule(lr){2-4}\cmidrule(lr){5-7}\cmidrule(lr){8-10}\cmidrule(lr){11-13}\cmidrule(lr){14-16}\cmidrule(lr){17-19}\cmidrule(lr){20-22}
Model & Acc.~$\uparrow$ & Lat.~$\downarrow$ & $f_{\mathrm{dec}}$ & Acc.~$\uparrow$ & Lat.~$\downarrow$ & $f_{\mathrm{dec}}$ & Acc.~$\uparrow$ & Lat.~$\downarrow$ & $f_{\mathrm{dec}}$ & Acc.~$\uparrow$ & Lat.~$\downarrow$ & $f_{\mathrm{dec}}$ & Acc.~$\uparrow$ & Lat.~$\downarrow$ & $f_{\mathrm{dec}}$ & Acc.~$\uparrow$ & Lat.~$\downarrow$ & $f_{\mathrm{dec}}$ & Acc.~$\uparrow$ & Lat.~$\downarrow$ & $f_{\mathrm{dec}}$ \\
\midrule
\multicolumn{22}{l}{\textit{Text models}} \\
Qwen3-1.7B & 60.1$_{+6.7}$ & 2.03$_{\times12.5}$ & 51 & \underline{64.8}$_{+4.2}$ & 2.60$_{\times3.3}$ & 28 & 64.6$_{+4.2}$ & 1.97$_{\times2.6}$ & 28 & 64.1$_{+4.2}$ & 1.30$_{\times4.5}$ & 29 & 64.1$_{+6.4}$ & 1.22$_{\times4.3}$ & 29 & \textbf{65.1}$_{+3.8}$ & 1.03$_{\times4.9}$ & 26 & 64.5$_{+4.0}$ & 1.14$_{\times6.4}$ & 28 \\
Qwen3-4B & 73.2$_{+5.4}$ & 3.54$_{\times13.0}$ & 53 & 74.2$_{+5.0}$ & 4.96$_{\times3.1}$ & 36 & 73.5$_{+4.3}$ & 3.94$_{\times4.3}$ & 42 & 73.9$_{+4.9}$ & 3.76$_{\times6.9}$ & 41 & \underline{74.3}$_{+5.1}$ & 2.71$_{\times5.0}$ & 35 & \textbf{74.4}$_{+4.6}$ & 2.95$_{\times6.7}$ & 33 & 74.1$_{+4.5}$ & 3.02$_{\times8.5}$ & 35 \\
Qwen3-8B & 77.2$_{+4.9}$ & 4.91$_{\times14.5}$ & 54 & 78.1$_{+4.4}$ & 7.33$_{\times3.1}$ & 36 & 77.6$_{+4.0}$ & 5.23$_{\times4.4}$ & 46 & 78.1$_{+4.5}$ & 4.46$_{\times5.9}$ & 38 & \underline{78.2}$_{+4.4}$ & 4.41$_{\times5.8}$ & 38 & \textbf{78.3}$_{+4.1}$ & 3.90$_{\times5.8}$ & 34 & 78.0$_{+4.5}$ & 4.13$_{\times7.9}$ & 35 \\
Phi-4-mini-instruct & 47.8$_{+0.5}$ & 0.57$_{\times2.8}$ & 16 & 55.5$_{+0.7}$ & 3.03$_{\times2.4}$ & 15 & \underline{55.6}$_{+0.7}$ & 2.54$_{\times2.5}$ & 15 & 54.8$_{+0.8}$ & 1.17$_{\times2.8}$ & 14 & 54.0$_{+1.1}$ & 1.75$_{\times4.2}$ & 17 & \textbf{56.1}$_{+0.7}$ & 1.09$_{\times3.1}$ & 15 & 55.1$_{+0.6}$ & 1.15$_{\times4.1}$ & 14 \\
Llama-3.2-3B-Instruct & 44.9$_{+3.0}$ & 0.56$_{\times3.2}$ & 33 & \textbf{51.8}$_{+1.7}$ & 1.99$_{\times1.8}$ & 18 & \textbf{51.8}$_{+1.7}$ & 1.61$_{\times1.7}$ & 19 & 50.5$_{+1.8}$ & 0.95$_{\times2.6}$ & 21 & 48.5$_{+2.3}$ & 1.41$_{\times3.9}$ & 31 & \underline{51.5}$_{+1.5}$ & 0.82$_{\times2.7}$ & 21 & 50.4$_{+1.6}$ & 0.82$_{\times3.4}$ & 22 \\
\midrule
\multicolumn{22}{l}{\textit{Vision models}} \\
Qwen3-VL-2B-Instruct & 53.1$_{+0.0}$ & 0.19$_{\times1.0}$ & 0 & 54.0$_{+0.3}$ & 0.51$_{\times1.7}$ & 8 & 54.0$_{+0.4}$ & 0.68$_{\times2.1}$ & 11 & 53.9$_{+0.3}$ & 0.39$_{\times1.9}$ & 10 & 53.9$_{+0.1}$ & 0.39$_{\times1.9}$ & 9 & \textbf{54.4}$_{+0.1}$ & 0.21$_{\times1.4}$ & 4 & \underline{54.2}$_{+0.1}$ & 0.24$_{\times1.7}$ & 4 \\
Qwen3-VL-4B-Instruct & 62.7$_{+1.3}$ & 0.58$_{\times2.5}$ & 15 & \underline{63.2}$_{+1.3}$ & 1.16$_{\times2.6}$ & 15 & 63.1$_{+1.2}$ & 1.06$_{\times3.3}$ & 15 & 63.1$_{+1.4}$ & 0.81$_{\times2.9}$ & 17 & \textbf{63.3}$_{+1.3}$ & 0.79$_{\times2.8}$ & 16 & \textbf{63.3}$_{+1.0}$ & 0.66$_{\times3.1}$ & 16 & \underline{63.2}$_{+1.2}$ & 0.67$_{\times3.3}$ & 15 \\
Llama-3.2-11B-Vision-Instruct & 48.8$_{+0.1}$ & 0.47$_{\times1.2}$ & 5 & \underline{50.3}$_{+0.1}$ & 0.90$_{\times1.1}$ & 3 & \underline{50.3}$_{+0.2}$ & 0.75$_{\times1.3}$ & 6 & 50.1$_{+0.1}$ & 0.60$_{\times1.2}$ & 3 & 49.9$_{+0.1}$ & 0.55$_{\times1.1}$ & 3 & \textbf{50.6}$_{+0.1}$ & 0.54$_{\times1.2}$ & 2 & 50.1$_{+0.1}$ & 0.50$_{\times1.2}$ & 3 \\
\midrule
\multicolumn{22}{l}{\textit{Text and vision models}} \\
Qwen3.5-2B & 60.2$_{+6.1}$ & 3.92$_{\times19.1}$ & 48 & 62.8$_{+2.0}$ & 3.45$_{\times5.7}$ & 23 & 62.8$_{+2.0}$ & 3.88$_{\times5.7}$ & 22 & 62.2$_{+2.1}$ & 3.19$_{\times11.2}$ & 26 & 62.2$_{+3.8}$ & 3.28$_{\times11.5}$ & 28 & \textbf{63.3}$_{+2.0}$ & 2.49$_{\times11.0}$ & 25 & \underline{63.1}$_{+2.2}$ & 2.49$_{\times11.1}$ & 25 \\
Qwen3.5-4B & 74.7$_{+3.1}$ & 3.49$_{\times11.5}$ & 32 & 75.5$_{+3.3}$ & 4.54$_{\times4.0}$ & 22 & 75.1$_{+3.0}$ & 3.90$_{\times5.5}$ & 24 & 75.3$_{+3.2}$ & 3.35$_{\times6.9}$ & 21 & \underline{75.6}$_{+3.2}$ & 3.23$_{\times6.7}$ & 21 & \textbf{75.7}$_{+3.1}$ & 2.30$_{\times5.9}$ & 19 & \underline{75.6}$_{+2.9}$ & 2.46$_{\times6.8}$ & 20 \\
Qwen3.5-9B & 76.9$_{+2.6}$ & 2.82$_{\times7.7}$ & 30 & 77.4$_{+2.9}$ & 5.92$_{\times3.8}$ & 22 & 77.2$_{+2.7}$ & 4.49$_{\times5.6}$ & 23 & 77.3$_{+2.9}$ & 4.34$_{\times6.8}$ & 23 & \underline{77.5}$_{+2.7}$ & 3.73$_{\times5.8}$ & 20 & \textbf{77.6}$_{+2.7}$ & 3.44$_{\times6.4}$ & 21 & 77.4$_{+2.5}$ & 2.89$_{\times6.1}$ & 19 \\
Gemma-3-4B-it & 51.7$_{+1.0}$ & 0.87$_{\times3.2}$ & 25 & 54.1$_{+0.9}$ & 2.29$_{\times2.3}$ & 17 & 54.0$_{+0.9}$ & 2.03$_{\times2.1}$ & 15 & 53.7$_{+0.7}$ & 1.23$_{\times2.9}$ & 16 & \underline{54.3}$_{+0.9}$ & 1.42$_{\times3.3}$ & 18 & \textbf{54.8}$_{+0.7}$ & 1.28$_{\times3.8}$ & 16 & 54.2$_{+0.9}$ & 1.12$_{\times3.9}$ & 16 \\
Gemma-4-E2B-it & 58.6$_{+2.9}$ & 3.09$_{\times12.3}$ & 47 & \underline{60.0}$_{+2.5}$ & 2.87$_{\times3.7}$ & 32 & 59.7$_{+2.3}$ & 3.00$_{\times4.3}$ & 34 & 59.8$_{+2.6}$ & 2.60$_{\times7.2}$ & 38 & \underline{60.0}$_{+2.4}$ & 2.07$_{\times5.7}$ & 36 & \textbf{60.3}$_{+2.3}$ & 1.95$_{\times7.1}$ & 32 & 59.8$_{+2.2}$ & 2.14$_{\times8.6}$ & 36 \\
Gemma-4-E4B-it & 69.5$_{+2.5}$ & 2.37$_{\times7.1}$ & 37 & \underline{70.3}$_{+2.6}$ & 3.11$_{\times2.5}$ & 22 & 70.1$_{+2.4}$ & 2.39$_{\times3.2}$ & 24 & \underline{70.3}$_{+2.7}$ & 2.11$_{\times4.0}$ & 22 & \underline{70.3}$_{+2.6}$ & 2.18$_{\times4.1}$ & 22 & \textbf{70.5}$_{+2.4}$ & 1.89$_{\times4.5}$ & 21 & 70.2$_{+2.4}$ & 1.99$_{\times5.5}$ & 25 \\
Gemma-4-26B-A4B-it & 79.5$_{+2.6}$ & 6.22$_{\times9.4}$ & 47 & \textbf{79.8}$_{+2.5}$ & 9.60$_{\times5.0}$ & 27 & 79.6$_{+2.4}$ & 7.23$_{\times7.2}$ & 43 & \underline{79.7}$_{+2.5}$ & 6.98$_{\times7.6}$ & 32 & \textbf{79.8}$_{+2.5}$ & 6.90$_{\times7.5}$ & 28 & \textbf{79.8}$_{+2.4}$ & 6.15$_{\times9.2}$ & 30 & \underline{79.7}$_{+2.6}$ & 6.29$_{\times10.8}$ & 34 \\
Ministral-3-3B-Instruct-2512 & 61.7$_{+1.9}$ & 0.38$_{\times1.9}$ & 16 & \underline{63.4}$_{+1.9}$ & 1.52$_{\times1.8}$ & 17 & 63.3$_{+1.9}$ & 0.96$_{\times1.6}$ & 15 & 63.2$_{+2.0}$ & 0.70$_{\times2.0}$ & 17 & 63.2$_{+1.7}$ & 0.66$_{\times1.9}$ & 17 & \textbf{63.7}$_{+1.7}$ & 0.49$_{\times1.7}$ & 14 & 63.0$_{+1.9}$ & 0.51$_{\times2.1}$ & 16 \\
\bottomrule
\end{tabular}}
\end{table}

\end{document}